\documentclass[10pt,twocolumn,letterpaper]{article}

\usepackage[pagenumbers]{cvpr}  % arXiv version: camera-ready layout with page numbers
\usepackage{cuted}      % strip environment for the full-width teaser
\usepackage{currfile}
\usepackage{caption}
\usepackage{graphicx}
\usepackage{booktabs}
\usepackage{multirow}
\usepackage{colortbl}
\usepackage{tabularx}
\usepackage{makecell}
\usepackage{pifont}
\usepackage{xspace}
\usepackage{bm}
\usepackage{microtype}
\usepackage{tikz}
\usetikzlibrary{arrows.meta,calc,fit,positioning}

\definecolor{moea3b}{HTML}{C44E52}            % teaser: headline model (red)
\definecolor{moea10b}{HTML}{6A4C9C}           % teaser: larger backbone (violet)
\definecolor{moelavender}{HTML}{9C9FC4}
\definecolor{moeseafoam}{HTML}{78A99A}
\definecolor{moemauve}{HTML}{A88FAF}
\definecolor{moesteel}{HTML}{7897C2}
\definecolor{moeneutral}{HTML}{969696}
\definecolor{moelavenderdark}{HTML}{6F739A}
\definecolor{moeseafoamdark}{HTML}{4F806F}
\definecolor{moemauvedark}{HTML}{806783}
\definecolor{moetablegray}{HTML}{F1F2F4}      % defined in v1, unused in v1 tables
\definecolor{moetablehighlight}{HTML}{F3F2FC} % defined in v1, unused in v1 tables
\definecolor{linkblue}{HTML}{2E74B5}          % hyperref link colour
\definecolor{plmteal}{HTML}{D1E2DD}           % v1: \rowcolor for "ours" rows
\definecolor{plmindigo}{HTML}{D0D9EB}
\definecolor{plmpurple}{HTML}{DAD1ED}
\definecolor{plmmagenta}{HTML}{E5D1EB}
\definecolor{plmtealdark}{HTML}{005953}       % v1: \cmark colour
\definecolor{plmindigodark}{HTML}{324779}
\definecolor{plmpurpledark}{HTML}{5A3477}
\definecolor{plmgray}{HTML}{F3F3F3}           % v1: \rowcolor for group-header rows

\definecolor{emgink}{HTML}{222222}
\definecolor{emgaxis}{HTML}{4D4D4D}
\definecolor{emgspine}{HTML}{8A8296}
\definecolor{emggrid}{HTML}{B9B2C9}
\definecolor{emgours}{HTML}{6A4C9C}
\definecolor{emgoursmid}{HTML}{9483BC}
\definecolor{emgourslight}{HTML}{C3B5DE}
\definecolor{emgsteel}{HTML}{7897C2}
\definecolor{emgpairdark}{HTML}{8577AD}
\definecolor{emgpairlight}{HTML}{C3BCD7}
\definecolor{emgaccent}{HTML}{7A6BA6}
\definecolor{emgdeep}{HTML}{372450}
\definecolor{emgindigo}{HTML}{4F4076}
\definecolor{emglavender}{HTML}{AD93C4}
\definecolor{emgbasedark}{HTML}{4D4D4D}
\definecolor{emgbaselight}{HTML}{A9A9A9}
\definecolor{emgrandom}{HTML}{B0B0B0}
\definecolor{emgteaserours}{HTML}{C44E52}
\definecolor{emgbaseblue}{HTML}{4C72B0}
\definecolor{emgbasepurple}{HTML}{9673A6}
\definecolor{emgbaseorange}{HTML}{C25A1A}
\definecolor{emgheatdeep}{HTML}{2E4E85}

\definecolor{emgdiaours}{HTML}{656899}      % ours arrows, outlines, panel titles
\definecolor{emgdiaourstext}{HTML}{52557D}  % ours title / method name text
\definecolor{emgdiaactive}{HTML}{7B7EB2}    % filled active element, ours header bar
\definecolor{emgdiaheader}{HTML}{9EA1CE}    % light periwinkle header bar
\definecolor{emgdiaemb}{HTML}{CACEE8}       % embedding / output square
\definecolor{emgdiablock}{HTML}{F4F4FC}     % layer / LLM block
\definecolor{emgdiainput}{HTML}{F5F5F5}     % input token, neutral header bar, sum node
\definecolor{emgdiarouter}{HTML}{E6E6E6}    % router box, expert halo
\definecolor{emgdiadivider}{HTML}{DDDDDD}   % panel divider
\definecolor{emgdiadisabled}{HTML}{B3B3B3}  % pruned / skipped elements
\definecolor{emgdiaarrow}{HTML}{555555}     % neutral arrows
\definecolor{emgdialine}{HTML}{333333}      % thin neutral lines

\providecommand{\cmark}{\textcolor{plmtealdark}{\ding{51}}}   % v1 main.tex:73
\providecommand{\xmark}{\textcolor{moeneutral}{\ding{55}}}    % v1 main.tex:74
\newcommand{\oursrow}{\rowcolor{plmteal}}                     % v1: \rowcolor{plmteal}
\newcommand{\grouprow}[2]{\rowcolor{plmgray}\multicolumn{#1}{c}{\textbf{#2}}\\}
\newcommand{\subgrouprow}[2]{\multicolumn{#1}{@{}l}{\hspace{0.4em}\textbf{\textit{#2}}}\\}
\newcommand{\rowindent}{\hspace{1.1em}}                       % v1 row indentation
\newcommand{\best}[1]{\textbf{#1}}
\newcommand{\second}[1]{\underline{#1}}
\providecommand{\emgdiafont}{\sffamily}
\ifdefined\tikzset
\tikzset{
  emg box/.style={rounded corners=1.5pt, draw=none, inner sep=1.5pt,
    minimum height=4.6mm, minimum width=4.6mm, align=center,
    font=\emgdiafont\scriptsize, text=emgink},
  emg input/.style={emg box, fill=emgdiainput},
  emg block/.style={emg box, fill=emgdiablock, minimum width=4.8mm, minimum height=13mm},
  emg emb/.style={emg box, fill=emgdiaemb},
  emg router/.style={emg box, fill=emgdiainput, minimum height=3.6mm, inner xsep=3pt},
  emg router v/.style={emg box, fill=emgdiarouter, rotate=90, minimum width=11mm,
    minimum height=4.2mm},
  emg expert/.style={rounded corners=1.2pt, fill=emgdiaactive, draw=emgdiarouter,
    line width=0.9pt, text=white, minimum size=4.4mm, inner sep=0pt,
    font=\emgdiafont\itshape\scriptsize},
  emg expert idle/.style={emg expert, fill=white, draw=emgdiaactive, line width=0.7pt,
    text=emgdiaactive},
  emg expert off/.style={emg expert, fill=white, draw=emgdiadisabled, dashed,
    line width=0.5pt, text=emgdiadisabled},
  emg sum/.style={circle, fill=emgdiainput, inner sep=0.6pt, minimum size=4mm,
    font=\scriptsize, text=emgink},
  emg disabled/.style={emg box, fill=white, draw=emgdiadisabled, dashed,
    line width=0.5pt, text=emgdiadisabled},
  emg group/.style={rounded corners=2.5pt, draw=emgdiaours, line width=0.6pt,
    dash pattern=on 3pt off 2.2pt},
  emg arrow/.style={-{Stealth[length=1.5mm, width=1.3mm]}, draw=emgdiaours,
    line width=0.7pt},
  emg arrow neutral/.style={emg arrow, draw=emgdiaarrow},
  emg arrow dashed/.style={emg arrow neutral, dash pattern=on 1.8pt off 1.4pt},
  emg arrow off/.style={emg arrow neutral, draw=emgdiadisabled,
    dash pattern=on 1.8pt off 1.4pt},
  emg line/.style={draw=emgdialine, line width=0.4pt},
  emg header/.style={line width=2pt, line cap=round, draw=emgdiainput},
  emg header ours/.style={emg header, draw=emgdiaactive},
  emg header light/.style={emg header, draw=emgdiaheader},
  emg divider/.style={draw=emgdiadivider, line width=0.5pt},
  emg title/.style={font=\emgdiafont\bfseries\footnotesize, text=emgink},
  emg title ours/.style={emg title, text=emgdiaourstext},
  emg label/.style={font=\emgdiafont\bfseries\footnotesize, text=emgink},
  emg label ours/.style={emg label, text=emgdiaourstext},
  emg note/.style={font=\emgdiafont\scriptsize, text=emgdiaours},
}
\fi

\newcommand{\emg}{EMG\xspace}                 % Expressive Multimodal Graph
\newcommand{\emgs}{EMGs\xspace}
\newcommand{\dataset}{EMG-5K\xspace}          % the corpus / benchmark
\newcommand{\metric}{EMG-Score\xspace}        % headline metric
\newcommand{\emgf}{EMG-F1\xspace}             % micro F1 (secondary)
\newcommand{\dlang}{edit actions\xspace}      % streaming edit-action language (was EMG-Delta; user 2026-11-12)
\newcommand{\model}{StreamEMG\xspace}         % our streaming baseline recipe
\newcommand{\gprpo}{graph-only PRPO\xspace}

\newcommand{\grf}{GrF1\xspace}                % grounding F1

\newcommand{\G}{\mathcal{G}}
\newcommand{\Gt}{\mathcal{G}^{*}}
\newcommand{\Gpre}[1]{\mathcal{G}^{*}_{\le #1}}
\newcommand{\pot}{\Phi}
\newcommand{\comps}{\mathcal{C}}
\newcommand{\TP}{\mathrm{TP}}
\newcommand{\tiou}{\mathrm{tIoU}}

\renewcommand{\paragraph}[1]{\par\noindent\textbf{#1}\hspace{0.35em}}

\newcommand{\mainref}[2]{\ref{#1}}

\definecolor{cvprblue}{rgb}{0.21,0.49,0.74}
\usepackage[pagebackref,breaklinks,colorlinks,allcolors=cvprblue]{hyperref}

\def\confName{CVPR}
\def\confYear{2027}

\title{\emg: Towards Expressive and Open-World\\Multimodal Scene Graph Generation}

\author{
Xuanming Cui$^{1}$ \quad Chionh Wei Peng$^{2}$ \quad
Adriel Kuek$^{2}$ \quad Ser Nam Lim$^{1}$\\[0.4em]
$^{1}$University of Central Florida \qquad $^{2}$DSO National Laboratories\\
{\tt\small \{xuanming.cui, ja882177, sernam\}@ucf.edu} \qquad {\tt\small \{weipeng, kyongjie\}@dso.org.sg}
}

\begin{document}
\maketitle
% Fig. 1 teaser (full width, under the title). Generated by scripts/fig_teaser.py from the silver GT of
% test video _a5SDfNACd8 (data/qual/_a5SDfNACd8/); no model prediction is shown.
% NOTE-FOR-EDITOR: the frames are real YouTube frames of public figures (Bloomberg Originals). Open PI
% question (facts/qualitative.md sec. 9): keep them, or blur/stylise for copyright and fair use.
% NOTE-FOR-EDITOR: the optional "StreamEMG vs SFT" inset (qualitative.md sec. 7, item 3) was left out for
% space; the per-video numbers would fit in the Fig. 6 / supplement qualitative instead.
\begin{strip}
  \centering
  \includegraphics[width=\textwidth]{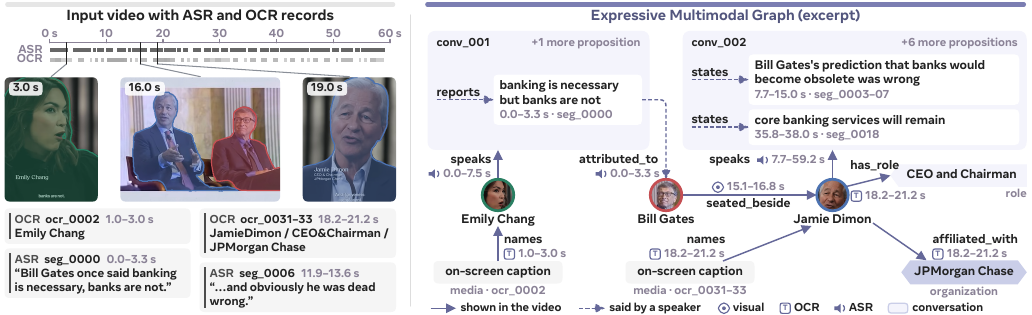}
  \captionsetup{hypcap=false}
  \captionof{figure}{\textbf{An \emg records complex, open-world, and finegrained multimodal contents including both low-level visual relations and high-level information such as identities, conversations, and events.}
    Left: frames of a one-minute \dataset video with mask tracks and its ASR and OCR
    records; Right: an excerpt of its \emg. Relations shown in the video (solid) carry a source
    modality and a time interval, and conversation bubbles hold propositions said by the speakers
    (dashed), which point to ASR records and can be attributed to other people.}
  \captionsetup{hypcap=true}
  \label{fig:teaser}
\end{strip}

\begin{abstract}

Traditional video scene graphs remain largely constrained to single visual modality with close-world, low-level visual primitives, simplifying dynamic scenes into a flattened set of trivial triplets that fail to capture the rich information of real-world multimodal media. To overcome these limitations, we introduce the Expressive Multimodal Graph (EMG) generation task. EMG extracts structured, high-order knowledge such as named entities, conversations, claims, and events across real-world videos of various length. To allow for better expressiveness beyond flattened scene graphs, we build EMG as an expressive hierarchical graph, where nodes store entity attributes and encapsulate nested subgraphs for complex structures such as conversations and events. To benchmark this task, we curate EMG-5K, comprising 5K videos annotated with fine-grained EMGs via an agentic pipeline under automated quality verification, alongside EMG-score, a new metric that evaluates underlying semantic fidelity rather than recall-based metrics. Finally, we present StreamEMG, a Multimodal Large Language Model (MLLM)-based streaming architecture that scales to arbitrary video durations by iteratively updating an external graph memory, optimized via multi-turn reinforcement learning with dense per-step rewards. Built on this framework, our 2B \model achieves 23.6 EMG-score, outperforming zero-shot Qwen3.5-27B (5.3) by more than $4\times$, establishing a strong baseline towards realistic scene graph generation.

% NOTE-FOR-EDITOR (user decision, reviewer-critical): add a release statement once the licence question is
% settled, e.g. "We will release the graphs, splits, video ids and metric code."
\end{abstract}
\section{Introduction}
\label{sec:intro}

Scene graph generation (SGG) parses an image or a video into objects linked by relations~\cite{johnson2015image,krishna2017visual,ji2020action,yang2023panoptic}. SGG aims to provide a structured and comprehensive description of a scene that can support downstream tasks such as retrieval~\cite{johnson2015image} and visual question answering~\cite{hudson2019learning,grunde2021agqa}.

Existing scene graphs, however, are poorly suited to represent real-world multimedia such as news, interviews and social media posts, due to the following limitations.
\textbf{(1)~Closed-world and trivial relations.} Widely used video SGG datasets~\cite{shang2019annotating,ji2020action,yang2023panoptic} are constrained to closed-world vocabularies of limited size, and their entities and relations mostly describe trivial visual actions, yielding facts such as $\langle$person, sitting on, chair$\rangle$.
\textbf{(2)~Lack of expressiveness in scene graph structures.} Existing scene graphs are typically a flat set of triplets. This simple structure cannot effectively represent complex information such as conversations, claims and events.
\textbf{(3)~Single modality.} Most image and video SGG datasets include only the visual modality and ignore speech and on-screen text (OCR), which are equally important in real-world media.
\textbf{(4)~Short clips.} Videos in existing SGG datasets generally average under one minute.

To overcome these limitations, we introduce the \emph{Expressive Multimodal Graph} (\emg) generation task (\cref{sec:emg,sec:exp-setup}), whose target graphs address them in turn.
\textbf{(1)~\emgs record \emph{informative facts}:} instead of focusing merely on trivial visual relations, \emgs include open-vocabulary nodes and relations that describe the actual content behind basic visual entities and relations, such as named people, organizations, roles, claims and events, which are more relevant to real-world media than basic visual actions.
\textbf{(2)~\emgs are \emph{hierarchical}:} each node can carry a proper name and aliases and can itself become a subgraph holding complex information that a flat set of triplets cannot easily represent.
\textbf{(3)~\emgs are \emph{natively multimodal}:} we unify video frames, speech and on-screen text into one comprehensive scene graph.
\textbf{(4)~\emgs cover \emph{longer videos}:} we scale SGG from under a minute to videos of up to 20 minutes.

We build \dataset (\cref{sec:dataset}), 5,137 videos of mainly news, interviews, hearings, press briefings and shows.
% NOTE-FOR-EDITOR: the author is still annotating the 100-movie set (2026-11-13); keep these sentences as written. Add its description (Sec. 4 / Supp. A) and results once the author sends details.
Because manual scene graph annotation is labor-intensive and prone to annotator bias toward generic predicates such as \emph{on}~\cite{zellers2018neural,tang2020unbiased}, we develop an agentic annotation pipeline. In this pipeline, a proprietary MLLM agent (GPT-5.6) inspects SAM~3~\cite{carion2026sam3} mask proposals overlaid on video frames, selects, re-prompts, or rejects them (128,327 review decisions), re-plans failed tracks, and generates each graph directly from the mask-overlaid frames. Every stage output undergoes automatic validation, and any failed checks are returned to the agent for repair, catching structural errors during annotation. To evaluate \emg generation, we replace standard recall-based metrics, which are ill-suited for open-world SGG~\cite{cui2025closer}, with \metric (\cref{sec:metric}). \metric aligns predicted and ground-truth graphs one-to-one while respecting instance identity, temporal bounds, and nesting, penalizes errors in negation or fact source (shown visually \vs spoken), balances graph components, and is validated through perturbation tests and an LLM judge.

Finally, we propose \model (\cref{sec:method}) as a strong baseline that generates \emgs for videos of any length. \model processes video chunks sequentially and emits edit actions to update an external graph memory. We train it with multi-turn reinforcement learning (RL) using a per-turn reward, paired with the same-state step groups for credit assignment. Trained with a mask reward, \model also localizes entities spatially through a mask token decoded by SAM~3. On \dataset (\cref{sec:exp}), the 2B \model reaches 23.9 \metric, outperforming its supervised fine-tuning (SFT) initialization (19.4), single-pass RL (17.6), and zero-shot Qwen3.5-122B-A10B (8.1). Although RL training uses only videos under 5\,min, \model handles much longer videos using its bounded memory. Lastly, to demonstrate the downstream usage of the generated EMGs, we perform additional experiments on video retrieval and Needle-in-a-haystack search, where we show that EMGs serve as a structured video index whose retrieval is significantly more accurate on structural queries (\eg who said what, counts) than a number of baselines such as dense retrieval via direct video embeddings, and text-based retrieval using MLLM-generated natural language descriptions. 

\noindent\textbf{Our contributions are four-folds.}

\noindent\textbf{1.~The \emg task.} SGG extended from low-level visual triplets to informative, hierarchical graphs of long multimodal video, with per-relation fact type (where each fact comes from) and evidence.

\noindent\textbf{2.~\dataset and \metric.} 5,137 videos with fine-grained silver \emgs from an agentic annotation pipeline, and an alignment metric that tolerates meaning-preserving edits and penalizes meaning-altering ones.

\noindent\textbf{3.~\model.} A strong streaming baseline for videos of any length, with its output graph as memory, trained by multi-turn RL with a per-turn \metric reward and extended to pixel grounding, with an analysis of its errors (Supp.~E).

\noindent\textbf{4. Downstream usage.} We show that EMGs serve as a structured video index that retrieves more accurately on structural queries than natural-language descriptions and dense video embeddings, demonstrating the practical usefulness of the proposed EMG task.
% Section 3: the EMG representation. Sources: facts/data_pipeline.md §6 (schema v2.4), facts/data_stats.md
% §4-8, facts/qualitative.md §5.1 (the Chang / Gates / lower-third examples are GT of the teaser video).
% Full type list: person, animal, object, organization, location, group, concept, text, media, date,
% quantity, role, attribute, status, other. Field lists and one Fig. 1 instance per element: tables/schema.tex.
\section{Expressive Multimodal Graphs}
\label{sec:emg}

% Tab. schema: the EMG elements (single column), input at the start of Sec. 3. Fields: facts/data_pipeline.md
% sec. 6.1 (schema v2.4, newsgg/schema/standard.py). Examples are the silver GT of the teaser video _a5SDfNACd8
% (data/qual/_a5SDfNACd8/gt_emg.json): Dimon = ent_003 (person, name "man", proper_name "Jamie Dimon",
% 9 tracks trk_004..trk_012); prop_007 "core banking services will remain" in conv_002 (seg_0018);
% conv_001 = Chang's turn, speaks t=[0.0,7.46]; has_role edge t=[18.15,21.19], ocr, observed, evd_032 =
% {ocr_0031, ocr_0032, ocr_0033} (the lower third "JamieDimon / CEO&Chairman / JPMorgan Chase").
% A conversation's speaker and interval are stored on its incoming top-level speaks edge.
\begin{table}[t]
\centering
\caption{\textbf{Elements of an \emg} and their fields.}
\label{tab:schema}
\vspace{-6pt}
\footnotesize
\setlength{\tabcolsep}{3pt}
\renewcommand{\arraystretch}{1.0}
\begin{tabularx}{\linewidth}{@{}>{\raggedright\arraybackslash}p{17.5mm}%
  >{\raggedright\arraybackslash\hsize=1.1\hsize}X>{\raggedright\arraybackslash\hsize=0.9\hsize}X@{}}
\toprule
\textbf{Element} & \textbf{Fields} & \textbf{Example (\cref{fig:teaser})} \\
\midrule
Entity $v$ & id, type, name, proper name, aliases, evidence, tracks & person ``man'', proper name Jamie Dimon \\
Event or proposition & id, type, name (the event or claim), evidence & ``core banking services will remain'' \\
Conversation $c$ & id, speaker, interval, nested graph $\G_c$ & conv\_001: Chang, 0--7.5\,s \\
Relation $r$ & $(s,p,o)$, $[t_0,t_1]$, fact type $\sigma$, modalities, evidence $\mathcal{E}_r$ & (Dimon, has\_role, CEO and Chairman) \\
Evidence set $e$ & ASR and OCR record ids & ocr\_0031--33 \\
Track $\tau$ & SAM~3 masks within one shot & Dimon at 19.0\,s \\
\bottomrule
\end{tabularx}
\vspace{-10pt}
\end{table}

\noindent\textbf{Overview.}
Standard scene-graph triplets~\cite{johnson2015image,ji2020action} cannot capture speaker attribution, information sources, or named identities. An \emg of a video represents these elements in a structured graph $\G=(\mathcal{V},\mathcal{R},\mathcal{E},\mathcal{T})$ comprising nodes, relations, evidence sets, and mask tracks (\cref{tab:schema}).

\noindent\textbf{Open-vocabulary, hierarchical nodes.}
Closed label sets omit specific roles such as Dimon's in \cref{fig:teaser}, and claims or events must exist as nodes so that relations can attach to them. Node labels are therefore open-vocabulary, with proper names grounded in supporting evidence. Specifically, \emgs define 18 node types: 15 entity types alongside \emph{event}, \emph{proposition}, and \emph{conversation}. Properties are also represented as nodes, and any node can contain an internal subgraph $\G_v$, making the representation hierarchical.
% Not "identities are never guessed" (archival persons are named from speech and appearance, Supp. I)
% and not "timed, evidenced relations" (visual property edges cite no ASR/OCR record by rule).

\noindent\textbf{Fact type and modality.}
As flat triplets cannot distinguish direct visual facts from spoken claims or inferences, each relation $(s,p,o)$ pairs a free-form predicate with a temporal interval $[t_0,t_1]$ and a fact type $\sigma$: \textit{observed} (directly shown in the video, read on screen, or heard as an event, \eg speaking), \textit{reported} (stated by a speaker), \textit{inferred}, or \textit{uncertain}.
% Schema field: epistemic_status (newsgg/schema/standard.py); values observed / reported / inferred / uncertain.
% Predicates never encode the status (no reported_ prefixes; Supp. D grammar). Dropped from the text for length.

\paragraph{Speech as nested graphs.}
Representing dialogue as flat triplets would treat Gates's claim $q$ in \cref{fig:teaser} as an unattributed direct fact. Instead, each speaker turn is modeled as a conversation node $c$ linked by a top-level edge $(\text{speaker},\allowbreak\texttt{speaks},\allowbreak c)$, while its nested subgraph $\G_c$ records the spoken content as \textit{reported} relations. For example, Chang's first utterance produces $(\text{Chang},\allowbreak\texttt{reports},\allowbreak q)$ and $(q,\allowbreak\texttt{attributed\_to},\allowbreak\text{Gates})$ inside $c$. Relations outside subgraphs are \emph{top-level} and those inside are \emph{nested}; together with nodes and conversations, these form the four \emph{components} evaluated by \metric (\cref{sec:metric}).

\paragraph{Evidence and pixel grounding.}
To make extracted facts verifiable, evidence sets $e\in\mathcal{E}$ link claims and relations to supporting ASR and OCR records, while on-screen text is represented through relations attached to the graphic displaying it, \eg $(\text{caption},\allowbreak\texttt{names},\allowbreak\text{Dimon})$. Finally, each track $\tau\in\mathcal{T}$ localizes a foreground entity using SAM~3 masks within a single shot, meaning an entity appearing across multiple shots spans multiple tracks.
% Tracks are shot-bounded by construction (SAM 3 propagation is clipped to the anchor shot; code
% shot_bounded_frame_window). An entity can also own several tracks inside one shot (gap or visibility
% re-anchors), so do not write "one track per shot".

% Section 4: the EMG-5K benchmark. Sources: facts/data_stats.md (§1-12, 14), facts/data_pipeline.md (§2-8).
% NOTE-FOR-EDITOR: confirm the public annotator naming "GPT-5.6 through OpenAI Codex" with the user.
%   Packets ran either in Codex CLI sessions or through a direct API executor with the same model and
%   validation (data_pipeline.md §5.3). CITE-NEEDED: GPT-5.6 / OpenAI Codex (no key in references.bib).
% Modality shares in the text are inclusion shares (overlapping); Fig. 2d shows exclusive sets.
\section{The \dataset Benchmark}
\label{sec:dataset}

% Fig. 2: EMG-5K statistics. Built by scripts/fig_stats.py (data in data/*.csv).
% NOTE-FOR-EDITOR: panel (b) shows politics 34.8% and war/conflict 10.7% (1,790 and 552 of 5,137 =
% 34.845% and 10.746%). The spine (sec. 5.7) rounds the two-decimal values a second time and gets
% 34.9% and 10.8%; the text should use 34.8% and 10.7%.
% NOTE-FOR-EDITOR: panel (d) counts each relation once, by its exact set of cited modalities
% (audio only 63.7%, OCR only 19.9%, visual only 10.0%, more than one 5.6%). The spine's
% "audio 69.1%, OCR 25.1%, visual 10.7%" are inclusion shares (any relation that cites the
% modality). Both are correct; keep the text clear about which one it quotes.
\begin{figure*}[t]
  \centering
  \includegraphics[width=\textwidth]{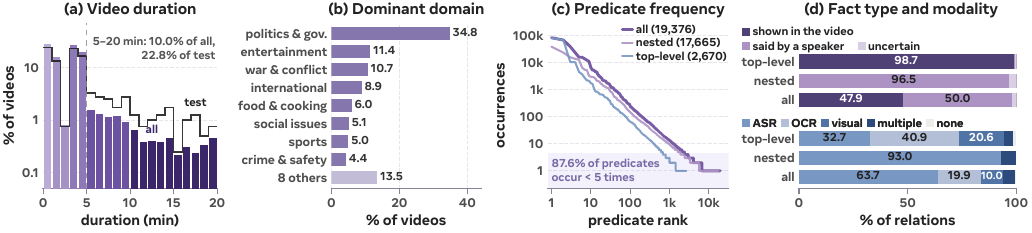}
  \vspace{-20pt}
  \caption{\dataset statistics.
  (a)~Durations are bimodal, and the test split oversamples videos of 5\,min or
  longer. (b)~Dominant domain per video. (c)~Predicate rank--frequency. (d)~Fact type follows nesting: top-level facts are shown in the video and nested ones said by a speaker.}
  \label{fig:stats}
  \vspace{-15pt}
\end{figure*}

\subsection{Sources and preprocessing}
\label{sec:data-sources}

\dataset comprises 5,137 videos lasting up to 20\,min (281.9\,h total, \cref{fig:stats}a) collected from 17 sources spanning news, briefings, hearings, shows, cooking, and sports, where key information is conveyed through speech and on-screen text.
For each video, we extract frames, shot boundaries (continuous camera takes), timestamped speech transcripts (ASR), and on-screen text (OCR). Each transcript segment and text span is assigned a unique identifier referenced by the graph evidence (Supp.~A).
% Agentic-loop emphasis (author request 2026-11-15): fix rates from facts/data_pipeline.md 5.2 (grounding_repair 3,091 videos
% = 60.2%, chunk_repair 1,734 = 33.8%, final_repair 656 = 12.8%; Supp. B tab:supp_stages).
% Sources (16 YouTube channels + Democracy Now!, 45% of videos / 54% of hours / 153 of 400 test videos), frame rate and cap,
% PySceneDetect / Whisper large-v3 / RapidOCR settings and their citations, and shot statistics are in Supp. A
% (supp:sources, supp:preproc); moved there 2026-11-14 at the author's request (too technical for the main text).

\subsection{Agentic annotation}
\label{sec:data-annotation}

% NOTE-FOR-EDITOR (2026-11-13): the author now edits this figure in draw.io (figures/pipeline.drawio, exported to
% figures/pipeline.pdf on Overleaf, commit 59be87e). Do NOT regenerate it with scripts/fig_pipeline.py, which no longer
% matches the author's version.
% Fig. 3: agentic annotation pipeline (column width). Built by scripts/fig_pipeline.py.
% NOTE-FOR-EDITOR: the figure shows the dominant 60 s chunk window; 515 of 5,137 videos (10.0%) used
% 30 s windows. Sec. 4.2 already discloses this ("30 s for 10% of videos"); keep it there if that text changes.
% NOTE-FOR-EDITOR: the caption matches the redrawn figure (real-frame mask-review inset with c2 selected);
% the dashed "fix and re-check" loop is labeled in the figure and described in Sec. 4.2. "GPT-5.6 through OpenAI Codex" is named in Sec. 4.2; confirm public
% naming with the PI (no citation key exists for GPT-5.6 / Codex).
% NOTE-FOR-EDITOR: the inset is one real corpus track (video 5b9BdQHyI1g, trk_0012, frame 92): the three
% text-prompted SAM 3 candidates and the agent's recorded decision (select c2; "candidates 0 and 1 cover
% Hillary Clinton and an audience member"). Assets + provenance: data/qual/5b9BdQHyI1g/sam_review/.
\begin{figure}[t]
  \centering
  \includegraphics[width=\linewidth]{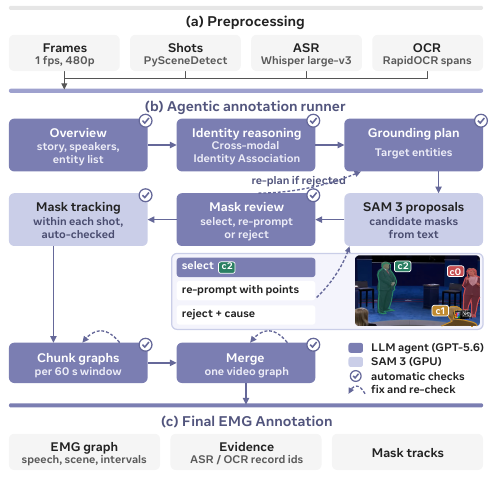}
  \vspace{-30pt}
  \caption{\textbf{Agentic annotation pipeline.} Inset (real frame): mask review selects one SAM~3 proposal (c2), re-prompts or rejects.}
\vspace{-5pt}
  \label{fig:pipeline}
\end{figure}

% Numbers: data_pipeline.md §5.2 (stages), §5.5 (128,327 review decisions; 147,665 required appearances),
%   §5.6 (0 errors on all 5,137), §8.1 (30 s windows for 515 videos). Checks: code
%   newsgg/schema/validator.py + graph_checks.py (44 violation codes, 28 error / 16 warning; each violation =
%   severity, code, message, element id), strict stage models (extra="forbid"), stage rules in the packets
%   (e.g. VISUAL_RELATION_OUTSIDE_SHARED_VISIBILITY, OCR dispositions); fix packets carry the candidate
%   answer and the blocking violations. Fix limits and warning handling vary by recorded per-video
%   pipeline_config.json (not the checked-in agentic_codex.yaml): repair_on_warnings is true for 1,314
%   videos, where all warnings except ORPHAN_ENTITY / UNREACHABLE_ENTITY / DISCONNECTED_GRAPH block, so
%   do not write "warnings are only logged" here. Mask gates: grounding/temporal_tracking.py. Full
%   description in Supp. B (supp:validators).
\paragraph{Adaptive, agentic annotation.}
Most existing SGG datasets are annotated using fixed manual~\cite{krishna2017visual,ji2020action,shang2019annotating,yang2023panoptic} or automatic~\cite{gao2026synthetic} pipelines that apply a rigid sequence of steps to each image or clip, extracting boxes or masks and then predicting predicates from a closed set. Because each step executes only once, early mistakes such as an inaccurate mask propagate unchecked to all subsequent stages. Instead, we formulate annotation as an adaptive agent loop (\cref{fig:pipeline}). A deterministic controller assigns one subtask at a time to the agent (GPT-5.6) along with the required frames, speech, and on-screen text, and validates every output against its schema and, for graphs, 44 structural rules (Supp.~B). When validation fails, the controller returns the violated rules and error locations so the agent can repair only those issues before re-checking. These adaptive repairs occur frequently: the agent re-planned grounding in 60.2\% of videos, repaired chunk graphs in 33.8\%, and repaired merged graphs in 12.8%.

\paragraph{Identity resolution first.}
Because a person may be named in speech, captioned on screen, and visible across multiple shots, all corresponding masks and graph facts must refer to a single unified entity. Resolving identities independently per shot or chunk would fragment the same person into duplicate nodes. Before segmentation begins, the agent therefore maintains a running entity list, resolves identities jointly across visual appearance, speech, and on-screen text, and enumerates the foreground entities present in each shot.

\paragraph{Closed-loop grounding.}
Text prompts passed to SAM~3~\cite{carion2026sam3} can select the wrong person in a crowd or segment only part of a target, and an unverified mask would misground that entity across later stages. To prevent this, the agent reviews every mask proposal: it selects a candidate (81.2\% of 128,327 decisions), re-prompts with point clicks (14.5\%), or rejects all proposals (4.3\%). Each required (entity, shot) appearance is then tracked across frames (64.1\% of 147,665) or excluded with a documented reason, and tracked masks undergo size filtering.

\paragraph{Coverage checks.}
When generating graphs for long videos, an LLM can omit spoken or on-screen content or assert a visual relation during intervals when an entity is off-screen. To enforce completeness and visual consistency, the agent generates chunk graphs over 60s windows (30s for 10\% of videos) using frames with mask overlays, timestamped ASR and OCR, the running entity list, and the preceding chunk, before merging them into a full-video graph. Automated checks require every speech segment to belong to a single conversation, every on-screen text span to be represented or explicitly excluded, and every visual relation between tracked entities to fall within intervals where both are visible. 

% TODO(gold numbers): once the gold answers are in, report silver precision per fact kind (strict /
%   lenient), field-level error rates, the salient-recall proxy and Cohen's kappa on the 10
%   double-annotated videos. The 73 (18%) most-repaired test videos (recovery > 2.0, frozen q0.80) were ineligible.

\subsection{Statistics}
\label{sec:data-stats}

% Tab. 1: dataset comparison (writer: w_data).
% Values: facts/data_stats.md §14 and facts/data/dataset_comparison_literature.csv (per-cell notes there).
% Secondary or derived values: VidVRD hours (EASG Tab. 2 only), VidOR hours (OpenVidVRD), Action Genome
% hours (PVSG / EASG tables), VidSitu / MovieGraphs / SVG2 / NEST hours derived (clips x mean length).
% NOTE-FOR-EDITOR: NEST "ID" cell is unverified (characters appear as event arguments; no explicit
%   identity layer confirmed), marked partial. VidVRD hours (3) are only from EASG Tab. 2; re-check both
%   before submission (facts/data_stats.md §16).
% NOTE-FOR-EDITOR: MOMA-LRG (Gao et al., NeurIPS'22 D&B: 1,412 activities, 148 h, 65 predicates, boxes)
%   is omitted because references.bib has no key for it. CITE-NEEDED: MOMA-LRG.
\begin{table}[t]
\centering
\caption{\textbf{Comparison with video scene-graph and situation datasets.} \#Pred.: distinct
predicates (EMG-5K: distinct strings, EASG: relations + verbs). Spch.: structured speech. ID: named
identities. Fact type: shown in the video \vs said by a speaker. Pixel: grounding (traj.: box trajectories,
EMG-5K: foreground entities). Time: timed relations.
{\color{moeneutral}$\circ$}: partial, $^{\dagger}$automatic labels, $\sim$clips
$\times$ mean length. \#Vid.: clips (VidSitu, MovieGraphs) or movies (NEST).}
% Partial cells: Action Genome / EASG time = sampled keyframes only; VidSitu ID = co-reference without
% names; MovieGraphs speech = dialogue as input, not structured; NEST ID = characters as event arguments.
\label{tab:compare}
\vspace{-6pt}
\scriptsize
\setlength{\tabcolsep}{2.1pt}
\renewcommand{\arraystretch}{1.05}
\newcommand{\cmppart}{{\color{moeneutral}$\circ$}}
\resizebox{\columnwidth}{!}{%
\begin{tabular}{@{}lrrrcccccc@{}}
\toprule
\textbf{Dataset} & \textbf{\#Vid.} & \textbf{Hours} & \textbf{\#Pred.} & \textbf{Spch.} & \textbf{OCR}
  & \textbf{ID} & \textbf{Fact type} & \textbf{Pixel} & \textbf{Time} \\
\midrule
VidVRD~\cite{shang2017video}           & 1,000 & 3          & 132      & \xmark   & \xmark & \xmark   & \xmark & traj.  & \cmark \\
VidOR~\cite{shang2019annotating}       & 10K   & 98.6       & 50       & \xmark   & \xmark & \xmark   & \xmark & traj.  & \cmark \\
Action Genome~\cite{ji2020action}      & 10K   & 82         & 25       & \xmark   & \xmark & \xmark   & \xmark & box    & \cmppart \\
PVSG~\cite{yang2023panoptic}           & 400   & 9          & 57       & \xmark   & \xmark & \xmark   & \xmark & mask   & \cmark \\
Ego4D-EASG~\cite{rodin2024action}      & 221   & 11.4       & 16+219   & \xmark   & \xmark & \xmark   & \xmark & box    & \cmppart \\
VidSitu~\cite{sadhu2021visual}         & 29K   & $\sim$80   & 1.5K     & \xmark   & \xmark & \cmppart & \xmark & \xmark & \cmark \\
MovieGraphs~\cite{vicol2018moviegraphs}& 7,637 & $\sim$94   & free     & \cmppart & \xmark & \cmark   & \xmark & \xmark & \cmark \\
SVG2$^{\dagger}$~\cite{gao2026synthetic}  & 636K  & $\sim$2.7K & open     & \xmark   & \xmark & \xmark   & \xmark & mask   & \cmark \\
NEST$^{\dagger}$~\cite{asgarov2026nest}   & 1,005 & $\sim$1.6K & PropBank & \cmark   & \xmark & \cmppart & \xmark & \xmark & \cmark \\
\midrule
\oursrow \textbf{\dataset}$^{\dagger}$ (ours) & 5,137 & 281.9 & 19,376 & \cmark & \cmark & \cmark & \cmark & mask & \cmark \\
\bottomrule
\end{tabular}}
\vspace{-18pt}
\end{table}

\paragraph{Scale and vocabulary.}
\dataset contains 461,081 nodes and 473,444 relations (229,834 at the top level), averaging 55.3 facts per minute. Among 19,376 unique predicate strings (2,670 at the top level), 87.6\% appear fewer than five times, whereas the 50 most common predicates account for 79.4\% of all instances (\cref{fig:stats}c). Overall, \dataset provides more video hours than all human-annotated datasets in \cref{tab:compare}, while larger synthetic corpora such as SVG2~\cite{gao2026synthetic} and NEST~\cite{asgarov2026nest} lack OCR and fact-source annotations.\paragraph{Most annotated facts come from speech and on-screen text.}
Across all relations, 69.1\% are supported by speech evidence, 25.1\% by OCR, and 10.7\% by visual evidence, with overlapping modality assignments (\cref{fig:stats}d shows mutually exclusive sets). Fact type $\sigma$ aligns with graph nesting in all but 2.5\% of relations, while 96.7\% of relations include temporal intervals and 88.9\% include explicit evidence links. Furthermore, 48.3\% of person nodes carry proper names and 65.6\% of speaker-linked conversations involve a named speaker, while the 122,503 SAM~3 tracks ground 34,025 entities, including 57.4\% of all persons.
% Splits, task and protocols: Sec. 7.1 (sec:exp-setup) in brief, Supp. A (supp:splits) in full.
% Sec. 4.4 (subsection of the benchmark section since 2026-11-13, author request): EMG-Score. Facts: facts/metric.md
% (code-level definitions; constants in its Sec. 11). All reported scores use the lexical similarity backend.
\subsection{\metric}
\label{sec:metric}

% Tab. 2: metric meta-evaluation (column width).
% Source: facts/metric.md Sec. 9.1 (perturbation suite re-run with the current scorer, lexical backend;
% S/perturb_current_lexical/summary.json). EMG-Score = dataset-level pooled balanced score; label-level
% columns = per-video means of the repo's legacy entity / relation evaluators (stored_old_*_macro).
% Rows shown: 2 of 5 meaning-preserving and 8 of 11 meaning-altering edits. Omitted (full table in the
% supplement): identity copy 100.0/100.0/100.0, id renaming + shuffle 100.0/100.0/100.0, alias reordering 100.0/100.0/100.0,
% identity merge 88.5/97.8/99.2, identity split 89.2/100.0/99.2, relations duplicated x3 75.0/50.0/100.0.
\begin{table}[t]
\centering
\caption{\textbf{Metric meta-evaluation} on perturbed ground-truth graphs of 50 videos (10 of 16 edits, all in Supp.~C). $^{\dagger}$Label-level matching without identity or time
(per-video mean).}
\label{tab:meta}
\vspace{-6pt}
\footnotesize
\setlength{\tabcolsep}{4pt}
\renewcommand{\arraystretch}{0.98}
\begin{tabularx}{\linewidth}{@{}Xccc@{}}
\toprule
\textbf{Perturbation} & \textbf{\metric} & \textbf{Rel.\,F1}$^{\dagger}$ & \textbf{Ent.\,F1}$^{\dagger}$ \\
\midrule
\grouprow{4}{Meaning-preserving (ideal: 100)}
\rowindent Synonym / inverse predicates  &  98.4 &  51.8 & 100.0 \\
\rowindent Time jitter $\pm$1\,s         &  99.2 & 100.0 & 100.0 \\
\grouprow{4}{Meaning-altering (ideal: $<$100)}
\rowindent Predicate negation            &  50.0 & 100.0 & 100.0 \\
\rowindent Intervals shifted +500\,s     &  31.1 & 100.0 & 100.0 \\
\rowindent Fact-type flip (shown\,$\leftrightarrow$\,said) & 75.5 & 100.0 & 100.0 \\
\rowindent Nesting flattened             &  54.0 & 100.0 & 100.0 \\
\rowindent Speaker swap                  &  80.4 &  96.6 & 100.0 \\
\rowindent Proper names swapped          &  69.7 & 100.0 & 100.0 \\
\rowindent Identity split (one person)     &  89.2 & 100.0 &  99.2 \\
\rowindent +50 random nodes and relations &  82.1 &  73.2 &  73.2 \\
\bottomrule
\end{tabularx}
\vspace{-15pt}
\end{table}

To evaluate \emgs reliably, a metric must respect entity identity, temporal bounds, graph nesting, and negation, while penalizing over-generation and balancing contributions across graph components (Supp.~J). These requirements make the traditional recall-based SG metrics unreliable.

\paragraph{One-to-one alignment.}
Because a predicted graph $\G$ and the ground truth $\Gt$ may differ in node IDs, surface names, and timestamps, we align them one-to-one following Smatch~\cite{cai2013smatch}, which ensures that duplicate predictions are counted as errors. Each candidate node pair receives a similarity score $s_0=\mathrm{tc}\cdot\ell\cdot\omega$, combining type compatibility, label similarity (favoring proper names), and temporal co-occurrence. We apply Hungarian assignment~\cite{kuhn1955hungarian} hierarchically to align conversations first, followed by top-level nodes, and finally nested nodes within each matched conversation. Once endpoints are aligned (allowing either direction $\psi$), relation pairs receive a soft match score $m=\rho_\psi\,f_t\,f_{\mathrm{st}}\,f_{\mathrm{sc}}$. Here, predicate similarity $\rho_\psi$ handles inverse relations while zeroing out negation or antonym mismatches; $f_t=\min(1,\tiou/0.5)$ measures overlap over intervals dilated by 1\,s; and $f_{\mathrm{st}},f_{\mathrm{sc}}\in[0.5,1]$ discount errors in fact type or parent conversation. All matching rules operate purely at the lexical level.

\paragraph{Balanced score.}
Under a pooled soft F1 across all facts (\emgf), omitting harder relations can paradoxically raise the overall score: adding a fact with expected soft match $q$ increases an overall F1 of $F$ if and only if $q>F/2$. Because easier node and conversation matches lift the whole-graph $F$, moderately accurate relations are penalized when included. To prevent easy components from masking relation errors, \metric averages F1 separately over the nonempty components $c\in\mathcal{I}\subseteq\comps$ (nodes, conversations, top-level relations, and nested relations; \cref{sec:emg}):
\begin{equation}
  \text{\metric}(\G,\Gt)=\frac{1}{|\mathcal{I}|}\sum_{c\in\mathcal{I}}F_c,\quad
  F_c=\frac{2\,\TP_c}{n^P_c+n^G_c}.
  \label{eq:score}
\end{equation}
where $\TP_c$ sums the matched soft scores and $n^P_c$ and $n^G_c$ count predicted and ground-truth items pooled across videos. Under \cref{eq:score}, each relation competes solely within its own component (evidence and identity tracking scores are reported in Supp.~C and E).

% Embedding sentence: pre-registered 105a (R/sem_105a_qwen3emb8b), primary embed_a01_classmax; gains 0.49 (SFT-2B single)
% to 1.09 (MemAgent-9B) over the 11 trained rows; tau_b 0.964 over main11_tab3 (Tab. 5 minus 122B and the two 9B RL rows,
% graph-only PRPO = 3-seed mean); only discordant pair GiGPO/SFT-9B; 122B and the 9B RL rows keep their places.
% LLM judge: pre-registered 105b (R/sem_105b_llmjudge), adjudicated_strict (selected by the probe validity rule); gains 0.61
% (SFT-2B single) to 0.88 (SFT-9B) over the 10 judged trained rows; tau_b 1.000 over main11_tab3; the 12 judged rows of
% Tab. 5 (all but 122B and MemAgent-9B) keep their order. Co-primary entity_only (0.61-1.34) is in supp:simsens.
\paragraph{\metric reacts to meaning, not form.}
A reliable graph metric should tolerate surface paraphrases while penalizing negation, temporal shifts, and fact-type flips. Across 16 perturbation types applied to ground-truth graphs from 50 videos (\cref{tab:meta}), meaning-preserving edits keep \metric at ${\ge}\,98.4$, whereas all 11 meaning-altering edits reduce it to ${\le}\,89.2$. By contrast, exact label-level relation F1 stays at 100.0 under 6 meaning-altering edits and drops to 51.8 under valid synonyms from our lexicon. Replacing lexical matching with Qwen3-Embedding-8B similarity or a strict LLM paraphrase judge raises trained model scores by only 0.5--1.1 points and preserves the system ranking in \cref{tab:main}. Finally, \metric aligns with downstream LLM-based graph QA and fact verification across 13 evaluated systems: average scores per method type rise strictly from zero-shot to RL, yielding Kendall's $\tau_b$ correlations of 0.77 and 0.65 with method tier, respectively (Supp.~C).

\section{Streaming \emg Generation}
\label{sec:method}

\begin{figure*}[t]
  \centering
  \includegraphics[width=\textwidth]{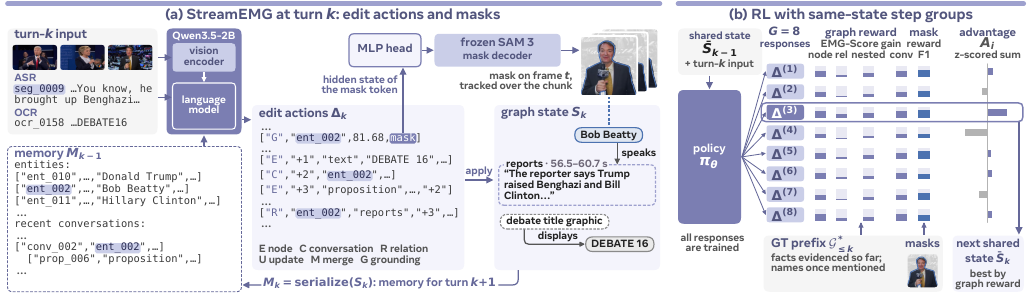}
  \vspace{-20pt}
  \caption{\textbf{Streaming \emg generation with \model.} \textbf{(a)}~At turn $k$, the model reads the
  chunk and the memory $M_{k-1}$ and writes edit actions $\Delta_k$, and $\mathrm{apply}$ yields $S_k$, the next
  memory. Each mask token goes through an MLP head to the frozen SAM~3 decoder. \textbf{(b)}~Step groups: $G{=}8$ responses to one shared state
  get the graph reward (\cref{eq:reward}) plus a mask reward, and the best state is shared at turn $k{+}1$.}
  \label{fig:method}
\vspace{-15pt}
\end{figure*}

% Tab. (Sec. 6.1): the edit actions. Grammar: P/newsgg/emgrl/delta.py (E/C/R/U/M builders, format v1.1) and
% grounded_ts.py (G, format ts_a: ["G", ref, t, "<TS>"]); field rules and the box variant: Supp. D (tab:supp_delta).
% E/C/R/G examples: the turn-1 reply of StreamEMG (run 061) on test video 5b9BdQHyI1g, as in Fig. 4a
% (data/method_example_061_5b9BdQHyI1g.json raw_text), abbreviated. The U and M examples are illustrative, built from
% Fig. 4a memory ids: 061 writes no U or M action on test (0 of 83,526 actions; SFT-2B 14 U and 60 M of 152,736).
% Arguments omit the leading id slot of E/C (always a temporary id, delta.py _temp_id); the caption states it.
% The mask token ("<TS>" in the raw output) is shown as a \maskchip reading "mask", as in Fig. 4a.
\begin{table}[t]
\centering
\caption{\textbf{Edit actions} from \cref{fig:method}a (\texttt{U}, \texttt{M} illustrative).
\texttt{E}/\texttt{C} open with a temporary id, and nested \texttt{E}/\texttt{R} end with their conversation.}
\label{tab:actions}
\vspace{-6pt}
\scriptsize
\setlength{\tabcolsep}{1.5pt}
\renewcommand{\arraystretch}{0.95}
\newcommand{\actex}[1]{{\fontsize{5.8}{7}\selectfont\ttfamily #1}}
\newcommand{\actel}{{\rmfamily\dots}}
\newcommand{\maskchip}{{\setlength{\fboxsep}{0.6pt}\colorbox{emgdiaactive}{\textcolor{white}{mask}}}}
\begin{tabular}{@{}l >{\raggedright\arraybackslash}p{3.25cm} l@{}}
\toprule
\textbf{Action} & \textbf{Arguments} & \textbf{Example} \\
\midrule
\texttt{E}~node & type, name, proper name, aliases & \actex{["E","+3",\actel,"+2"]} \\
\texttt{C}~conversation & speaker, interval, evidence ids & \actex{["C","+2","ent\_002",\actel]} \\
\texttt{R}~relation & subject, predicate, object, interval, fact type, modalities, evidence ids
  & \actex{\begin{tabular}[t]{@{}l@{}}["R","ent\_002",\\\ "reports","+3",\actel]\end{tabular}} \\
\texttt{U}~update & node, field (name, proper name, alias or type), value & \actex{["U","ent\_002","alias",\actel]} \\
\texttt{M}~merge & kept node, duplicate node & \actex{["M","ent\_001","ent\_013"]} \\
\texttt{G}~grounding & entity, frame time $t$, mask token & \actex{["G","ent\_002",81.68,\maskchip]} \\
\bottomrule
\end{tabular}
\vspace{-20pt}
\end{table}

\subsection{Streaming graph editing}
\label{sec:method_form}

\paragraph{Chunk-wise sequential graph editing.}
Generating the graph of a long video in a single pass exceeds context limits, whereas regenerating the full graph at every step is computationally wasteful and prone to temporal inconsistency. Instead, \model processes one video chunk at a time and incrementally updates its generated graph, which serves as its sole memory (\cref{fig:method}a). At turn $k$, the policy receives the current chunk's video frames, ASR, and OCR $x_k$ together with a bounded text serialization of the current graph memory $M_{k-1}$, and emits edit actions $\Delta_k$ (\cref{tab:actions}) executed by a deterministic $\mathrm{apply}$ algorithm:
\begin{equation}
\Delta_k\sim\pi_\theta(\cdot\mid x_k,M_{k-1}),\quad S_k=\mathrm{apply}(S_{k-1},\Delta_k).
\label{eq:stream}
\end{equation}

\paragraph{Temporary identifiers for new nodes.}
As earlier nodes pruned from the bounded memory or merged during updates still occupy permanent identifiers (\eg \texttt{ent\_014}), the model cannot safely guess which IDs remain unused without risking silent collisions with existing nodes. Each response therefore assigns temporary local identifiers (\texttt{+1}, \texttt{+2}, \dots) to newly created nodes so that subsequent actions within the same turn can reference them (\eg linking claim \texttt{+3} inside a newly created conversation \texttt{+2}; \cref{fig:method}a), and $\mathrm{apply}$ maps each temporary ID to the next available permanent identifier.

\subsection{Two-Stage Training: SFT and Multi-Turn RL}
\label{sec:method_sft}
\label{sec:method_rl}

\paragraph{SFT on ground-truth edit trajectories.}
Since zero-shot open MLLMs frequently produce syntactically invalid edits (\cref{sec:exp-main}), we first initialize the policy via supervised fine-tuning (SFT) on ground-truth edit actions. For each chunk $k$, the target sequence $\Delta^*_k$ encodes new facts in that chunk using \texttt{E}, \texttt{C}, and \texttt{R} actions with timestamps clipped to the chunk boundaries, using temporary IDs for newly introduced nodes and permanent IDs for existing ones. Proper names are withheld until they first appear in ASR or OCR. Replaying these target trajectories reconstructs the silver graphs at 99.9 \metric, and SFT maximizes their log-likelihood conditioned on the ground-truth memory $M^*_{k-1}$:

\begin{equation}
  \mathcal{L}_{\mathrm{SFT}}(\theta)=-\textstyle\sum_{t}\log\pi_\theta\big(\Delta^*_{k,t}\mid x_k,M^*_{k-1},\Delta^*_{k,<t}\big).
  \label{eq:sft}
\end{equation}
To prepare the model for imperfect self-generated memories at test time, 30\% of training turns ($k{\ge}1$) present a corrupted memory containing duplicate entities, blanked names, or dropped aliases, paired with target actions that repair the errors (Supp.~D).

\paragraph{RL with a time-causal, component-balanced reward.}
Because SFT trains exclusively on teacher-forced trajectories, we subsequently fine-tune the policy via multi-turn reinforcement learning (RL) on its own rollout states. Each turn $k$ is rewarded by the step-wise gain in a potential function $\pot_k(S)=\text{\metric}(S,\Gpre{k})$ (\cref{eq:score}) evaluated on the ground-truth prefix, minus penalties $\nu_k$ for invalid actions and $u_k$ for unterminated responses:
\begin{equation}
r_k=\pot_k(S_k)-\pot_{k-1}(S_{k-1})-\lambda,\nu_k-\beta,u_k.
\label{eq:reward}
\end{equation}
Evaluating turn $k$ against the full-video graph $\Gt$ would unfairly penalize the policy for unobserved future facts and encourage guessing; instead, our potential is strictly time-causal, with $\Gpre{k}$ restricted to facts evidenced in chunks $0,\dots,k$. Since $\Gpre{k}=\Gt$ at the final chunk, telescoping sums ensure that cumulative turn rewards equal the final video-level \metric minus penalties, preserving the true objective via potential-based shaping~\cite{ng1999policy}. Moreover, because relations are substantially harder to predict than nodes or conversations, a pooled micro-F1 potential can reward omitting relations (\cref{sec:metric}), while an unweighted additive potential degrades relation accuracy (\cref{tab:reward}).

\paragraph{Credit assignment over same-state step groups.}
\label{sec:method_credit}
In multi-turn RL, comparing rollouts across different turns conflates action quality with the underlying state value. Hence, we sample a group of $G$ candidate responses $\Delta^{(i)}_k$ at turn $k$ from a single shared state $\bar S_{k-1}$. Each candidate receives the graph reward combined with a spatial mask reward $m^{(i)}_k$ (\cref{sec:method_ground}), yielding the group-normalized advantage
\begin{equation}
  \tilde r^{(i)}_k=r^{(i)}_k+\lambda_{\mathrm{m}}\,m^{(i)}_k,\qquad
  A_i=\frac{\tilde r^{(i)}_k-\operatorname{mean}_{j}\tilde r^{(j)}_k}{\operatorname{std}_{j}\tilde r^{(j)}_k+\epsilon},
  \label{eq:adv}
\end{equation}
with $\epsilon{=}10^{-6}$ and $\lambda_{\mathrm{m}}{\approx}0.1$. Because all $G$ candidates share $\bar S_{k-1}$, the baseline potential $\pot_{k-1}(\bar S_{k-1})$ cancels out, isolating each response's incremental contribution; the candidate achieving the highest graph reward advances the rollout to $\bar S_k$. We optimize the policy across all group responses with:
\begin{equation}
\begin{aligned}
  \mathcal{J}(\theta)={}&\mathbb{E}\big[\tfrac{1}{\sum_{i\in\mathcal{B}}|\Delta^{(i)}_k|}\textstyle\sum_{i\in\mathcal{B}}\sum_{t}\min\big(\rho_{i,t}A_i,\\
  &\mathrm{clip}(\rho_{i,t},1{-}\varepsilon_{\mathrm{low}},1{+}\varepsilon_{\mathrm{high}})\,A_i\big)\big],
\end{aligned}
\label{eq:prpo}
\end{equation}
where $\rho_{i,t}$ denotes per-token probability ratios over mini-batch $\mathcal{B}$, with clip bounds $\varepsilon_{\mathrm{low}}{=}0.2$ and $\varepsilon_{\mathrm{high}}{=}0.28$~\cite{yu2025dapo}, no KL penalty, and a $10^{-3}$ entropy bonus (RL baselines in \cref{tab:main} are detailed in Supp.~D).

% Tab. 3: main results, protocol A' (all-length SFT init, RL on train videos <= 5 min), test.
% Sources: facts/data/results_T1_main_aprime.csv; zero-shot 122B-A10B = R/zs_qwen35_122b_a10b_{test,val}, 27B val = R/zs_qwen35_27b_val (094a, pre-registered); SFT-2B val 21.5 = R/sft_qwen35_2b_e2_dec_chunked_val (same checkpoint and decode); StreamEMG = run 061 (rl2b_s_prpo_ts_a_l003_gr_chunked_{test,val}
% results.json; <5m / >=5m pooled from per_video.jsonl: 30.66 / 16.69). Graph-only PRPO = 3-seed mean (A' seeds).
% 9B block (author request 2026-11-13): SFT-9B = R/sft_qwen35_9b_e2_chunked_{test,val}; MemAgent-9B = R/rl9b_s_memagent_macro_e2init_chunked_{test,val}
% (graph-only, from SFT-9B); StreamEMG-9B = run 062, R/rl9b_s_prpo_ts_a_l003_gr_chunked_{test,val} (from <TS> SFT-9B). <5m / >=5m pooled from
% per_video.jsonl (same pooling reproduces 061's 30.66 / 16.69): 062 33.06 / 15.74, MemAgent-9B 32.85 / 17.28. Val: 062 28.46, MemAgent-9B 28.22.
% Re-based on 061 and CIs removed by author decision (2026-11-11). Internal paired bootstrap of 061 vs rows
% (not reported): MemAgent +0.6, chunk-column +1.1, GiGPO +1.7, graph-only s1/s2/s3 -0.1/+0.1/+0.7, SFT-2B +4.5.
\begin{table*}[t]
\centering
\caption{\textbf{Streaming \emg generation on \dataset test}.
\model adds a mask reward to grounded SFT, and other RL rows are graph only. \textbf{Bold}/\underline{underline}: best/second trained 2B row.
Component F1 (\cref{sec:metric}): Rel/Nested = top-level/nested relations, Conv = conversations.}
\vspace{-10pt}
\label{tab:main}
\scriptsize
\setlength{\tabcolsep}{5pt}
\renewcommand{\arraystretch}{1.0}
\resizebox{\textwidth}{!}{%
\begin{tabular}{l c cccc c cc c}
\toprule
\multirow{2}{*}{\textbf{System}} & \multirow{2}{*}{\textbf{\metric}} & \multicolumn{4}{c}{\textbf{Component F1}} & \multirow{2}{*}{\textbf{\emgf}} & \multicolumn{2}{c}{\textbf{Test, by duration}} & \multirow{2}{*}{\textbf{Val}} \\
\cmidrule(lr){3-6}\cmidrule(lr){8-9}
 & & Node & Rel & Nested & Conv & & $<$5\,min & $\ge$5\,min & \\
\midrule
\grouprow{10}{Zero-shot (chunked edit actions, predicted memory)}
\rowindent Qwen3.5-9B & 2.8 & 8.8 & 0.1 & 0.1 & 2.1 & 4.3 & 3.4 & 1.8 & 2.9 \\
\rowindent Qwen3.5-27B & 5.3 & 9.8 & 1.9 & 2.2 & 7.2 & 6.2 & 6.1 & 4.2 & 5.5 \\
\rowindent Qwen3.5-122B-A10B & 8.1 & 14.6 & 2.6 & 2.4 & 13.0 & 9.4 & 11.1 & 5.2 & 9.5 \\
\grouprow{10}{Single pass (whole video in one turn, no memory)}
\rowindent SFT-2B & 12.0 & 14.9 & 5.8 & 8.0 & 19.1 & 12.6 & 18.7 & 3.5 & 12.6 \\
\rowindent GRPO-2B~\cite{shao2024deepseekmath} & 17.6 & 23.6 & 9.1 & 12.3 & 25.5 & 18.5 & 27.1 & 6.2 & 20.4 \\
\grouprow{10}{Streaming at 2B (chunked edit actions, predicted memory)}
\rowindent SFT-2B & 19.4 & 25.8 & 10.6 & 9.9 & 31.2 & 19.8 & 28.2 & 10.7 & 21.5 \\
\rowindent RL: GiGPO credit~\cite{feng2025gigpo} & 22.2 & 29.3 & 10.9 & \second{12.8} & 35.6 & 22.7 & 29.5 & 15.0 & 26.0 \\
\rowindent RL: chunk-index credit~\cite{fei2026hymemory,shi2026look} & 22.8 & 30.4 & 11.5 & \best{13.2} & 35.9 & 23.6 & 30.3 & 15.0 & 26.2 \\
\rowindent RL: MemAgent credit~\cite{yu2026memagent} & 23.3 & 30.3 & 12.0 & \second{12.8} & 38.0 & 23.7 & 30.5 & \second{16.4} & 26.2 \\
\rowindent RL: PRPO step groups~\cite{jin2026videomem} (\gprpo) & \second{23.6} & \second{30.9} & \second{12.7} & 12.2 & \second{38.7} & \second{24.1} & \best{31.0} & 16.1 & \best{27.1} \\
\oursrow\rowindent \textbf{\model-2B} (PRPO step groups + mask-token grounding) & \best{23.9} & \best{31.4} & \best{13.0} & 11.9 & \best{39.2} & \best{24.2} & \second{30.7} & \best{16.7} & \second{27.0} \\
\grouprow{10}{Streaming at 9B (chunked edit actions, predicted memory)}
\rowindent SFT-9B & 22.2 & 28.4 & 12.3 & 11.1 & 36.9 & 22.3 & 31.0 & 13.0 & 23.3 \\
\rowindent RL: MemAgent credit~\cite{yu2026memagent} & 25.2 & 31.7 & 13.1 & 13.9 & 42.2 & 25.0 & 32.9 & 17.3 & 28.2 \\
\oursrow\rowindent \textbf{\model-9B} (PRPO step groups + mask-token grounding) & 24.4 & 30.0 & 13.9 & 14.0 & 39.9 & 24.2 & 33.1 & 15.7 & 28.5 \\
\bottomrule
\end{tabular}}
\vspace{-10pt}
\end{table*}

\subsection{Pixel Grounding via Mask Tokens}
\label{sec:method_ground}

\paragraph{Decoupled mask decoding.}
Because text-based bounding boxes provide coarse localization and can notably increase generation length, we train the model to predict a dedicated mask token in the grounding actions (\texttt{G}). Following LISA~\cite{lai2024lisa}, a lightweight MLP head projects this token's hidden state into prompt embeddings for the frozen SAM~3~\cite{carion2026sam3} decoder, which propagates the predicted mask across the chunk. During SFT, the MLP head is trained end-to-end with a pixel mask loss. During RL rollouts, because our inference pipeline does not expose intermediate hidden states, we keep the MLP head frozen and guide the policy to emit accurate \texttt{G} tokens through the mask reward $m_k$, defined as the IoU-weighted F1 between decoded masks and silver ground-truth tracks (\cref{eq:adv}).
\section{Experiments}
\label{sec:exp}

% Fig. 5 (redesigned 2026-11-13, author request): built by scripts/fig_analysis.py. Test split, A' protocol.
% PDF is 6.875 x 1.72 in (1:1). StreamEMG = run 061 (rl2b_s_prpo_ts_a_l003_gr).
% (a) EMG-Score x100 by duration bucket: data/results_fig_bucket_scores.csv (unchanged panel).
% (b) Input tokens per turn of 061 on the 91 test videos >= 5 min, per minute into the video:
%     data/fig5_memory_efficiency.csv (exact token counts from decoded prompt_ids; provenance in
%     data/fig5_memory_efficiency.json). Per-turn prompt 6.1k-7.4k for minutes 1-18 (n >= 10 videos);
%     whole video so far (same per-chunk encoding, overlaps once) 42.9k at minute 18 = 6.8x (the panel's
%     ratio arrow sits at minute 18, the last bin with >= 10 videos); graph memory
%     (capped render) <= ~1.1k mean; full graph = uncapped render of the same state. Whole-video curve is a
%     token count, not a model run.
% (c) Full-video EMG-Score x100, short (>= 5 chunks, n=154) / long-form sources (n=89):
%     zero-shot 27B 7.4 / 4.3 (4.2514); zero-shot 122B 11.6 / 5.2; SFT-2B chunked 31.8 / 10.6; StreamEMG 34.4 / 16.7
%     (data/results_T5_source_groups.csv; pooled balanced EMG-Score from R/<run>/per_video.jsonl).
% The old memory-gap panel is Fig. S3 in the supplement (scripts/fig_memgap.py, fig:supp_memgap).
\begin{figure*}[t]
  \centering
  \includegraphics[width=\textwidth]{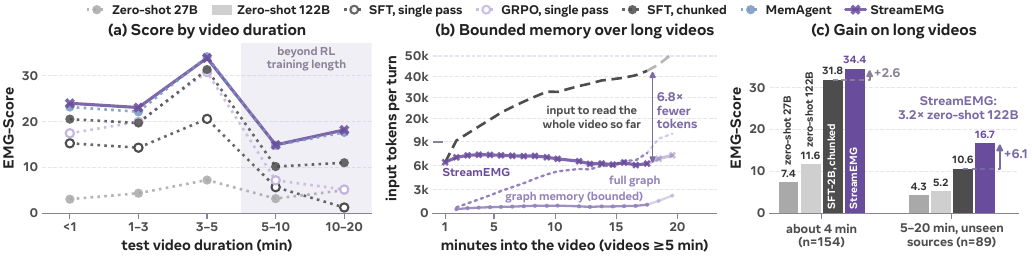}
  \vspace{-20pt}
  \caption{\textbf{\model scales to long videos with bounded memory} (test). (a)~\metric by duration.
  (b)~Input tokens per turn (faint: ${<}10$ videos). Full graph: memory without limits.
  (c)~Full-video \metric, with arrows for \model minus chunked SFT-2B.}
  \vspace{-10pt}
  \label{fig:analysis}
\end{figure*}

\subsection{Setup}
\label{sec:exp-setup}

% Implementation details (2026-11-15, author request), checked against the run configs: SFT = sft_qwen35_{2b,9b}_ts_a_l003
% (resolved config: 2 epochs, train_batch_size 64, 554 steps, AdamW, cosine, warm-up 0.03, lr 2e-5 / 1e-5,
% freeze_vision=tower; all-length data, 17,759 turns from 4,453 training videos, Supp. D); RL = runs 061 / 062
% (rl{2b,9b}_s_prpo_ts_a_l003_gr; resolved configs identical except the init and vLLM TP 1 / 2: train_short, 100 steps,
% train_batch_size 12, G 8, actor lr 1e-6 constant, clip 0.2 / 0.28, entropy_coeff 1e-3, use_kl_loss and
% use_kl_in_reward False, response 4,096, 1 node x 8 H200; rollouts sample at T 1.0, so "greedily" is test time only).
% Test decode of both: --temperature 0 --repetition-penalty 1.05 --loop-guard --max-tokens 4096. "for EMG generation"
% keeps the task here (the intro points to sec:exp-setup for it). Not stated for space: SFT + RL GPU-h 9.4 + 22.1 = 31.5
% (9B 22.4 + 38.3 = 60.7; Supp. D, tab:supp_compute); 91 of the 400 test videos are >= 5 min (Supp. A; Fig. 5 caption).
\noindent\textbf{Implementation details.}
We instantiate \model and \model-9B by fine-tuning Qwen3.5-2B and Qwen3.5-9B~\cite{qwenteam2026qwen35} alongside a frozen SAM~3 mask decoder~\cite{carion2026sam3}, implemented in verl~\cite{sheng2025hybridflow} and vLLM~\cite{kwon2023vllm} on 8 H200 GPUs (Supp.~D). At each turn, the model processes a 60s chunk (up to 24 frames, ASR, OCR, and video metadata) and generates up to 4,096 tokens using greedy decoding at test time. During SFT, we keep the vision encoder frozen and train for 2 epochs with a batch size of 64 across videos of all lengths (with a short-video setting restricted to clips under 5\,min), using AdamW and a cosine learning rate schedule of $2{\times}10^{-5}$ for 2B and $10^{-5}$ for 9B. Subsequent RL training runs for 100 steps with a batch size of 12 videos, sampling $G{=}8$ responses per turn at a learning rate of $10^{-6}$ (\cref{eq:prpo}).

\noindent\textbf{Evaluation.}
We evaluate \emg generation using \metric and measure spatial grounding with mask \grf{}@0.5, defined as the F1 score of predicted entity masks matching silver masks at IoU${\geq}0.5$. \dataset is partitioned into 4,587 training, 150 validation, and 400 test videos, and we consider a performance difference within noise if a paired video bootstrap cannot distinguish it from zero (Supp.~E).

\subsection{Main results}
\label{sec:exp-main}

\noindent\textbf{Zero-shot open MLLMs fail beyond formatting errors.}
Zero-shot Qwen3.5 achieves at most 8.1 \metric (122B-A10B, \cref{tab:main}). On the 27B variant, 72.9\% of generated edit actions are invalid, with 43.5\% of these errors stemming from assigning permanent rather than temporary IDs to new nodes. Even under a relaxed rule that accepts permanent IDs, the 27B model reaches only 14.1 \metric, remaining well behind chunked SFT-2B (Supp.~D, E).

\noindent\textbf{Chunked streaming outperforms single-pass inference.}
Processing videos in chunks improves SFT notably and improves graph-only RL from 17.6 to 23.6, whereas single-pass models degrade sharply on videos of ${\geq}5$\,min (\cref{fig:analysis}a).

\noindent\textbf{Multi-turn RL brings notable gains over SFT stage.}
\model outperforms chunked SFT stage across every graph component, though scaling the number of training videos continues to benefit SFT (Supp.~E).

\noindent\textbf{Step groups match stronger credit-assignment schemes.}
Graph-only PRPO performs within noise of MemAgent-style and chunk-index credit assignment while outperforming GiGPO by 1.4 points (Supp.~E), making it both effective.

% Tab. 4 (main): grounded EMG generation, test, x100; compact view of supp:tab:ground (Supp. E), same numbers.
% Mask = GrF1@0.5, R/<run>/grounding.json overall."gr_f1@0.5".f1 over |B| = 4,596 boxable (chunk, entity) pairs:
% text box SFT sft_qwen35_2b_e2g_chunked_b1_box_test 30.93; + RL (no grounding reward)
% rl2b_s_prpo_e2g_noground_chunked_b1_box_test 32.13; + RL, box reward rl2b_s_prpo_e2g_ground_chunked_b1_box_test 36.13;
% entity name / type prompts sam3text_061_{name,type}_test 35.98 / 32.91 (training-free, on 061's entities, so the
% graph score is 061's); <TS> SFT sft_qwen35_2b_ts_a_l003_chunked_ts_test 30.74; <TS> + RL (no mask reward)
% rl2b_s_prpo_ts_a_l003_chunked_ts_test 34.11 (head frozen during RL, as for 061; re-fit head 34.0 is in Supp. E);
% StreamEMG = 061 rl2b_s_prpo_ts_a_l003_gr_chunked_ts_test 39.19; StreamEMG-9B = 062 rl9b_s_prpo_ts_a_l003_gr_chunked_ts_test 41.19.
% EMG-Score column as in supp:tab:ground. Tube m_vIoU is left out (undefined for the text-prompt rows); the GT-box bound
% (91.7) stays in Supp. E. Grounded rows start from their own grounded SFT (Supp. E).
\begin{table}[t]
\centering
\caption{\textbf{Grounded \emg generation} (test). Mask: \grf{}@0.5 of the frozen
SAM~3~\cite{carion2026sam3} masks from each prompt.}
\label{tab:ground}
\vspace{-6pt}
\footnotesize
\setlength{\tabcolsep}{3pt}
\renewcommand{\arraystretch}{1.0}
\begin{tabular}{@{}ll cc@{}}
\toprule
\textbf{Prompt} & \textbf{Training} & \textbf{Mask} & \textbf{\metric} \\
\midrule
Box as text & SFT & 30.9 & 20.5 \\
 & + RL & 32.1 & 22.8 \\
 & + RL, box reward & 36.1 & 22.5 \\
\midrule
Entity name & none (\model's entities) & 36.0 & 23.9 \\
Entity type & none (\model's entities) & 32.9 & 23.9 \\
\midrule
Mask token & SFT & 30.7 & 19.4 \\
 & + RL & 34.1 & 22.7 \\
\oursrow & + RL, mask reward (\textbf{\model}) & 39.2 & 23.9 \\
\oursrow & same at 9B (\textbf{\model-9B}) & 41.2 & 24.4 \\
\bottomrule
\end{tabular}
% \vspace{-20pt}
\end{table}

\noindent\textbf{Mask-token grounding outperforms text-based bounding boxes.}
\label{sec:exp-ground}%
With a spatial mask reward, \model reaches 39.2 \grf{}@0.5 compared to 36.1 when predicting bounding boxes as text under a box reward (\cref{tab:ground}). Scaling to 9B further improves grounding to 41.2 \grf{}@0.5 while achieving 24.4 \metric.

\subsection{Reward design}
\label{sec:exp-reward}

% Tab. 4: reward design at fixed PRPO step-group structure, train-short protocol, test.
% Source: facts/data/results_T3_reward_ablations.csv; paired deltas S|*_vs_prpo3 in
% results_paired_bootstrap_all.json (rf1_x2, rfull_x2 = 2 seeds pooled; rutil = 1 seed).
\begin{table}[t]
\centering
\caption{\textbf{Reward design} at fixed PRPO structure (test, short-video setting, graph only).
$\Delta$: \vs the reference (first row).
Rel: top-level relation F1. R/t: top-level relation actions per turn.}
\label{tab:reward}
\vspace{-6pt}
\footnotesize
\setlength{\tabcolsep}{3.6pt}
\renewcommand{\arraystretch}{1.05}
\begin{tabular}{@{}l c c c cc@{}}
\toprule
\textbf{Potential $\pot$} & \textbf{Test} & \textbf{$\Delta$ test} & \textbf{$\Delta$ val} & \textbf{Rel} & \textbf{R/t} \\
\midrule
Balanced, $\Gpre{k}$ & 22.6 & -- & -- & 12.7 & 4.96 \\
Micro \emgf & 22.0 & $-$0.6 & $+$0.3 & 11.0 & 3.74 \\
Additive utility & 21.2 & $-$1.4 & $-$0.4 & 8.5 & 1.76 \\
Balanced, full $\Gt$ & 21.9 & $-$0.7 & $-$1.5 & 11.9 & 4.66 \\
\bottomrule
\end{tabular}
\vspace{-15pt}
\end{table}

\noindent\textbf{Per-turn potentials require component balance and causal prefixes.}
Replacing \metric with an additive utility potential (matched score minus 0.25 per unmatched prediction, pooled across all components) lowers overall performance by 1.4 points and collapses top-level relations (Rel F1 drops from 12.7 to 8.5, \cref{tab:reward}), while a pooled micro-\emgf potential similarly degrades Rel F1. Moreover, scoring each turn against the full-video ground truth rather than the causal prefix lowers validation performance by 1.5 points and offers no test gain ($-$0.7).

\subsection{Inputs, memory and errors}
\label{sec:exp-memory}

\noindent\textbf{Speech transcripts provide the strongest input signal.}
Removing ASR at test time drops \model to 7.6 \metric, more than removing OCR or metadata (Supp.~E).

\noindent\textbf{\model relies on a compact, bounded graph memory.}
Removing graph memory at test time drops \model from 23.9 to 15.8 \metric, whereas supplying ground-truth memory (whose entities and proper names \model can copy) raises performance to 35.2. The bounded memory keeps each turn at 6.1k--7.4k tokens, against 43k (6.8$\times$) for the first 18\,min in one pass (\cref{fig:analysis}b). Supp.~E analyzes how errors accumulate on long videos.

\noindent\textbf{Remaining errors stem primarily from entity and speaker attribution.}
\label{sec:exp-errors}%
Oracle fixes show that recovering missed relation subjects and objects would add $+$11.3 \metric and correcting speaker assignments would add $+$5.6, whereas fixing predicates or timestamps on matched relations yields at most $+$0.4 (Supp.~E). 

\subsection{Downstream use of the graphs}
\label{sec:exp-downstream}

% Tab. 7 (main): structured video retrieval, Structural group (C3, C4, C5, C7, C8, C9, C10; 131 of the 171 scored queries),
% nDCG@10 x100, one run per system. Source: R/retrieval_main/paper_table.tsv (metric nDCG@10, column Structural),
% identical to supp:tab:ret-cat (Supp. F). Runs: S-061, S-061-auto, S-ZS122, S-ZS122-lenient, VL8-V1 (best
% Qwen3-VL-Embedding-8B variant on Structural under both relevances; V0 52.8/54.7, V2 59.9/63.4, Dense-QE 59.8/63.0),
% Desc-max (description embedding, best chunk), BM25-Desc-whole (best of the 16 baselines under both relevances),
% LEX-T, S-GT (judge only: silver relevance is defined by the GT graphs). Overall is left out on purpose (pre-registration:
% tables only; kept compact here, full groups in Supp. F).
\begin{table}[t]
\centering
\caption{\textbf{Structured video retrieval} on structural queries (nDCG@10) under judge and
silver (GT-graph) relevance.}
\label{tab:retrieval}
\vspace{-6pt}
\footnotesize
\setlength{\tabcolsep}{4pt}
\renewcommand{\arraystretch}{1.0}
\begin{tabular}{@{}l cc@{}}
\toprule
\textbf{System} & \textbf{Judge} & \textbf{Silver} \\
\midrule
\oursrow \model, hand-written SQL & 79.6 & 81.0 \\
\model, LLM-generated SQL & 72.5 & 75.0 \\
Zero-shot Qwen3.5-122B graphs, standard parser & 63.8 & 61.5 \\
Zero-shot Qwen3.5-122B graphs, after format repair & 74.4 & 76.1 \\
\midrule
Qwen3-VL-Embedding-8B (frames + ASR) & 62.4 & 63.8 \\
Qwen3.5-122B descriptions + text embedding & 59.9 & 59.8 \\
Qwen3.5-122B descriptions + BM25 & 70.5 & 72.5 \\
Transcript keyword matching & 66.9 & 66.8 \\
\midrule
\textcolor{gray}{\textit{GT graphs (reference)}} & \textcolor{gray}{\textit{82.3}} & \textcolor{gray}{--} \\
\bottomrule
\end{tabular}
\vspace{-8pt}
\end{table}

% Main-paper NIAH table (author request 2026-11-14). Values = silver Hit@1 on the primary (N1-N4) needles of the
% pre-registered oracle-boundary fallback, copied from Supp. F tab:supp_niah_main (sources: niah_v1/score_fallback/
% tables/paper_main.tsv and paper_fig_fallback/paper_main_R2_cells.tsv). Row ids: StreamEMG = S061-nometa-oracle;
% LC-TF256, LC-T, VL8-V2', D1', T1', BM25. Omitted here (in Supp. F): adjudicated relevance, R@5, the 1-h distractor
% passes, RAG-LC (1 h only), LC-F256, the context variants, the controls and the GT-haystack label echo.
\begin{table}[t]
\centering
\caption{\textbf{Needle-in-a-haystack search} (Hit@1). \model uses per-video graphs from oracle video boundaries.}
\label{tab:niah}
\vspace{-6pt}
\footnotesize
\setlength{\tabcolsep}{4pt}
\renewcommand{\arraystretch}{1.0}
\begin{tabular}{@{}l ccc@{}}
\toprule
\textbf{System} & \textbf{0.5\,h} & \textbf{1\,h} & \textbf{2\,h} \\
\midrule
\oursrow \model graphs & 87.7 & 86.7 & 85.9 \\
\midrule
Qwen3.5-122B long context, transcript + frames & 84.0 & 81.2 & 78.8 \\
Qwen3.5-122B long context, transcript & 74.5 & 77.5 & 74.3 \\
Qwen3-VL-Embedding-8B (frames + text) & 71.2 & 70.4 & 67.2 \\
BM25 over transcript and on-screen text & 74.5 & 70.8 & 65.6 \\
\bottomrule
\end{tabular}
\vspace{-20pt}
\end{table}

\noindent\textbf{\emgs as a structured video index.}
Searching a video archive requires storing each video in a form that queries can match. A dense video embedding compresses a clip into one vector, which cannot enforce constraints such as who said what or how often something happened, and a natural-language description keeps more content but blurs speakers, order and counts and can only be matched by similarity. An \emg stores the video once as typed facts with speakers, times and evidence, so a query can filter them exactly. To test this, we query \model's generated graphs with hand-written SQL to retrieve relevant videos (Supp.~F). On our primary metric, LLM-judged nDCG@10 on structural queries (\eg quotes and counts), \model reaches 79.6 \vs 70.5 for the best of 16 baselines, BM25 over video descriptions, and 62.4 for a dense video embedding (\cref{tab:retrieval}). Under our pre-registered analysis rule, \emg graphs show an advantage on structural queries and on counting alone, while other categories are comparable; with LLM-written SQL, EMG-based retrieval also matches the best baseline (72.5 \vs 70.5).

\noindent\textbf{Needle-in-a-haystack search.}
A stored representation is only useful if it keeps small details over hours of footage. We therefore evaluate fine-grained retrieval in a needle-in-a-haystack task, where systems must locate a requested fact inside 0.5--2\,h concatenations of test videos (Supp.~F). Given oracle video boundaries, \model achieves the highest Hit@1 at every duration.

\section{Conclusion}
\label{sec:conclusion}

% No limitations paragraph (author request 2026-11-15; CVPR does not require one).
We introduced the task of \emg generation, which extends video scene graphs generation from low-level visual triplets to open-world, informative, and expressive graphs of long multimodal video. We also propose \dataset, built by an adaptive agentic annotation pipeline together with \metric, which  rewards meaning rather than rigid form. Furthermore, we propose a strong baseline method \model, which edits an external graph memory trained with multi-turn RL and a per-turn reward, handles videos of any length and grounds entities in
pixels. Lastly, we show that EMG provides advantage at downstream video retrieval and needle-in-a-haystack search.
% TODO gold numbers: once D/gold/answers/ is filled, report silver precision per fact kind in Sec. 4.

\nocite{deng2025covis}
\nocite{kang2025lp}
\nocite{kang2026causality}
\nocite{kang2026v}

{
    \small
    \bibliographystyle{ieeenat_fullname}
    \bibliography{references}
}

\clearpage
\appendix
\renewcommand{\thesection}{\Alph{section}}
\renewcommand{\thetable}{S\arabic{table}}
\renewcommand{\thefigure}{S\arabic{figure}}
\renewcommand{\theequation}{S\arabic{equation}}
\setcounter{table}{0}
\setcounter{figure}{0}
\setcounter{equation}{0}
\twocolumn[{\centering\Large\bfseries Appendix\par\vspace{1.5em}}]
% Supplementary material (single file for the CVPR submission), \input by supp.tex.
% Sections A-I: A dataset, B annotation pipeline, C metric, D method, E additional results,
% F downstream studies (F.1 retrieval, F.2 needle-in-a-haystack), G credit-assignment attempts,
% H qualitative examples, I LLM usage, licensing, privacy and broader impact.
% Main-paper numbers go through \mainref{<label>}{<fallback>} (defined in supp.tex).

%==================================================================================================
\section{Dataset details}
\label{supp:data}
%==================================================================================================

This section complements Sec.~\mainref{sec:dataset}{3} with the sources, shared inputs, splits
and training settings of \dataset.

\subsection{Sources}
\label{supp:sources}

\dataset targets videos in which speech and on-screen text carry most of the information. To cover such
settings, we collect videos from 17 sources in seven categories (\cref{tab:supp_sources}): sixteen from
YouTube with fixed search queries, and the Democracy Now!\ archive on Archive.org, whose news hours
we cut into clips. Each source has a target duration range, so the corpus covers short
clips and long segments. To keep models from learning the conventions of a few producers, we draw
videos from 1,666 distinct channels and episodes.

\begin{table*}[t]
\centering
\caption{\textbf{Sources of \dataset.} Duration is the target length range, and Test is the number of
test videos. Hours are rounded per row.}
\label{tab:supp_sources}
\footnotesize
\setlength{\tabcolsep}{5pt}
\begin{tabular}{@{}llrrrr@{}}
\toprule
\textbf{Category} & \textbf{Source} & \textbf{Duration (s)} & \textbf{Videos}
 & \textbf{Hours} & \textbf{Test} \\
\midrule
\multirow{4}{*}{News} & Democracy Now!\ news-hour clips (Archive.org) & 120--300 & 2,291 & 152.4 & 153 \\
 & Network news segments & 30--120 & 559 & 10.4 & 37 \\
 & Long news segments and news magazines & 300--1,200 & 143 & 24.6 & 26 \\
 & Digital news explainers & 120--480 & 28 & 1.9 & 3 \\
\cmidrule(l){1-6}
\multirow{2}{*}{Press} & Government press briefings & 30--120 & 393 & 6.8 & 26 \\
 & Full press briefings and Q\&A & 300--1,200 & 148 & 30.6 & 27 \\
\cmidrule(l){1-6}
\multirow{2}{*}{Hearings} & Congressional hearing clips & 30--120 & 216 & 4.3 & 15 \\
 & Full hearing testimony and questioning & 300--1,200 & 161 & 21.1 & 27 \\
\cmidrule(l){1-6}
\multirow{3}{*}{Reality} & Competition and reality shows & 30--120 & 344 & 5.7 & 23 \\
 & Full competition-show segments & 300--1,200 & 52 & 8.6 & 9 \\
 & Late-night and daytime talk-show interviews & 120--300 & 20 & 1.1 & 1 \\
\cmidrule(l){1-6}
\multirow{2}{*}{Game} & Game shows & 30--120 & 276 & 4.6 & 18 \\
 & Game, quiz and talent rounds & 120--300 & 25 & 1.4 & 2 \\
\cmidrule(l){1-6}
\multirow{2}{*}{Cooking} & Cooking, DIY and repair tutorials & 30--120 & 257 & 3.4 & 17 \\
 & Recipe and DIY demonstrations & 120--300 & 32 & 1.9 & 3 \\
\cmidrule(l){1-6}
\multirow{2}{*}{Sports} & League highlights with commentary & 30--120 & 175 & 2.3 & 12 \\
 & Match highlights and post-game & 120--300 & 17 & 1.0 & 1 \\
\midrule
\textbf{Total} & 17 sources & & \textbf{5,137} & \textbf{281.9} & \textbf{400} \\
\bottomrule
\end{tabular}
\end{table*}

\subsection{Preprocessing}
\label{supp:preproc}

To evaluate the models on the same evidence from which the graphs are annotated, we preprocess each
video once into frames, shots, transcripts and on-screen text, and both the agent and the models read
these inputs. We sample frames at 1\,fps and cap them at 240 per video to bound the cost of long videos.
Because masks must never cross a camera cut, we detect shot boundaries with
PySceneDetect~\cite{castellano2014pyscenedetect}; the agent therefore resolves identities across shots
before segmentation (\cref{supp:annotation}). Speech is transcribed into timestamped segments with Whisper
large-v3~\cite{radford2023robust} through faster-whisper~\cite{systran2023fasterwhisper}, and on-screen
text is read with RapidOCR~\cite{rapidai2021rapidocr}. To represent a caption shown for several seconds
as one record, we merge similar detections that are close in time and position into spans. The evidence
links of the graphs refer to these ASR segments and OCR spans by their record ids.

\subsection{Splits and training settings}
\label{supp:splits}

The test split should measure generalization to new broadcasts on enough long videos. We therefore keep
all clips of an episode in one split, stratify by source and duration, and oversample videos of at least
5\,min in the test split (\cref{tab:supp_splits}).

To keep RL rollouts short, RL uses only training videos shorter than 5\,min, which retains most of the
training set, whereas SFT uses all lengths by default; in the short-video setting, SFT uses the same
videos as RL.

\begin{table}[t]
\centering
\caption{\textbf{Split statistics.} Node counts include nested nodes.}
\label{tab:supp_splits}
\footnotesize
\setlength{\tabcolsep}{3.5pt}
\begin{tabular}{@{}lrrrr@{}}
\toprule
 & \textbf{Train} & \textbf{Val} & \textbf{Test} & \textbf{Total} \\
\midrule
Videos & 4,587 & 150 & 400 & 5,137 \\
Hours & 242.6 & 10.3 & 29.0 & 281.9 \\
Chunks (60\,s windows) & 18,001 & 737 & 2,082 & 20,820 \\
\cmidrule(l){1-5}
\multicolumn{5}{@{}l}{Videos by duration} \\
\rowindent ${<}1$\,min & 1,282 & 37 & 95 & 1,414 \\
\rowindent 1--3\,min & 771 & 22 & 56 & 849 \\
\rowindent 3--5\,min & 2,143 & 59 & 158 & 2,360 \\
\rowindent 5--10\,min & 245 & 19 & 52 & 316 \\
\rowindent 10--20\,min & 146 & 13 & 39 & 198 \\
\cmidrule(l){1-5}
Nodes & 400,754 & 14,902 & 45,425 & 461,081 \\
Top-level relations & 200,503 & 7,690 & 21,641 & 229,834 \\
Nested relations & 213,040 & 7,803 & 22,767 & 243,610 \\
SAM tracks & 107,011 & 4,282 & 11,210 & 122,503 \\
\bottomrule
\end{tabular}
\end{table}

%==================================================================================================

\section{Annotation pipeline details}
\label{supp:annotation}
%==================================================================================================

This section details the agentic pipeline of Sec.~\mainref{sec:dataset}{3} and
Fig.~\mainref{fig:pipeline}{3}. We design the schema, guidelines, prompts and automatic checks; the agent
and SAM~3~\cite{carion2026sam3} produce all annotations, and none is edited by hand. The checks and
repairs below are therefore the main safeguards of annotation quality.

\paragraph{Controller and agent.}
A single request for the full graph of a long video would be too large to check or repair. We therefore
split annotation into small tasks issued one at a time by a deterministic controller, each with its own
output JSON schema and attached frame contact sheets or mask overlays. We use
GPT-5.6, a proprietary MLLM, as the agent and run it through OpenAI Codex.\footnote{Codex CLI, \url{https://github.com/openai/codex}.}
% CITE-NEEDED: GPT-5.6 / OpenAI Codex (no entry in references.bib).
The agent first writes an overview of the video (story summary, recurring speakers, candidate entities
and major events) and starts a running entity list. It then resolves identities and plans the entities
to segment in each shot. After mask review and tracking, it writes one graph per 60\,s chunk with 5\,s
overlap (at most 24 frames per chunk) from the frames with mask overlays and the timed ASR and OCR. To
keep consecutive chunk graphs consistent, each chunk task also receives the overview, the entity list and
the previous chunk graph. Finally, the chunk graphs are merged into one video graph. After every task, the controller runs the automatic checks and accepts
the output, issues a repair task or runs SAM~3 to propose masks.

\paragraph{Content rules.}
Graphs written chunk by chunk stay consistent only if the same content always receives the same
encoding, so the task prompts fix the encoding of people, speech and on-screen text. A person's
\texttt{name} is a generic label (\eg man, child), and \texttt{proper\_name} is filled only when the
evidence supports it. Each utterance is an edge from the speaker to a conversation node holding a nested
graph of the spoken content. Subtitles detected by OCR are merged into the aligned ASR segment, and other
on-screen text becomes top-level relations whose subject is the object that displays it. To prevent both
omissions and padding, the agent must add every clearly supported physical relation in the attached
images, but no relation merely to increase their number.

\paragraph{Automatic checks.}
To catch malformed output, skipped content and entities described while off-screen, we validate every
output with deterministic programs that involve no model. Each output must match the JSON schema of its
task and the coverage rules of its stage: every required entity in a shot is tracked or excluded with a
reason code, mask review decides on every required track, and every required non-subtitle text span is
represented or excluded. A chunk graph cannot add tracks, and a visual relation must lie within the
intervals in which both of its tracks are visible. Chunk graphs and the merged graph are further checked
against 44 structural rules (\cref{tab:supp_validators}). Under the speech rules, for instance, every ASR
segment must belong to exactly one conversation with exactly one speaker and at least one content
relation.

\begin{table}[t]
\centering
\caption{\textbf{Graph rules.} The 44 structural rules checked on every chunk graph and on the merged
graph, grouped by category. Errors always block acceptance of an output; the handling of warnings is
described in the paragraph on targeted repair. Numbers in parentheses count closely related rules
listed together.}
\label{tab:supp_validators}
\footnotesize
\setlength{\tabcolsep}{3pt}
\begin{tabular}{@{}>{\raggedright\arraybackslash}p{0.17\linewidth}>{\raggedright\arraybackslash}p{0.44\linewidth}>{\raggedright\arraybackslash}p{0.33\linewidth}@{}}
\toprule
\textbf{Category} & \textbf{Errors (28)} & \textbf{Warnings (16)} \\
\midrule
Schema & strict schema violation; malformed evidence-id field (2) & -- \\
References & subject or object id that does not exist, in relations and evidence links (4); duplicate id; subgraph deeper than 3 levels & orphan entity; unreachable entity; disconnected graph; relation repeated at the top level and in a nested graph \\
Time & malformed, inverted or negative interval, of relations and evidence (6); temporal cycle & interval ending ${>}0.5$\,s after the video, of relations and evidence (2); relations covering ${<}80\%$ of the video \\
Speech & ASR segment not represented, or represented twice; subtitle span unmerged, merged twice or misaligned; conversation without exactly one speaker link; conversation without content relations; invalid speech, subtitle or evidence ids on a conversation (3) & speech fact outside its conversation \\
On-screen text & non-subtitle OCR record supporting no top-level relation; record referred to as non-subtitle OCR but not of that kind & -- \\
Names, types, modality & -- & uncertainty or nickname in a canonical name (2); predicate type rule (\eg \texttt{says} needs a person subject); undersized subgraph for its node type; coreferent nodes not merged; modality not backed by evidence or grounding \\
Size & -- & fewer than 2 entities; no relations \\
\bottomrule
\end{tabular}
\end{table}

\paragraph{Targeted repair.}
Regenerating a failed output from scratch would discard its correct parts. The controller instead
returns the output to the agent with each violation's rule, severity and, for most rules, the offending
element or interval. Errors always block acceptance and trigger a repair task, in which the agent must
address only the reported violations without adding relations merely to pass a check. Videos that still
fail after the allowed repair rounds are excluded, so all released graphs are free of errors.

\paragraph{Closed-loop grounding.}
A wrong mask would ground an entity incorrectly throughout the video, so the agent reviews the masks
proposed by SAM~3. SAM~3 proposes several candidate masks per track of a foreground person or discrete
object, from text queries or from an anchor box in the grounding plan. Across 128,327 review decisions,
the agent selects a candidate in most cases, re-prompts with points in some and rejects all candidates
in few. This review does more than confirm the SAM~3 ranking: without access to its confidence scores,
the agent keeps a candidate other than the top-scored one for 12.0\% of text-prompted tracks. Most
rejections occur because the target is absent from the anchor frame, and a correction task then lets the
agent pick new anchor frames and split, exclude or restore tracks. Every required (entity, shot)
appearance is thus either tracked or excluded with a reason.

\paragraph{Mask tracking.}
Accepted masks are propagated within the shot of the anchor frame, so no mask crosses a cut. For consistency
with the reviewed mask, we remove stray components, mark masks
that shrink far below it as not visible, and reject masks covering most of the frame.

%==================================================================================================

\section{Metric details}
\label{supp:metric}
%==================================================================================================

To make every score reproducible, we define \metric (Sec.~\mainref{sec:metric}{3.4}) in the order in
which it is computed (\cref{supp:norm,supp:sim,supp:predsim,supp:align,supp:scores}), define the
auxiliary metrics (\cref{supp:auxmetrics}), and then validate \metric
(\cref{supp:perturb,supp:reversal,supp:simsens,supp:external}).

\subsection{Normalization and fact components}
\label{supp:norm}

To ensure every scored item is well formed and every ground-truth fact counts once, we
normalize both graphs before matching. We drop invalid items, items with duplicate ids and relations
missing an endpoint. A speech-verb relation from a non-conversation node to a conversation encodes
its speaker; to avoid scoring it twice, we use it to set the conversation's speakers, interval and
records instead.

To prevent high scores on easy components from hiding errors in harder ones
(Sec.~\mainref{sec:metric}{3.4}), we score the four components
$\comps=\{$node, top-level relation, nested relation, conversation$\}$ separately (columns Node, Rel,
Nested and Conv of Tab.~\mainref{tab:main}{5}). Nodes are the non-conversation nodes at any level.
Top-level relations have no parent, and nested relations have one. Conversations are the conversation
nodes that are top-level or have a speaker; quoted speech (a nested conversation without a speaker)
counts as a node. Ground-truth relations with the same subject, predicate, object, parent and fact
type are merged when their intervals overlap or lie within 1\,s (\cref{supp:delta}). Predicted
duplicates count as false positives, so repeating a fact cannot raise a score.

\paragraph{Anchor and reveal times.}
To build partial references for streaming evaluation (\cref{supp:auxmetrics}), we assign every
fact an anchor (the time it becomes known) and every proper name a reveal time. A relation is
anchored at its start time or else its earliest evidence. A top-level node is anchored at the earliest
of its records, track starts and relation anchors, and a nested node no earlier than its parent. A
proper name is revealed at the first ASR or OCR record containing the name or one of its tokens with
at least four characters, but not before the anchor; names found only in the title or channel name, or
nowhere, are revealed at the anchor.

\subsection{Node similarity}
\label{supp:sim}

Predicted labels rarely match the ground truth verbatim, and one generic label can describe different
people. To decide which nodes may correspond, we combine three factors, each able to rule out a
pair: type compatibility, label similarity and temporal co-occurrence. A pair scores
$s_0=\mathrm{tc}\cdot\ell\cdot\omega$ if $\mathrm{tc}\cdot\ell\ge\theta_n=0.5$ and 0 otherwise, and
pairs with $s_0\ge\theta_n$ are alignment candidates, so pairs whose types or labels barely agree earn
no credit. The type compatibility $\mathrm{tc}$ is 1 for equal, 0 for unrelated and
0.2 to 0.7 for related types.

\paragraph{Label similarity.}
Because a proper name identifies an entity far more reliably than a generic description, names get
the largest weight when present. Let $\pi$ be the proper name, $A$
the aliases and $n$ the generic name of a node, with $P_x=\{\pi_x\}\cup A_x$ and
$N_x=\{n_x\}\cup A_x$, and let $\hat s(X,Y)$ be the maximum of the name or text similarity
($s_{\text{name}}$, $s_{\text{text}}$) over $X\times Y$. The label similarity is
\begin{equation}
\ell(p,g)=\begin{cases}
0.85\,\hat s_{\text{name}}(P_p,P_g)+0.15\,s_{\text{text}}(n_p,n_g),\\[2pt]
\max\big(\hat s_{\text{name}}(P_x,N_y),\;0.75\,s_{\text{text}}(n_p,n_g)\big),\\[2pt]
\max\big(s_{\text{text}}(n_p,n_g),\;0.95\,\hat s_{\text{text}}(N_p,N_g)\big),
\end{cases}
\label{eq:supp_label}
\end{equation}
when both nodes have a proper name, only node $x$ has one ($y$ is the other node), and neither has
one, where $\hat s$ skips $(n_p,n_g)$ in the last case. $s_{\text{text}}$ is 1 for equal strings, 0.97
for equal sets of stemmed content tokens, fixed and low for generic person labels (\eg 0.05 for man /
woman, which alone cannot identify a person), and otherwise the maximum of character-trigram Dice,
token Jaccard and 0.8 times the overlap coefficient. $s_{\text{name}}$ handles honorifics, acronyms
and partial names.

\paragraph{Temporal co-occurrence.}
To favor pairs that occur together, we let $U$ be the union of a node's relation intervals, record
times, conversation interval and track times, each dilated by $\delta=1$\,s, and set
$\omega(p,g)=0.5+0.5\min\!\big(1,|U_p\cap U_g|/\min(|U_p|,|U_g|)\big)$, or 1 if a set is empty.
Temporal overlap thus weights a label match but cannot reject it alone.

\paragraph{Refinement with graph context.}
To separate equally good candidates, such as two men in the same scene, we run refinement rounds with
$s_r=s_0(1-w+w\kappa)$ and $w=0.5$. Here $\kappa(p,g)$ is the fraction of incident edges of $p$ and $g$
whose other endpoints are aligned by the previous mapping $M$ through an edge with a compatible role
and predicate ($\kappa=1$ for two isolated nodes). A matched node still adds its unrefined $s_0$ to
the soft true positives (soft TP), so context decides the pairing but not the credit.

\subsection{Predicate similarity}
\label{supp:predsim}

Synonyms, passives and inverse predicates preserve a relation's meaning, whereas negations and
antonyms reverse it; the predicate similarity credits the former and rejects the latter. We first
canonicalize predicates: we drop source words and auxiliaries, toggle a negation flag per negation
word, turn passives into active verbs with an inversion flag, and stem all tokens. A fixed lexicon
defines synonym classes, inverse pairs, symmetric predicates, antonym class pairs and contrast
classes. Without a synonym match, the longest sub-phrase with a known inverse
(\eg \textit{employ}$\to$\textit{work\_for}) is replaced by it, toggling the inversion flag.

The core similarity $c(a,b)$ is 1 for equal canonical forms, 0.95 within a synonym class, 0 for
antonyms (\eg support/oppose) or conflicting contrast words (\eg left/right), and a fixed value in
$[0.3,0.7]$ for related classes. Other pairs score the maximum of a weighted token Jaccard
and 0.9 times trigram Dice, capped at 0.45 across known classes so that predicates the
lexicon separates never match by surface overlap. As the endpoints can align in either
order, we compute $(\rho_{\text{same}},\rho_{\text{swap}})$: $(0,0)$ if exactly one side is negated,
$(c,c)$ if either side is symmetric, $(c,0)$ if the inversion flags agree and $(0,c)$ otherwise.
Values below 0.5 are set to 0.

\subsection{Alignment and relation matching}
\label{supp:align}

To make duplicate predictions count as errors (Sec.~\mainref{sec:metric}{3.4}), we pair the graphs one
to one with Hungarian matching~\cite{kuhn1955hungarian} and a minimum pair score of 0.25. Because a
nested node can only be compared once its conversation is aligned, we align conversations first, then
top-level nodes, then nested nodes within aligned conversations, each level first without context and
then in two refinement rounds (\cref{supp:sim}).

\paragraph{Conversations.}
A conversation is characterized by its time span and speakers. We align conversations by
$\sigma_C=\mathrm{when}\cdot(0.5+0.5\,\mathrm{spk})$ and score them by
$s_C=\mathrm{when}\cdot J\big(M(\mathrm{spk}_p),\mathrm{spk}_g\big)$, where $\mathrm{when}$ averages
the interval factor $f_t$ (\cref{eq:supp_relmatch}) and the Dice coefficient of the record sets over
whichever are defined, and $\mathrm{spk}$ is the best $\mathrm{tc}\cdot\ell$ over speaker pairs in the
first round and the Jaccard index $J$ of the mapped speakers afterwards. To give partial credit to
correct nested nodes in unaligned conversations, we match them in a second pass with $s_0\ge0.5$ and
score them $0.5\,s_0$.

\paragraph{Relations.}
Relations whose subjects and objects are aligned in order ($\psi=$ same) or swapped ($\psi=$ swap)
score
\begin{equation}
m(r_p,r_g)=\rho_\psi\cdot f_t(t_p,t_g)\cdot f_{\text{st}}\cdot f_{\text{sc}}.
\label{eq:supp_relmatch}
\end{equation}
Taking $\rho_\psi$ for the aligned order lets an inverse predicate with swapped endpoints earn credit.
Because annotated intervals are imprecise, $f_t=\min(1,\tiou/\eta)$, over intervals dilated by
$\delta=1$\,s with $\eta=0.5$, gives full credit from a tIoU of 0.5; $f_t$ is 1 if $t_g$ is undefined
and 0.5 if only $t_p$ is. Fact-type and parent errors reduce credit without removing it:
$f_{\text{st}}$ is 1 for equal fact types, 0.75 for inferred \vs uncertain and 0.5 otherwise, and
$f_{\text{sc}}$ is 1 if both relations are top-level or their parents are aligned, and 0.5 otherwise.
Relations are matched one to one to maximize $\sum m$.

\subsection{Component scores}
\label{supp:scores}

The soft TP of a component is the sum of its matched scores ($s_0$, $m$ or $s_C$); a top-level
relation matched to a nested one counts only in \emgf. \metric averages
$F_c=2\,\TP_c/(n^P_c+n^G_c)$ over $\mathcal{I}=\{c\in\comps:n^P_c+n^G_c>0\}$ (1 if $\mathcal{I}$ is
empty). At the dataset level, $\TP_c$, $n^P_c$ and $n^G_c$ are summed over videos.

Unlike \emgf, which pools all facts into one F1, this averaging keeps an incentive to write relations
(Tab.~\mainref{tab:reward}{7}, \cref{supp:rewardfull}). Under \emgf, a relation raises the score only if
its expected soft match exceeds half the F1 of the whole graph (Sec.~\mainref{sec:metric}{3.4}); under
\metric it competes only with the F1 of its own component. Since conversations and relations are fewer
than nodes, equal weighting makes their errors cost more per item than node errors.

\subsection{Auxiliary metrics}
\label{supp:auxmetrics}

Beyond \metric, we also evaluate evidence attribution, identity consistency, streaming
performance and spatial grounding.

\paragraph{Relation metrics.}
For matched relations, we report evidence precision and recall, modality F1 and fact-type accuracy
(\cref{tab:supp_aux_metrics}, \cref{supp:aux}). For a strict temporal criterion, hard
Rel-F1@$\{0.1,0.3,0.5\}$ counts a matched relation as 1 if its undilated tIoU reaches the threshold or
its ground-truth relation has no interval, and as 0 otherwise.

\paragraph{Identity.}
To test whether a system keeps one id per entity, we use multi-object tracking metrics with
chunks as frames and top-level entities as tracks. In 60\,s windows (stride 55\,s), entities with a
relation in the window are aligned by the node similarity of \metric, and each aligned pair is a
mention match. A global one-to-one id assignment maximizing co-matched mentions yields
IDF1~\cite{ristani2016performance} and single-threshold DetA, AssA and HOTA~\cite{luiten2021hota}. To
separate splits from merges, fragmentation is the share of matched ground-truth ids with
multiple predicted ids, and merge the converse.

\paragraph{Streaming.}
To evaluate a streaming system fairly, we score chunk $k$ with input window $[s_k,e_k]$ against the
ground-truth prefix $\Gpre{k}$ of facts anchored before $s_{k+1}$ (all facts at the last chunk;
unanchored facts always). In this prefix, names revealed after $e_k$ are hidden, intervals are clipped
to $e_k$, and conversation records starting after $e_k$ are dropped. The mean prefix score averages
$\text{\metric}(S_k,\Gpre{k})$ over chunks and then videos. To quantify the cost of memory errors, the
memory gap is the pooled \metric with ground-truth memory minus that with predicted-graph memory
(\cref{supp:baselines}).

\paragraph{Grounding.}
A box or mask output for a node is a hit if the node aligns to a ground-truth entity with a track, the
nearest input frame lies within 0.3\,s of the output time, and the ground truth has a mask in that
frame; only the first output per node and chunk counts. Let $N_{\text{pred}}$ be the number of such
outputs, excluding those on aligned ground-truth nodes without a track, and $\mathcal{B}$ the set of
(chunk, entity) pairs with a visible frame. Then
$\text{\grf}@\theta=2\,\TP@\theta/(N_{\text{pred}}+|\mathcal{B}|)$, where $\TP@\theta$ counts the
pairs in $\mathcal{B}$ hit with a box or mask IoU $\ge\theta$. For whole tubes, m\_vIoU is the mean
tube IoU over the ground-truth tubes of videos with a predicted box or mask, with unpredicted tubes
counted as 0.

\paragraph{Statistics.}
We test significance with a paired bootstrap over videos, using the same 10,000 resamples for every
run.

\subsection{Additional robustness analysis of \metric}
\label{supp:perturb}

A reliable metric should penalize edits that change the meaning of a graph and ignore edits that do
not. Tab.~\mainref{tab:meta}{3} shows 10 of the 16 edits we apply to the ground-truth graphs of
50 videos; the other six behave alike. The three meaning-preserving edits (an identity
copy, id renaming with shuffled lists, and alias reordering) leave \metric unchanged, whereas swapping
subject and object, merging two persons and duplicating every relation all lower it. Because
conversations count as much as any component, \metric also penalizes a speaker swap more than
\emgf does, so equal weighting makes errors in the smaller components visible.

\subsection{Comparison with \emgf and stability}
\label{supp:reversal}

A balanced score is justified only if it ranks systems differently from \emgf and stably across test subsets.

\paragraph{\metric and \emgf disagree on systems that drop relations.}
Over 54 chunked runs, the two metrics disagree on a substantial share of pairs. Excluding
the ground-truth reference run, \emgf$-$\metric is strongly negatively
correlated with top-level relation F1: the fewer relations a run gets right, the more \emgf favors it.
As predicted in Sec.~\mainref{sec:metric}{3.4}, balanced averaging changes the ranking exactly
where \emgf rewards omitting relations.

\paragraph{The ranking under \metric is stable across test subsets.}
To measure stability, we split the 400 test videos into random halves of 200 videos, rank 80 runs on each
half, and compare rankings with Kendall's $\tau_b$ over 1{,}000 splits. Agreement under \metric is
significantly higher than under \emgf and on par with node, relation and label-level F1, so the
main-paper rankings do not depend on the test sample.

\subsection{Sensitivity of the similarity function}
\label{supp:simsens}

We use the lexical similarity of \cref{supp:sim,supp:predsim} because it is deterministic, fast enough
for a per-turn reward, and never accepts a wrong match on a labeled set of pairs. Since no lexicon
covers every rewording, we rescore the test predictions of the systems in Tab.~\mainref{tab:main}{5}
with three more permissive alternatives. EmbeddingGemma-300M~\cite{vera2025embeddinggemma} and
Qwen3-Embedding-8B~\cite{zhang2025qwen3embedding} supply cosine similarities for generic labels and
for predicate pairs that the lexicon does not decide. The LLM judge Qwen3.5-122B-A10B~\cite{qwenteam2026qwen35}
decides whether an unmatched near miss is a correct rewording, which we accept only at a probability
of at least 0.9.

\paragraph{The ranking does not depend on the similarity function.}
Each alternative raises all trained systems similarly. The embedding models swap only one
near-tie (GiGPO \vs SFT-9B), the judge preserves the full order, and no significant difference changes
sign or loses significance. The lexical similarity thus lowers all scores uniformly, and the
main-paper comparisons hold under more permissive matching.

\subsection{Graph QA and fact verification}
\label{supp:external}

To test whether \metric reflects the usefulness of a graph beyond its alignment to the ground truth,
we compare it with two alignment-free checks, using Qwen3.5-27B as reader and judge. In graph QA, the
reader sees only a verbalized predicted graph and answers 10{,}590 four-option questions generated from
the ground-truth graphs of 398 test videos, so accuracy measures the ground-truth content a graph
conveys. Judge-verified precision tests whether the input supports predicted facts that match no
ground-truth fact. Given the nearby ASR and OCR and, for visual facts, up to three frames, the judge
labels a sample of unmatched facts as supported, unsupported or unverifiable, and verified precision
is $(\TP_{\text{soft}}+\#\text{supported unmatched})/n^P$. On reference controls built from the
ground truth, the judge reaches a balanced accuracy of 79.5. We rank 13 systems from four method
types; \cref{tab:supp_external} lists the 12 in Tab.~\mainref{tab:main}{5}, and the thirteenth is an
additional streaming RL variant.

\begin{table}[t]
\centering
\caption{\textbf{LLM-judged checks} (test), with Qwen3.5-27B as reader and judge. QA is graph QA
accuracy. GT is precision against the ground truth, and Verified is judge-verified precision.}
\label{tab:supp_external}
\footnotesize
\setlength{\tabcolsep}{3pt}
\begin{tabular}{@{}lrrrr@{}}
\toprule
\textbf{System} & \textbf{\metric} & \textbf{QA} & \textbf{GT} & \textbf{Verified} \\
\midrule
\grouprow{5}{Zero-shot}
\rowindent Qwen3.5-9B & 2.8 & 52.4 & 11.1 & 40.3 \\
\rowindent Qwen3.5-27B & 5.3 & 51.6 & 15.7 & 70.2 \\
\grouprow{5}{Single pass}
\rowindent SFT-2B & 12.0 & 66.0 & 14.5 & 46.3 \\
\rowindent GRPO-2B & 17.6 & 71.5 & 24.8 & 66.9 \\
\grouprow{5}{Streaming SFT (chunked)}
\rowindent SFT-2B & 19.4 & 73.8 & 21.1 & 68.5 \\
\rowindent SFT-9B & 22.2 & 77.1 & 24.0 & 74.8 \\
\grouprow{5}{Streaming RL (chunked)}
\rowindent GiGPO & 22.2 & 76.9 & 26.3 & 72.9 \\
\rowindent Chunk-index GRPO & 22.8 & 75.1 & 26.3 & 74.2 \\
\rowindent MemAgent & 23.3 & 77.6 & 25.8 & 71.2 \\
\oursrow \rowindent \model & 23.9 & 78.6 & 25.7 & 75.3 \\
\oursrow \rowindent \model-9B & 24.4 & 79.7 & 26.7 & 77.3 \\
\rowindent MemAgent-9B & 25.2 & 80.6 & 25.3 & 75.5 \\
\bottomrule
\end{tabular}
\end{table}

\paragraph{Graph QA ranks systems like \metric.}
QA accuracy is strongly correlated with \metric (\cref{tab:supp_external}) and rises strictly from
zero-shot to single-pass, streaming SFT and streaming RL models (Kendall's $\tau_b=0.77$ with method
type). The few disagreements involve the two zero-shot models, both near the no-graph level, and
near-ties in \metric. \metric thus tracks the content a reader can recover from a graph,
although it asks no questions. \model also scores significantly above chunked SFT-2B.

\paragraph{Judge-verified precision agrees with \metric.}
Verified precision is also strongly correlated with \metric ($\tau_b=0.65$ with method type). It
exceeds precision against the ground truth for every system (\cref{tab:supp_external}), so the input
supports many unmatched predictions, yet the systems \metric ranks higher also
produce more verifiable facts. Counting unmatched predictions as errors thus lowers absolute
precision without distorting the ranking.

\paragraph{RL improves both checks over its SFT initialization.}
To test whether the gains of RL also appear in these checks, we compare each RL run with its SFT
initialization: single-pass SFT-2B for GRPO-2B, chunked SFT-2B for GiGPO, chunk-index GRPO and
MemAgent, and a mask-token SFT-2B (not shown) for \model. RL improves all three measures in every
comparison (\cref{tab:supp_external}), significantly on all three for GRPO-2B and, for the chunked
pairs, on \metric in all four and on verified precision and QA accuracy in most. Because these
measures do not use the alignment, the gains of RL are not an artifact of alignment-based scoring.

%==================================================================================================

\section{Method details}
\label{supp:method}
%==================================================================================================

This section gives the details needed to reproduce \model (Sec.~\mainref{sec:method}{4}) and the
baselines of Tab.~\mainref{tab:main}{5}.

\subsection{Input of each turn}
\label{supp:input}

To avoid splitting a fact at a chunk boundary, we process the video in overlapping chunks with input
windows $W_k=[s_k,e_k]$, $s_k=55k$ and $e_k=\min(s_k+60,T)$. To assign each ground-truth fact to
exactly one chunk (\cref{supp:prefix}), each chunk also has a non-overlapping assignment window
$O_k=[s_k,s_{k+1})$ (all of $W_{K-1}$ for the last chunk).

To keep the prompt length independent of video length, each turn is a new chat with one user
message: at most 24 timestamped frames from $W_k$ (each at most 256$\times$448 pixels), video
metadata, the memory $M_{k-1}=\mathrm{serialize}(S_{k-1})$ (\cref{supp:memory}), the ASR segments and
at most 120 OCR spans that overlap $W_k$, and the instruction. The system prompt defines the edit
actions with one worked example.

\subsection{Edit actions}
\label{supp:delta}

To check every edit before it changes the graph, the model writes typed edit actions as JSON arrays
in one \texttt{<delta>}\dots\texttt{</delta>} block, which a deterministic program validates and
applies (\cref{tab:supp_delta}, a full version of Tab.~\mainref{tab:actions}{4}). Applied in order
to an initially empty state, the actions of all turns yield the prediction $\hat{\G}=S_{K-1}$.

\begin{table*}[t]
\centering
\caption{\textbf{Edit-action grammar.} New nodes take temporary ids (\texttt{+1}, \texttt{+2}, \dots)
that are valid within one response. References may use these or permanent ids (\texttt{ent\_},
\texttt{evt\_}, \texttt{conv\_}, \texttt{prop\_}). Only the grounded models (\cref{supp:grounding})
write G actions, which never change the graph. \model writes a mask token in place of the box and decodes it into a mask.}
\label{tab:supp_delta}
\footnotesize
\setlength{\tabcolsep}{4pt}
\begin{tabular}{@{}l>{\raggedright\arraybackslash}p{0.43\textwidth}>{\raggedright\arraybackslash}p{0.44\textwidth}@{}}
\toprule
\textbf{Action} & \textbf{Form} & \textbf{Effect} \\
\midrule
E & \texttt{["E", id, type, name, proper\_name|null, [aliases], scope?]} & New node. Type \textit{conversation} is allowed only inside a parent conversation (quoted speech without a speaker) \\
C & \texttt{["C", id, speaker, [t0,t1], [record\_ids]]} & New conversation \texttt{conv\_\#\#\#} plus the edge \texttt{speaker --speaks-> conv} \\
R & \texttt{["R", subj, pred, obj, [t0,t1]|null, status, [modalities], [record\_ids], scope?]} & New relation, or extension of an equal relation by the union rule \\
U & \texttt{["U", id, field, value]} & Update \texttt{proper\_name}, \texttt{name}, \texttt{type}, or append an \texttt{alias} \\
M & \texttt{["M", keep\_id, drop\_id]} & Merge identities: redirect \texttt{drop} to \texttt{keep} \\
\addlinespace[2pt]
G & \texttt{["G", ref, t, [x1,y1,x2,y2]]} & Box (0--1000) of a person, animal, object or media node at a shown frame \\
\bottomrule
\end{tabular}
\end{table*}

\paragraph{Fact types and references.}
Each relation has a fact type that records its evidence: \texttt{obs} (observed), \texttt{rep}
(reported by a speaker), \texttt{inf} (inferred) or \texttt{unc} (uncertain). References are
resolved against the full state, so the model can refer to nodes that the memory no longer shows.

\paragraph{Invalid actions.}
To keep one malformed action from corrupting the graph, we drop every invalid action (\eg a
declaration under a permanent id or a reference to an unknown id) and the actions that refer to a
dropped declaration.

\paragraph{Union rule.}
To join the pieces of a relation that spans several chunks, a new relation extends an existing one
with the same subject, predicate, object, parent conversation and fact type if their intervals
overlap or are at most 1\,s apart.

\subsection{Memory serialization}
\label{supp:memory}

Since the state grows with the video but the prompt has a fixed budget, the memory holds the nodes
that the next turn is most likely to refer to (\cref{fig:supp_memory}): up to 80 top-level
non-conversation nodes, most recently seen first; up to 40 active relations, \ie timed top-level
relations other than \texttt{speaks} that end within 10\,s of $s_k$; and up to 8 recent conversations
(the last 3 plus every one ending at or after $s_k-10$\,s), each with up to 8 nested nodes. It is
serialized from the ground-truth state in SFT and from the predicted state in RL and evaluation.
These caps rarely hide a needed node: only 2.4\% of the ids referenced by the ground-truth edit
actions on test are missing from the ground-truth memory.

\newsavebox{\suppmembox}
\begin{figure*}[t]
\centering
\begin{lrbox}{\suppmembox}
\begin{minipage}{0.975\textwidth}
\fontsize{6.2}{7.4}\selectfont
\begin{verbatim}
[MEMORY] graph so far (up to 55.0s)
entities:
["ent_004","media","station logo",null,[],[1.0,57.5]]
["ent_005","text","KSNT",null,[],[1.0,57.5]]
["ent_002","person","man","Bob Beatty",[],[14.6,56.4]]
["ent_001","person","woman",null,[],[0.0,41.1]]
["ent_013","person","woman","Hillary Clinton",[],[35.4,36.1]]
["ent_014","person","man","Donald Trump",[],[35.4,36.1]]
...                                       [10 more entity entries omitted]
active relations:
["ent_004","displays","ent_005",[1.0,57.5],"obs"]
recent conversations:
...                                       [conv_003, conv_004 and their nested entries omitted]
["conv_005","ent_002",[41.5,56.4]]
  ["prop_008","proposition","Donald Trump doubled down on lines he had discussed with Hil"]
  ["prop_007","proposition","attention focused on Donald Trump, whom he calls primary or"]

<delta>
["E","+1","person","man",null,[]]
["C","+2","ent_002",[56.5,60.72],["seg_0009","seg_0010"]]
["E","+3","proposition","Donald Trump brought up Benghazi and Bill Clinton, but also brought up Donald Trump",null,[],"+2"]
["R","ent_002","states","+3",[56.5,60.72],"rep",["a"],["seg_0009","seg_0010"],"+2"]
...                                       [the remaining 25 of 29 actions omitted]
</delta>
\end{verbatim}
\end{minipage}
\end{lrbox}
\colorbox{emgdiablock}{\usebox{\suppmembox}}
\caption{\textbf{Memory and edit actions.} Serialized memory before the second turn (top) and the
start of the response (bottom) of \gprpo on the test video of Fig.~\mainref{fig:method}{4}. The response declares a new person
(\texttt{+1}), opens a conversation (\texttt{+2}) spoken by the memory node \texttt{ent\_002}, and
nests a proposition (\texttt{+3}) in this conversation. Nested names are truncated at 60 characters.}
\label{fig:supp_memory}
\end{figure*}

\subsection{Ground-truth targets and prefixes}
\label{supp:prefix}

To obtain the SFT targets and the facts evidenced up to chunk $k$ for the reward, we convert each
ground-truth graph into one block of edit actions per chunk. Each element goes to the chunk whose
assignment window contains its anchor (\cref{supp:norm}), but never before the elements it depends
on. Since a model cannot know a name before it is mentioned, a proper name or alias enters at the
first chunk whose ASR or OCR mentions it (as a U action if the node exists). To keep every target within its chunk, we clip each relation to the input window
of every chunk that it overlaps; the union rule restores the full interval. The replayed actions
score 99.9 \metric on test, so the conversion is nearly lossless. The prefix $\Gpre{k}$ of the reward
(\cref{supp:auxmetrics}) follows the same rules.

\subsection{Supervised fine-tuning}
\label{supp:sft}

An SFT memory is built from the ground-truth actions of earlier chunks and never contains the
model's own errors. To teach repair, we corrupt the memory of each (video, chunk $k\ge1$) pair with
probability 0.3 and add the repairing action to the target: a merge for a duplicated entity, and an
update for a blanked proper name or a dropped alias.

\subsection{Reinforcement learning}
\label{supp:rl}

RL trains the policy on the states that it produces itself. To compare responses that start from the
same state, we build one prompt per video and turn $k$ from the shared state $\bar S_{k-1}$
($\bar S_{-1}=\varnothing$), sample $G$ responses, apply each to a copy of $\bar S_{k-1}$ and score
each with
\begin{equation}
\begin{aligned}
r_k={}&\pot_k(S_k)-\pot_{k-1}(\bar S_{k-1})\\
&-\lambda\,\frac{n^{\text{inv}}_k}{\max(1,|\Gpre{k}|)}-\beta\,\mathbb{1}[\text{unterminated}],
\end{aligned}
\label{eq:supp_reward}
\end{equation}
with $\lambda=0.25$, $\beta=0.05$ and $\pot_{-1}=0$, where $n^{\text{inv}}_k$ counts invalid actions,
$|\Gpre{k}|$ is the number of ground-truth prefix facts, and a response is unterminated if it
lacks its closing tag. This is Eq.~\mainref{eq:reward}{4} with $\pot_k(S)=\text{\metric}(S,\Gpre{k})$ without the identity
measures of \cref{supp:auxmetrics}. Following~\cite{jin2026videomem}, the state of the first
highest-reward response becomes $\bar S_k$; all $GK$ responses enter the loss. No
episode reward is needed, since the potential differences along carried states sum to the final
score. Each response's reward, normalized to zero mean and unit variance within its step group (0 if all
rewards are equal), is the advantage of its tokens in the loss of Eq.~\mainref{eq:prpo}{6}.

\subsection{Reward design ablations}
\label{supp:rewardfull}

To test whether $\pot_k$ needs both component balance and a causal prefix, the ablations of
Tab.~\mainref{tab:reward}{7} change only $\pot_k$ relative to the reference runs (the graph reward of
\gprpo and \model) and keep everything else, including the short-video setting
(\cref{supp:trainshort}) and the data order. Two variants remove the balance. \emph{Micro \emgf}
uses the pooled soft F1 $\pot_k(S)=\text{\emgf}(S,\Gpre{k})$
(\cref{supp:scores}). \emph{Additive utility} uses
$\pot_k(S)=\big(\sum_{\text{matched}}s-0.25\,n^{\text{unm}}\big)/\max(1,|\Gpre{k}|)$, where the sum
runs over the soft scores of matched predicted nodes ($s_0$), conversations ($s_C$) and relations
($m$), and $n^{\text{unm}}$ counts unmatched ones. \emph{Balanced, full $\Gt$} removes the
causal prefix: it scores every turn against $\Gt$ without the rules of \cref{supp:prefix} and divides
its invalid-action penalty by $|\Gt|$.

\paragraph{Balance and causal prefixes both matter.}
Removing either property significantly lowers \metric (Tab.~\mainref{tab:reward}{7}): additive
utility on test and full $\Gt$ on val.
Both unbalanced potentials leave \emgf within noise but lower relation F1, suggesting that
the policy then neglects the harder relations.

\subsection{Implementation details}
\label{supp:hparams}

To isolate one factor per comparison, the RL baselines of Tab.~\mainref{tab:main}{5} and the reward
ablations use the settings of \cref{tab:supp_hparams} and differ only in credit assignment or in the
potential (single-pass GRPO also in its input and length limits, \cref{supp:baselines}). We run RL
with verl~\cite{sheng2025hybridflow} and vLLM~\cite{kwon2023vllm} rollouts on one node with 8 H200
GPUs per run. At 9B, we likewise train MemAgent-style credit from SFT-9B and the \model recipe from the 9B
mask-token SFT (\cref{supp:ground}).

\paragraph{Decoding.}
At test time, we decode greedily with a repetition penalty of 1.05 and at most 4,096 new tokens per
turn. As greedy decoding can loop to the token limit, we cut a response at the first action
whose content, up to temporary ids, has appeared twice, or at the 8th identical action in a row;
unnamed-entity declarations, which can legitimately repeat, are cut after 40 copies. RL
omits this stop.

\begin{table}[t]
\centering
\caption{\textbf{Training settings of \gprpo} (2B). \model uses the same RL settings, starts from the
mask-token SFT and adds the mask reward (\cref{supp:grounding}).}
\label{tab:supp_hparams}
\footnotesize
\setlength{\tabcolsep}{3pt}
\begin{tabular}{@{}>{\raggedright\arraybackslash}p{0.24\columnwidth}>{\raggedright\arraybackslash}p{0.34\columnwidth}>{\raggedright\arraybackslash}p{0.36\columnwidth}@{}}
\toprule
& \textbf{SFT} & \textbf{RL} \\
\midrule
Initialization & Qwen3.5-2B~\cite{qwenteam2026qwen35} & the SFT model \\
Data & training videos of all lengths (17,806 turns) & 4,196 training videos under 5\,min (13,602 turns) \\
Input memory & GT, 22.8\% of samples corrupted & predicted, best of the $G$ states carried forward \\
Schedule & 2 epochs, 556 steps, batch 64 & 100 steps, 12 videos per step, $G=8$ \\
Optimizer & AdamW (0.9, 0.999), weight decay 0.01, gradient clip 1.0 & same \\
Learning rate & $2\times10^{-5}$, cosine, 3\% warm-up, floor $0.1\times$ & $10^{-6}$, constant \\
Objective & cross-entropy on targets & PPO clip 0.2/0.28, token mean, no KL, entropy $10^{-3}$, 1 epoch, mini-batch 96 \\
Vision encoder & frozen (projector trained) & trained \\
Max.\ length & 16,384 tokens per sample & prompt 14,336, response 4,096 \\
Rollouts & -- & temperature 1.0, top-$p$ 1 \\
\bottomrule
\end{tabular}
\end{table}

\subsection{Baselines and evaluation modes}
\label{supp:baselines}

\paragraph{RL credit assignment.}
To compare credit assignment alone, we reimplement MemAgent, GiGPO and chunk-index GRPO within our
environment and reward. Like \gprpo, they start from the all-length SFT, but they sample $G$ full
episodes per video instead of step groups. MemAgent~\cite{yu2026memagent} gives each turn the
normalized final \metric of its episode. GiGPO~\cite{feng2025gigpo} adds the sum of the remaining
turn rewards $r_k$, normalized among turns with an identical serialized memory, which rarely occur
after turn 0. Chunk-index
GRPO~\cite{fei2026hymemory,shi2026look} normalizes $r_k$ across turns at the same chunk index and
adds 0.5$\times$ the advantage of the final score. Since these turns have different memories,
$\pot_{k-1}$ does not cancel, and the advantage conflates the quality of a response with the value
of its state. Single-pass GRPO~\cite{shao2024deepseekmath} starts from the single-pass SFT and
normalizes the final scores of $G$ whole-video responses per video.

\paragraph{Single pass.}
To test the need for chunking, we train single-pass models covering the whole video in one
turn, on its ground-truth edit actions. To fit a context of 40,960 tokens, they
receive 32 uniformly sampled frames, all ASR segments and at most 200 OCR spans, and write up to
16,384 tokens.

\paragraph{Zero-shot.}
To measure untrained models, we give Qwen3.5-9B, Qwen3.5-27B and Qwen3.5-122B-A10B the trained
models' prompt and sample with Qwen's defaults.

\paragraph{Formatting errors explain only part of the zero-shot gap.}
Most zero-shot edit actions are invalid, often because they declare a new node with a permanent id
instead of a temporary one. To remove this error, we define a \emph{relaxed-id rule}: if
an E or C action uses an id shaped like a permanent id but unknown to the current state,
the rule assigns a new temporary id, rewrites its other occurrences in the response, and
drops a memory interval copied at the end of an E action. With this rule, zero-shot Qwen3.5-27B
reaches 14.1 \metric on test, still well below chunked SFT-2B, so training improves the graph content, not only the
output format.

\paragraph{Evaluation modes.}
To measure each model's dependence on its memory, we evaluate it in three modes. The default
\emph{chunked} mode serializes the memory from the predicted graph. The \emph{no-memory} mode leaves
the memory empty and starts each response from a fresh state, so ids never link across chunks. The
oracle \emph{ground-truth memory} mode serializes the memory from the ground-truth prefix and applies
each response to a copy of the prefix state; the elements it creates or touches are
copied into the video graph.

\subsection{Grounded variants}
\label{supp:grounding}

To localize person, animal, object and media nodes, we train a grounded variant that writes boxes
as text and \model, which writes mask tokens. Their targets store, for each ground-truth entity
with a SAM~3 track and each input frame, the union mask, its box and a visibility label that selects
the entities scored by the grounding reward.

\paragraph{Boxes written as text.}
The policy writes \texttt{["G", ref, t, box]} actions (\cref{tab:supp_delta}). To ensure that each
box refers to a seen frame, $t$ must lie within 0.3\,s of a shown frame, with at most one G action
per node and ten per turn. The grounded SFT adds a ground-truth G action at each entity's keyframe
(the frame with its largest ground-truth mask), and the frozen SAM~3 converts each box into a mask.
Since the graph reward ignores G actions, we add a box reward,
$r^{\text{G}}_k=r_k+\lambda_g r^{\text{ground}}_k$, with
\begin{equation}
r^{\text{ground}}_k=\frac{2\sum_{e\in B_k}\max_{\ell\to e}\mathrm{IoU}(b_\ell,b^*_e)}{n^{\text{pred}}_k+\min(|B_k|,10)}
\end{equation}
(1 if both counts are 0), comparing the $n^{\text{pred}}_k$ predicted boxes $b_\ell$ with the
boxes $b^*_e$ of the visible ground-truth entities $B_k$ in $\Gpre{k}$, matched by
the node alignment of \metric. To keep grounding from dominating, we set
$\lambda_g=0.10$, making the within-group spread of the grounding term 0.4 times that of $r_k$
on a calibration run. Step groups carry forward the state with the best combined reward.

\paragraph{Mask tokens.}
Since a box written as text localizes only coarsely and lengthens the response, \model replaces it
with a mask token. As in LISA~\cite{lai2024lisa}, an MLP (2,048$\to$2,048$\to$4$\times$256) maps the
final hidden state of this token to four prompt tokens for the frozen SAM~3 mask decoder. The
mask-token SFT is trained on the grounded SFT samples with
\begin{equation}
\mathcal{L}=\mathcal{L}_{\text{LM}}+\frac{\lambda_{\text{mask}}}{N}\sum_{i=1}^{N}\big[2\,\mathrm{BCE}_i+0.5\,\mathrm{Dice}_i+0.1\,\mathrm{BCE}(o_i,1)\big]
\end{equation}
over the $N$ mask tokens, where $o_i$ is the SAM~3 object score. We choose
$\lambda_{\text{mask}}=0.03$ on val and train the head with a 10$\times$ learning rate. Since the
rollout engine returns no hidden states, the head stays frozen in RL, and we instead reward accurate
mask tokens. The mask reward of \model (Sec.~\mainref{sec:method_ground}{4.3}) is $r^{\text{ground}}_k$
computed with the IoU between the ground-truth mask and the SAM~3 mask decoded by the frozen head,
added to $r_k$ with weight $\lambda_{\mathrm{m}}$ (0.096 at 2B and 0.097 at 9B) calibrated like
$\lambda_g$. This mask exists only in the training forward pass, so $r_k$ alone
selects the carried state.

% Let several full-width tables share a page.
\renewcommand{\dbltopfraction}{0.9}
\renewcommand{\dblfloatpagefraction}{0.8}
\setcounter{dbltopnumber}{3}

\section{Additional results}
\label{supp:results}

This section supports the results of Sec.~\mainref{sec:exp}{5} with the significance protocol, gains beyond the RL reward, the effect of SFT data, input and memory ablations, error accumulation on long videos, remaining errors and full grounding results.

\subsection{Evaluation protocol}
\label{supp:protocol}

Sec.~\mainref{sec:exp}{5} calls a difference within noise when the choice of test videos alone could explain it. We describe the evaluation data and the test behind this statement.

\paragraph{Evaluation data.}
The test split has 400 videos, 91 of which are 5\,min or longer.
Unless stated otherwise, results use the default setting of the main table (\cref{supp:splits}), in which SFT is trained on videos of all lengths and RL on videos under 5\,min.
For \gprpo and the step groups of the short-video setting (\cref{supp:trainshort}), we report the mean and standard deviation of three training runs, no pair of which differs significantly; most other systems use a single run.

\paragraph{Paired video bootstrap.}
To test whether a difference between two systems exceeds the variation due to the choice of test videos, we resample test videos with replacement 10{,}000 times and recompute the score difference each time.
A difference is significant if zero lies outside its bootstrap confidence interval, and within noise otherwise; for \gprpo, each resample uses the mean of its three runs.
On our test split, a paired difference between single runs must reach about 1.4 points to be significant, which sets the resolution of our comparisons.
Under this test, \gprpo is within noise of MemAgent and chunk-index GRPO and significantly ahead of GiGPO and chunked SFT-2B, so step groups match stronger credit-assignment schemes.

\subsection{Evaluation beyond the RL reward}
\label{supp:aux}

\begin{table*}[t]
\centering
\caption{\textbf{Auxiliary measures} (test) for the chunked trained systems except \model. Top: relation attributes and identity. Bottom: strict timing, prefix scores and output validity.
EvP/EvR: evidence-record precision/recall. Mod-F1: modality F1. Type acc.: fact-type accuracy. Unc-R: recall of the \textit{uncertain} fact type (all on matched relations).
Identity, Hard Rel-F1 and mean prefix as in \cref{supp:auxmetrics} (identity macro over videos).
Parse: turns with a closed \texttt{<delta>} block. Drop: invalid edit actions. Rep.\ stop, Trunc: turns cut by the repetition stop or the token limit.
\textit{In RL reward}: \cmark{} part of the reward, $\circ$ partly or indirectly, \xmark{} not used.
Bold/underline: best/second 2B system (attribute columns not marked).
GT edit actions: the ground truth written as edit actions, an upper bound for the output format.}
\label{tab:supp_aux_metrics}
\footnotesize
\setlength{\tabcolsep}{0pt}
\begin{tabular*}{\textwidth}{@{\extracolsep{\fill}}lccccccccccc@{}}
\toprule
 & \multicolumn{5}{c}{\textbf{Relation attributes (matched relations)}} & \multicolumn{6}{c}{\textbf{Identity}} \\
\cmidrule(lr){2-6} \cmidrule(l){7-12}
\textbf{System} & EvP & EvR & Mod-F1 & Type acc. & Unc-R & IDF1 & DetA & AssA & HOTA & Frag$\downarrow$ & Merge$\downarrow$ \\
\textit{In RL reward} & \xmark & \xmark & \xmark & $\circ$ & $\circ$ & \xmark & \xmark & \xmark & \xmark & \xmark & \xmark \\
\midrule
SFT-2B & 82.4 & 18.0 & 99.0 & 96.8 & 16.3 & 37.2 & 26.5 & 75.7 & 43.3 & 5.0 & \best{5.3} \\
GiGPO & 89.2 & 21.7 & 99.3 & 95.9 & 0.0 & 39.6 & 28.2 & 78.8 & 45.8 & \best{4.0} & 6.3 \\
Chunk-index GRPO & 87.2 & 28.9 & 99.4 & 95.4 & 33.7 & 38.3 & 27.7 & 74.7 & 44.2 & 4.9 & \second{6.0} \\
MemAgent & 80.2 & 31.6 & 98.6 & 96.0 & 0.6 & \best{42.7} & \best{31.1} & \second{81.6} & \best{49.0} & 5.3 & 6.6 \\
\gprpo & 88.1 & 23.0 & 99.0 & 96.1 & 10.9 & \second{42.3} & \second{30.6} & \best{82.1} & \second{48.7} & \second{4.7} & 6.6 \\
\textit{Reference (9B):} SFT-9B & 87.7 & 34.6 & 99.2 & 96.4 & 19.6 & 41.4 & 29.9 & 79.9 & 47.3 & 4.6 & 4.8 \\
\midrule
GT edit actions & 98.4 & 33.0 & 100.0 & 100.0 & 100.0 & 99.7 & 99.6 & 99.7 & 99.6 & 0.1 & 0.1 \\
\bottomrule
\end{tabular*}

\vspace{8pt}
\begin{tabular*}{\textwidth}{@{\extracolsep{\fill}}lccccccccc@{}}
\toprule
 & \multicolumn{3}{c}{\textbf{Hard Rel-F1}} & \multicolumn{2}{c}{\textbf{Prefix / final}} & \multicolumn{4}{c}{\textbf{Validity}} \\
\cmidrule(lr){2-4} \cmidrule(lr){5-6} \cmidrule(l){7-10}
\textbf{System} & @0.1 & @0.3 & @0.5 & Mean prefix & \metric & Parse & Drop$\downarrow$ & Rep.\ stop$\downarrow$ & Trunc$\downarrow$ \\
\textit{In RL reward} & $\circ$ & $\circ$ & $\circ$ & $\circ$ & \cmark & \cmark & \cmark & \xmark & $\circ$ \\
\midrule
SFT-2B & 11.1 & 10.3 & 9.3 & 25.2 & 19.4 & 98.0 & \second{0.2} & 18.1 & 19.4 \\
GiGPO & 13.5 & 12.7 & 11.4 & \second{27.0} & 22.2 & \second{99.7} & \best{0.0} & 8.2 & 7.2 \\
Chunk-index GRPO & \best{14.0} & \best{13.1} & \best{11.8} & 26.6 & 22.8 & \best{99.9} & \best{0.0} & 11.0 & 8.8 \\
MemAgent & \second{13.9} & \second{12.9} & \second{11.5} & \best{28.9} & \second{23.3} & 99.2 & 0.3 & \best{3.5} & \second{3.8} \\
\gprpo & 13.7 & 12.8 & \second{11.5} & \best{28.9} & \best{23.6} & 99.6 & \second{0.2} & \second{4.1} & \best{3.4} \\
\textit{Reference (9B):} SFT-9B & 12.6 & 11.7 & 10.6 & 27.9 & 22.2 & 98.9 & 0.0 & 12.1 & 12.6 \\
\midrule
GT edit actions & 100.0 & 99.9 & 99.9 & 99.8 & 99.9 & 100.0 & 0.0 & 0.0 & 0.0 \\
\bottomrule
\end{tabular*}
\end{table*}

The RL reward is the per-turn difference of the balanced \metric with identity measures disabled (\cref{supp:rl}), so the gains of RL could be limited to the rewarded measures.
To test this, we compare \gprpo with its initialization, chunked SFT-2B, on the broader measures of \cref{tab:supp_aux_metrics}, which marks those used in the reward.

\paragraph{RL improves identity tracking without an identity reward.}
Although identity is not rewarded, \gprpo significantly raises IDF1, AssA and HOTA.
The gain is clearest in AssA, which measures whether matched mentions keep the same identity; the remaining identity errors of all chunked models are mostly missed mentions (low DetA) rather than identity switches.
RL on graph structure thus also teaches consistent identities across chunks, a property that the graph reward never measures.

\paragraph{The gains persist under strict timing and along the whole stream.}
Hard Rel-F1, which credits a matched relation only if its interval reaches a given tIoU, rises at every threshold (significantly at tIoU 0.5) by about as much as the soft relation F1.
The mean prefix score, which evaluates the graph after every chunk against the ground truth known up to that chunk, rises by about as much as the final score.
The gain therefore does not come from loose interval matching and holds along the whole stream, not only at its end.

\paragraph{RL makes the output more precise and better formed.}
After RL, evidence precision rises significantly, while modality F1 and fact-type accuracy barely change.
Turns cut by the repetition stop or the token limit become much rarer, although the repetition stop is never used during RL.
Together with the identity and timing results, these findings show that RL improves the graph beyond its reward.

\subsection{Effect of the SFT data}
\label{supp:trainshort}

Since RL uses only videos under 5\,min, long videos enter training only through the SFT data. To measure their contribution, we restrict SFT to short videos and vary the number of SFT videos.
In this short-video setting (\cref{supp:splits}), also used for the reward ablations of Tab.~\mainref{tab:reward}{7}, the long test videos come from sources that neither SFT nor RL has seen.

\paragraph{Training SFT on videos of all lengths helps every chunked model.}
All-length SFT, the default setting, significantly improves step groups on test and val, and every chunked model gains at least numerically.
With RL unchanged, this gain comes from the SFT data alone. MemAgent and GiGPO gain more than step groups, so MemAgent is significantly below them in the short-video setting but within noise of \gprpo in the default setting.
Credit-assignment schemes should thus be compared within one training setting.

\paragraph{SFT keeps improving with more training videos.}
\label{supp:datasize}%
To test whether SFT has saturated on \dataset, we train chunked SFT-2B on random subsets of the training videos. Its score rises with every doubling of the training set on both test and val.
The gains come from videos under 5\,min, while the long-video score plateaus beyond a quarter of the data.
At equal optimizer steps, one epoch over all videos outperforms two epochs over half of them, so the number of videos matters.
More annotated videos would thus further improve SFT, yet \model stays above every point of this curve, so RL adds a gain that SFT does not reach with the available data.

\subsection{Input and memory ablations}
\label{supp:ablate}

\begin{table*}[t]
\centering
\caption{\textbf{Test-time input and memory ablations of \model} (test).
We remove inputs at test time from the model trained with all inputs.
Metadata: title, channel, source type and upload date.
$\Delta$: difference to the same model with all inputs and predicted memory, computed before rounding.
Empty: turns with an empty response (\%).
Mask: \grf{}@0.5 of the decoded masks (--: not evaluated).}
\label{supp:tab:ablate}
\footnotesize
\setlength{\tabcolsep}{3.4pt}
\begin{tabular}{@{}lccccccccccc@{}}
\toprule
 & & & \multicolumn{4}{c}{Component F1} & & \multicolumn{2}{c}{Duration} & & \\
\cmidrule(lr){4-7}\cmidrule(lr){9-10}
Setting & \metric & $\Delta$ & Node & Rel. & Nested & Conv. & \emgf & $<$5\,min & $\geq$5\,min & Empty & Mask \\
\midrule
\grouprow{12}{\model, inputs removed at test time}
\oursrow All inputs, predicted memory & 23.9 & -- & 31.4 & 13.0 & 11.9 & 39.2 & 24.2 & 30.7 & 16.7 & 2.4 & 39.2 \\
$-$ metadata & 22.9 & $-$1.0 & 30.3 & 13.1 & 12.1 & 36.0 & 23.3 & 30.6 & 15.1 & 2.2 & 37.3 \\
$-$ OCR & 20.2 & $-$3.7 & 27.7 & 3.3 & 11.6 & 38.3 & 21.9 & 25.9 & 15.1 & 3.0 & -- \\
$-$ frames & 16.3 & $-$7.5 & 27.1 & 5.2 & 8.8 & 24.3 & 18.8 & 21.3 & 11.3 & 2.9 & -- \\
$-$ ASR & 7.6 & $-$16.3 & 17.3 & 12.6 & 0.1 & 0.2 & 10.5 & 10.2 & 2.1 & 41.7 & 35.7 \\
$-$ ASR, OCR & 2.8 & $-$21.1 & 8.3 & 2.7 & 0.0 & 0.0 & 4.2 & 3.9 & 0.9 & 71.0 & 30.8 \\
\grouprow{12}{Memory replaced at test time (all inputs)}
\oursrow \model, GT memory & 35.2 & $+$11.4 & 45.1 & 24.8 & 20.5 & 50.6 & 36.2 & 36.9 & 33.6 & 1.9 & -- \\
\oursrow \model, no memory & 15.8 & $-$8.1 & 29.0 & 8.6 & 7.0 & 18.6 & 19.1 & 21.5 & 9.4 & 2.1 & -- \\
\oursrow \model-9B, predicted memory & 24.4 & -- & 30.0 & 13.9 & 14.0 & 39.9 & 24.2 & 33.1 & 15.7 & 0.5 & 41.2 \\
\oursrow \model-9B, GT memory & 40.0 & $+$15.6 & 49.5 & 29.9 & 23.1 & 57.6 & 40.4 & 40.6 & 39.6 & 0.6 & -- \\
\oursrow \model-9B, no memory & 16.7 & $-$7.7 & 29.4 & 9.1 & 7.6 & 20.8 & 19.6 & 23.1 & 9.6 & 0.4 & -- \\
\bottomrule
\end{tabular}
\end{table*}

To identify the inputs on which \model relies and to test whether its graph memory is needed, we remove each input or replace the predicted memory at test time for the model trained with all inputs (\cref{supp:tab:ablate}).

\paragraph{Speech transcripts are the most important input.}
Removing ASR causes by far the largest drop, followed by frames and OCR, while removing metadata changes the score within noise.
Part of the ASR drop is due to abstention: without ASR, many turns are empty, and \emgf precision rises while recall collapses.
Without frames, the recall of nodes with only visual evidence falls sharply, and conversation F1 drops because the prompt lacks visual speaker cues.
Most graph content in \dataset is thus conveyed by speech, while frames are needed for visual entities and speaker attribution.

\paragraph{Graph memory keeps identities consistent across chunks.}
Without the memory, \model loses much of its score and person identities fragment far more often.
The memory gives no gain on videos under 1\,min, which mostly have a single chunk, and a clear gain in every longer duration bucket.
The gain thus comes from passing entities and identities between chunks. Ground-truth memory raises \model and \model-9B much further, and the next subsection uses this gap to study error accumulation.

\subsection{Error accumulation on long videos}
\label{supp:exp-memory}

\begin{table*}[t]
\centering
\caption{\textbf{Predicted, ground-truth and no memory} (test).
Gap: \metric with GT minus predicted memory, overall and per duration bucket, computed before rounding. --: not evaluated.
``No memory corruption'': SFT-2B trained without memory corruption (\cref{supp:sft}).}
\label{supp:tab:exposure}
\footnotesize
\setlength{\tabcolsep}{3.6pt}
\begin{tabular}{@{}lccccccccc@{}}
\toprule
 & & & & & \multicolumn{5}{c}{Gap per duration bucket} \\
\cmidrule(lr){6-10}
Model & Predicted & GT memory & No memory & Gap & $<$1\,min & 1--3\,min & 3--5\,min & 5--10\,min & 10--20\,min \\
\midrule
\grouprow{10}{Default setting}
SFT-2B & 19.4 & 33.8 & 13.8 & +14.5 & $-$0.6 & +2.7 & +9.0 & +20.8 & +22.8 \\
SFT-2B, no memory corruption & 19.8 & 33.9 & -- & +14.1 & $-$1.0 & +3.8 & +9.6 & +18.6 & +23.8 \\
GiGPO & 22.2 & 33.2 & -- & +11.0 & $-$0.9 & +4.5 & +7.6 & +14.8 & +17.4 \\
Chunk-index GRPO & 22.8 & 33.4 & -- & +10.7 & 0.0 & +1.6 & +6.4 & +17.2 & +16.2 \\
MemAgent & 23.3 & 33.6 & -- & +10.3 & $-$0.1 & +2.6 & +6.6 & +15.3 & +15.0 \\
\oursrow \model & 23.9 & 35.2 & 15.8 & +11.4 & +0.5 & +4.7 & +8.0 & +16.8 & +16.9 \\
\midrule
\textit{Reference (9B):} SFT-9B & 22.2 & 39.2 & 15.3 & +17.0 & $-$0.2 & +5.4 & +10.2 & +26.7 & +26.1 \\
\oursrow \textit{9B:} \model & 24.4 & 40.0 & 16.7 & +15.6 & +0.4 & +3.6 & +10.1 & +22.5 & +24.8 \\
\grouprow{10}{Short-video setting}
SFT-2B & 16.0 & 27.8 & 12.8 & +11.8 & +1.1 & +4.3 & +10.2 & +11.6 & +15.9 \\
GiGPO & 20.6 & 30.1 & -- & +9.5 & +0.8 & +3.9 & +5.4 & +12.0 & +14.1 \\
Chunk-index GRPO & 22.1 & 30.0 & -- & +8.0 & +0.4 & +2.7 & +6.8 & +7.8 & +11.5 \\
MemAgent & 21.5 & 29.6 & -- & +8.1 & $-$0.8 & +4.9 & +6.4 & +8.2 & +12.4 \\
\midrule
\textit{Reference (9B):} SFT-9B & 20.7 & 34.6 & 14.7 & +13.9 & +0.1 & +4.8 & +10.5 & +18.4 & +18.7 \\
\bottomrule
\end{tabular}
\end{table*}

\begin{figure}[t]
\centering
\includegraphics[width=\linewidth]{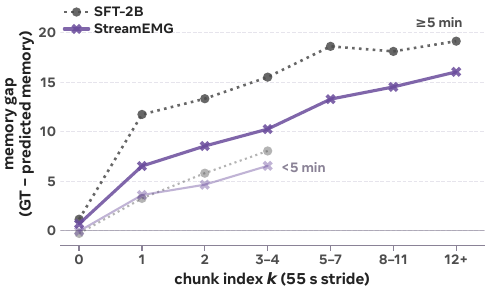}
\caption{\textbf{Memory gap per chunk index} (test) for SFT-2B and \model. Prefix \metric after chunk $k$, GT minus predicted memory, on videos of ${\geq}5$\,min (bold) and ${<}5$\,min (faint).}
\label{fig:supp_memgap}
\end{figure}

On long videos, \model scores far below its short-video level, although it still clearly outperforms SFT (Fig.~\mainref{fig:analysis}{5}c).
One cause is error accumulation: unlike the scratchpad of MemAgent, which is overwritten and scored only at the end, the graph of \model is scored in full and conditions every later chunk.
To quantify these errors, we evaluate each model with predicted, ground-truth and no memory (\cref{supp:baselines}) and report the memory gap of \cref{supp:auxmetrics}, \ie the \metric with ground-truth memory minus that with predicted memory. Since ground-truth memory also reveals proper names, the gap is an upper bound on the error caused by memory.

\paragraph{Errors accumulate mainly over the first chunks.}
On long videos, the memory gap of \model grows quickly over the first few chunks and then rises only slowly (\cref{fig:supp_memgap}).
The prefix \metric on val shows the same pattern, declining over the first six chunks and then stabilizing.
Most of these errors concern identities: since \model emits no merge or update actions at test time, later utterances stay assigned to a wrongly reused speaker node, and a predicted person merges several ground-truth identities far more often on long videos.
The memory error is thus dominated by early identity mistakes rather than a steady loss of information.

\paragraph{The models use their own memory, and RL narrows the gap.}
Every trained model scores lower without memory than with predicted memory, so the models rely on the memory they write.
The memory gaps in \cref{supp:tab:exposure} are positive for every model, near zero on videos under 1\,min and largest on the longest videos.
The chunked RL models have smaller gaps than SFT-2B, both overall and at every chunk of long videos (\cref{fig:supp_memgap}).
The larger gap of \model-9B comes from a higher score with ground-truth memory, not a lower one with predicted memory.
Since ground-truth memory recovers most of the long-video drop of \model (\cref{supp:tab:ablate}), memory errors account for much of this drop, and RL reduces these errors but does not remove them.

\subsection{Error analysis}
\label{supp:errors}

\begin{table}[t]
\centering
\caption{\textbf{Oracle error analysis of \model} (test).
Top: gain in \metric from a per-class oracle fix. The fixes overlap and do not add up.
A node has no candidate if its best type-compatible label similarity to any node of the other graph is below 0.3, and a near miss if it is 0.3 to 0.5.
Bottom: shares in \%.}
\label{supp:tab:errors}
\footnotesize
\setlength{\tabcolsep}{3pt}
\begin{tabular}{@{}>{\raggedright\arraybackslash}p{6.6cm}c@{}}
\toprule
\multicolumn{2}{@{}l}{\textit{Oracle fix (gain in \metric)}} \\
Recover top-level relations whose subject or object has no candidate or a near miss & $+$11.3 \\
Recover nested relations with an unaligned subject or object & $+$9.0 \\
Recover missing GT conversations & $+$6.6 \\
Correct all speaker attributions & $+$5.6 \\
Recover GT nodes without candidate & $+$5.3 \\
Recover nested relations in an unaligned parent conversation & $+$3.1 \\
Give matched nodes full credit & $+$2.3 \\
Drop unmatched predicted top-level relations whose subject or object has no candidate or a near miss & $+$0.9 \\
Perfect intervals of matched top-level relations & $+$0.4 \\
Perfect predicates of matched top-level relations & $+$0.1 \\
\midrule
\multicolumn{2}{@{}l}{\textit{Shares (\%)}} \\
Unmatched GT top-level relations with an unaligned subject or object & 77.9 \\
GT conversations matched & 62.8 \\
Speaker correct in matched conversations & 64.4 \\
\bottomrule
\end{tabular}
\end{table}

To locate the largest remaining error sources, we apply oracle fixes to the predicted graphs of \model. Each fix corrects one error class with the ground truth, and its gain in \metric is the cost of that class (\cref{supp:tab:errors}).

\paragraph{Entity and speaker recognition leave the most room for improvement.}
Most missed top-level relations have a subject or object aligned to no predicted node.
Recovering top-level and nested relations with such an unaligned endpoint gives the two largest gains, ahead of recovering missing conversations and correcting speaker attributions.
In contrast, perfecting intervals and predicates of matched relations or removing unmatched predictions adds little.
\model thus predicts predicates and timing nearly correctly on matched relations, and further gains require better entity and speaker recognition rather than better relation prediction.

\subsection{Grounding}
\label{supp:ground}

\begin{table*}[t]
\centering
\caption{\textbf{Grounded \emg generation} (test, $|\mathcal{B}|=4{,}596$ (chunk, entity) pairs with a ground-truth mask). Tab.~\mainref{tab:ground}{6} of the main paper gives a summary.
{\grf}@$\theta$ is defined in \cref{supp:auxmetrics}.
Raw box: the box written by the model against the box of the GT mask.
Mask: the mask of frozen SAM~3~\cite{carion2026sam3}, prompted with the written box or decoded from the mask token, against the GT mask.
m\_vIoU: tube IoU after SAM~3 propagation over the frames of the chunk.
All grounded models start from their own grounded SFT and then follow the RL recipe of \gprpo (\cref{supp:grounding}).
Shaded: \model and \model-9B (Sec.~\mainref{sec:method_ground}{4.3}). \textbf{Bold}: best per column.}
\label{supp:tab:ground}
\footnotesize
\setlength{\tabcolsep}{4pt}
\begin{tabular}{@{}lcccccc@{}}
\toprule
 & Raw box & \multicolumn{3}{c}{Mask \grf} & & \\
\cmidrule(lr){3-5}
Model & {\grf}@0.5 & @0.3 & @0.5 & @0.7 & m\_vIoU & \metric \\
\midrule
\grouprow{7}{Boxes written as text $\rightarrow$ frozen SAM~3 box prompt}
Grounded SFT & 31.3 & 32.0 & 30.9 & 29.2 & 20.7 & 20.5 \\
\rowindent + RL, no box reward & 34.3 & 33.8 & 32.1 & 28.9 & 19.2 & 22.8 \\
\rowindent + RL, box reward & \best{37.5} & 38.0 & 36.1 & 33.2 & 21.6 & 22.5 \\
\grouprow{7}{Mask token $\rightarrow$ MLP head $\rightarrow$ frozen SAM~3 mask decoder}
Mask-token SFT & -- & 31.6 & 30.7 & 29.1 & 20.6 & 19.4 \\
\rowindent + RL, no mask reward & -- & 35.1 & 34.1 & 32.3 & 21.3 & 22.7 \\
\oursrow \rowindent + RL, mask reward (\model) & -- & 40.2 & 39.2 & 37.3 & 23.6 & 23.9 \\
Mask-token SFT-9B & -- & 37.5 & 36.4 & 34.7 & \best{24.2} & 22.6 \\
\oursrow \rowindent + RL, mask reward (\model-9B) & -- & \best{42.0} & \best{41.2} & \best{39.5} & 22.8 & \best{24.4} \\
\grouprow{7}{Training-free: entities of \model $\rightarrow$ SAM~3 text prompt}
Prompt = entity name & -- & 36.8 & 36.0 & 34.3 & -- & 23.9 \\
Prompt = entity type & -- & 33.6 & 32.9 & 31.7 & -- & 23.9 \\
\midrule
\textcolor{gray}{\textit{GT boxes $\rightarrow$ SAM~3 (optimistic bound)}} & \textcolor{gray}{\textit{100.0}} & \textcolor{gray}{\textit{95.5}} & \textcolor{gray}{\textit{91.7}} & \textcolor{gray}{\textit{86.9}} & \textcolor{gray}{\textit{40.8}} & \textcolor{gray}{--} \\
\bottomrule
\end{tabular}
\end{table*}

To locate the entities of the graph in the frames, Sec.~\mainref{sec:exp}{5} compares writing boxes as text with decoding masks from a mask token and selects the mask token for \model. \Cref{supp:tab:ground} gives the full results, adding RL without a grounding reward, a training-free baseline and the 9B model.

\paragraph{Boxes written as text need a box reward to improve masks.}
RL without a box reward significantly raises the \grf{}@0.5 of the raw boxes, but most of this gain is lost when SAM~3 turns the boxes into masks, and the tube m\_vIoU does not improve.
With the box reward, mask \grf{} rises significantly above both grounded SFT and RL without the reward at every IoU threshold, with no significant change in \metric.
The graph reward alone thus does not make the boxes precise enough, and box RL with the box reward is the strongest baseline that writes boxes as text.

\paragraph{The mask token grounds entities better than boxes written as text.}
Before RL, the two approaches are on par, but the mask token gains more from RL: even without a grounding reward, mask-token RL scores between box RL without and with the box reward.
With the mask reward, \model significantly outperforms box RL with the box reward and mask-token RL without the reward, has the best tube m\_vIoU of the 2B models and keeps its \metric within the range of the three \gprpo runs.
The mask token also outperforms prompting SAM~3 on the same frames with the name or type of each entity of \model.
The mask token with the mask reward is thus better and adds grounding without reducing graph quality.

\paragraph{Scaling to 9B improves grounding further.}
With the same pipeline on Qwen3.5-9B, \model-9B obtains the best mask \grf{} of all our models, significantly above box RL with the box reward.
Most of the gain from scale already appears after SFT, where the 9B mask-token model significantly exceeds the 2B one in both mask \grf{} and \metric.
On \metric alone, MemAgent at 9B and \model-9B are on par, but only \model-9B grounds the entities it describes.
The mask-token approach with the mask reward thus scales with model size.

\section{Downstream studies}
\label{supp:downstream}

To test whether \model's graphs can serve as a structured video index that other systems search, we run the two downstream studies of Sec.~\mainref{sec:exp-downstream}{5.5}.
The first retrieves videos from a collection (\cref{supp:retrieval}), and the second locates a briefly mentioned fact in hours of concatenated videos (\cref{supp:niah}).

\providecommand{\niahgrey}[1]{\textcolor{gray}{\textit{#1}}}

\subsection{Structured video retrieval}
\label{supp:retrieval}

A dense video embedding compresses a clip into a vector and cannot enforce constraints on speakers or event counts, and a description states them imprecisely and matches only by similarity.
An \emg stores the video as typed facts with speakers, times and evidence, which a query can filter exactly.
To test whether this makes \model's graphs a better index (Tab.~\mainref{tab:retrieval}{8}), we pose natural-language requests and let every system rank all 400 test videos.
For counting queries, systems rank only videos of the named format, so these queries test the count and not format recognition.

\paragraph{Queries.}
To probe the facts that an \emg makes explicit, such as speakers, persons quoted but never heard, and event counts, we instantiate 186 queries in eleven categories from templates, using only the ground-truth graphs and raw transcripts.
To avoid favoring the graphs, we phrase them as plain user requests without \emg vocabulary, \eg ``A hearing in which only one person speaks.'' (C10).
Nine categories are scored (\cref{supp:tab:ret-cat}); the stance (C6) and hedged-claim (C11) categories are exploratory.
The ground-truth positives of a query are the videos whose ground-truth graph fully matches its hand-written SQL statement.
To test whether a system resolves the structure of a request and not only its topic, we add structural hard negatives, \ie videos that match only a relaxed version of the statement, such as videos in which the person is mentioned but never heard.
To separate structural from topical gains, we also report five groups of categories (\cref{supp:tab:ret-cat}); Expressivity collects absence, order and counting, which an embedding cannot express.

\paragraph{Querying the graphs.}
We normalize each graph as in \metric (\cref{supp:norm}) and load it into an SQLite database.
We query the test predictions of \model and, to test the effect of scale, of \model-9B, which applies the same recipe to Qwen3.5-9B (Sec.~\mainref{sec:exp-ground}{5.2}).
Each query is one hand-written SQL statement that matches entity slots to node names through a curated alias set and topic slots also to keywords in node names and spoken text.
To keep the test graphs from influencing the queries, we develop templates, aliases and keywords on validation graphs.
Because a statement returns a set, we rank videos by the completeness of the match (full, relaxed, partial or none), then by the number of matching fragments and by BM25 over the graph text.

\paragraph{Automatic SQL and zero-shot graphs.}
To test whether the graphs remain useful without curated aliases, we also let Qwen3.5-122B-A10B~\cite{qwenteam2026qwen35} write the SQL from the request alone and match entities with the node rule of \metric (\cref{supp:sim}).
To measure the effect of graph quality, we also query the zero-shot Qwen3.5-122B-A10B graphs from Tab.~\mainref{tab:main}{5}.
The standard parser drops a large share of their edit actions, which would conflate format errors with content errors, so we also parse them after six deterministic fixes of referencing errors that do not use the ground truth and recover nearly all dropped actions on the validation set.

\paragraph{Baselines.}
We compare \model with sixteen baselines that cover dense video embeddings, text descriptions and lexical search; all read only the raw inputs and, unless stated otherwise, only the request.
\emph{Video embedding} baselines embed each chunk that \model reads with Qwen3-VL-Embedding-8B~\cite{li2026qwen3vlembedding} and score a video by its best chunk.
\emph{Description} baselines embed Qwen3.5-122B-A10B chunk descriptions with Qwen3-Embedding-8B~\cite{zhang2025qwen3embedding} per chunk or per video, and \emph{transcript} baselines embed the ASR and OCR text.
We also run \emph{BM25}~\cite{robertson2009bm25}, \emph{HyDE}~\cite{gao2023hyde}, \emph{Dense-QE}, which adds the SQL slot terms to the request, and \emph{RRF}~\cite{cormack2009rrf} fusion.
To separate the graph from the curated aliases, \emph{keyword matching} looks up the aliases and keywords of the hand-written SQL in the raw transcript without any graph.
We compare \model with the best baseline per column, chosen after scoring, which is conservative.

\paragraph{Relevance.}
Ground-truth relevance is precise but limited to the facts in the ground-truth graphs, which are therefore not scored under it.
To also credit relevant videos these graphs miss, Qwen3.5-122B-A10B grades a pool of query--video pairs from metadata, ASR, on-screen text and frames, never from graphs or system outputs.
The pool holds the top-ranked videos of all runs, all positives, the hard negatives and random videos.
The judge checks a checklist written from the request and assigns grade 2 if all conditions hold, 1 if some hold and the rest are unclear, and 0 otherwise.
A second judge, Qwen3.5-27B, grades a stratified 30\% sample and agrees with the primary judge at a Cohen's $\kappa$ of 0.85--0.95 on C1, C2, C3 and C10.
We report nDCG@10 from a single run, binary under ground-truth and graded under judge relevance; unjudged videos count as non-relevant, and queries without a judge-relevant video are excluded.

\paragraph{Decision rule.}
To avoid over-interpreting small per-category differences, \model has an \emph{advantage} only if it beats the best baseline under both relevance definitions and a paired bootstrap over queries, stratified by category, is significant under both, with a Holm correction for single categories.
In the structural categories and groups, \model must also beat keyword matching, so that an advantage cannot come from the curated aliases alone.
The label is \emph{baseline better} if a baseline wins by the same standard, and \emph{comparable} otherwise.
C9 and categories with fewer than 15 judge-evaluable queries are indicative.

\begin{table*}[t]
\centering
\caption{\textbf{Structured video retrieval by category} (nDCG@10, 400 test videos) under judge relevance (top) and ground-truth relevance (bottom), which is undefined for the GT graphs.
Categories: C1 topic, C2 shown on screen, C3 speaker heard, C4 statement attribution, C5 quoted but never heard, C7 caption role, C8 multi-hop, C9 temporal order and C10 counting.
Groups: Ctrl.\ (C1, C2), Struct.\ (C3--C5, C7--C10), Core (C3, C4, C7, C8), Expr.\ (C5, C9, C10) and Overall (all nine).
$^\dagger$Indicative.
\textbf{Bold}: best per column and panel, excluding GT.}
\label{supp:tab:ret-cat}
\scriptsize
\setlength{\tabcolsep}{2.6pt}
\renewcommand{\arraystretch}{1.0}
\begin{tabular}{@{}l cc ccccccc ccccc@{}}
\toprule
 & \multicolumn{2}{c}{Control} & \multicolumn{7}{c}{Structural} & \multicolumn{5}{c}{Groups} \\
\cmidrule(lr){2-3}\cmidrule(lr){4-10}\cmidrule(l){11-15}
System & C1 & C2 & C3 & C4 & C5 & C7$^\dagger$ & C8 & C9$^\dagger$ & C10$^\dagger$ & Ctrl. & Struct. & Core & Expr. & Overall \\
\midrule
Queries & 25 & 15 & 25 & 20 & 15 & 15 & 20 & 21 & 15 & 40 & 131 & 80 & 51 & 171 \\
Judge-evaluable queries & 25 & 15 & 23 & 16 & 15 & 10 & 18 & 21 & 13 & 40 & 116 & 67 & 49 & 156 \\
\midrule
\grouprow{15}{Judge relevance (Qwen3.5-122B-A10B)}
\subgrouprow{15}{Graphs queried with SQL}
\oursrow\rowindent \textbf{\model}, hand-written SQL & \best{83.7} & 62.3 & \best{92.1} & \best{95.0} & 68.7 & 69.1 & 77.4 & 73.7 & \best{81.3} & 73.0 & \best{79.6} & 83.4 & \best{74.6} & \best{78.1} \\
\oursrow\rowindent \model, LLM-generated SQL & 78.5 & 60.0 & 87.4 & 81.8 & 65.7 & 68.0 & 59.7 & 69.8 & 75.1 & 69.2 & 72.5 & 74.2 & 70.2 & 71.8 \\
\oursrow\rowindent \model-9B, hand-written SQL & 82.0 & 60.7 & 88.4 & 92.0 & 69.8 & \best{73.7} & \best{81.2} & 72.1 & 80.0 & 71.3 & \best{79.6} & \best{83.8} & 74.0 & 77.8 \\
\rowindent Zero-shot 122B, standard parser & 72.5 & 63.8 & 70.5 & 87.1 & 48.3 & 67.7 & 64.5 & 58.0 & 50.8 & 68.2 & 63.8 & 72.4 & 52.4 & 64.8 \\
\rowindent Zero-shot 122B, after format repair & 82.1 & 73.0 & 86.2 & 92.3 & 69.5 & 67.8 & 68.2 & \best{76.1} & 60.7 & \best{77.6} & 74.4 & 78.6 & 68.7 & 75.1 \\
\subgrouprow{15}{Without graphs (16 baselines)}
\rowindent Keyword matching & 83.5 & 41.5 & 73.5 & 77.6 & \best{82.8} & 53.2 & 78.4 & 72.2 & 30.7 & 62.5 & 66.9 & 70.7 & 61.9 & 65.9 \\
\rowindent Video emb.\ (frames) & 47.5 & \best{74.2} & 64.3 & 71.7 & 23.1 & 63.5 & 60.1 & 55.1 & 31.8 & 60.8 & 52.8 & 64.9 & 36.7 & 54.6 \\
\rowindent Video emb.\ (frames + ASR) & 64.4 & 70.0 & 74.5 & 87.8 & 47.8 & 71.8 & 71.1 & 55.2 & 28.9 & 67.2 & 62.4 & 76.3 & 44.0 & 63.5 \\
\rowindent Video emb.\ (frames + ASR + OCR) & 60.2 & 68.3 & 71.0 & 84.9 & 39.9 & 69.3 & 69.9 & 56.9 & 27.1 & 64.3 & 59.9 & 73.8 & 41.3 & 60.8 \\
\rowindent Video emb.\ (Dense-QE) & 59.4 & 67.4 & 73.0 & 85.2 & 38.6 & 69.3 & 69.2 & 56.2 & 27.1 & 63.4 & 59.8 & 74.2 & 40.7 & 60.6 \\
\rowindent Descriptions: best chunk & 61.0 & 63.0 & 68.4 & 87.6 & 61.5 & 49.9 & 76.3 & 53.9 & 21.4 & 62.0 & 59.9 & 70.5 & 45.6 & 60.3 \\
\rowindent Descriptions: whole video & 51.4 & 55.1 & 63.2 & 88.7 & 50.8 & 49.5 & 63.7 & 45.7 & 17.0 & 53.2 & 54.1 & 66.3 & 37.8 & 53.9 \\
\rowindent Descriptions: HyDE & 49.4 & 54.4 & 60.9 & 82.5 & 45.2 & 33.3 & 64.5 & 28.2 & 21.9 & 51.9 & 48.1 & 60.3 & 31.8 & 48.9 \\
\rowindent Descriptions: Dense-QE & 59.9 & 62.9 & 67.8 & 85.2 & 61.6 & 53.1 & 78.9 & 56.0 & 21.3 & 61.4 & 60.5 & 71.3 & 46.3 & 60.7 \\
\rowindent Descriptions: BM25 & 72.9 & 71.5 & 83.8 & 91.8 & 79.7 & 60.7 & 69.7 & 71.4 & 36.6 & 72.2 & 70.5 & 76.5 & 62.6 & 70.9 \\
\rowindent Transcript: best chunk & 66.3 & 44.7 & 53.4 & 73.3 & 55.6 & 44.7 & 67.4 & 44.4 & 23.9 & 55.5 & 51.8 & 59.7 & 41.3 & 52.6 \\
\rowindent Transcript: whole video & 55.0 & 41.6 & 49.6 & 77.9 & 49.0 & 42.3 & 59.4 & 41.3 & 15.4 & 48.3 & 47.9 & 57.3 & 35.3 & 48.0 \\
\rowindent Transcript: HyDE & 57.4 & 39.9 & 47.1 & 72.7 & 48.2 & 37.5 & 64.2 & 30.8 & 24.6 & 48.7 & 46.5 & 55.4 & 34.5 & 46.9 \\
\rowindent Transcript: Dense-QE & 66.1 & 44.0 & 52.4 & 70.7 & 56.9 & 42.5 & 69.4 & 45.1 & 24.1 & 55.1 & 51.6 & 58.8 & 42.1 & 52.4 \\
\rowindent Transcript: BM25 & 64.0 & 31.9 & 74.9 & 79.5 & 75.2 & 39.5 & 67.3 & 64.1 & 27.8 & 48.0 & 61.2 & 65.3 & 55.7 & 58.3 \\
\rowindent RRF fusion & 67.7 & 59.8 & 69.9 & 90.5 & 70.5 & 59.9 & 72.6 & 58.4 & 22.6 & 63.8 & 63.5 & 73.2 & 50.5 & 63.6 \\
\cmidrule(l){1-15}
\niahgrey{GT graphs, hand-written SQL (reference)} & \niahgrey{80.3} & \niahgrey{78.1} & \niahgrey{98.0} & \niahgrey{94.1} & \niahgrey{82.3} & \niahgrey{71.3} & \niahgrey{78.0} & \niahgrey{83.9} & \niahgrey{68.7} & \niahgrey{79.2} & \niahgrey{82.3} & \niahgrey{85.4} & \niahgrey{78.3} & \niahgrey{81.6} \\
\midrule
\grouprow{15}{Ground-truth relevance (GT-graph full match)}
\subgrouprow{15}{Graphs queried with SQL}
\oursrow\rowindent \textbf{\model}, hand-written SQL & 83.7 & 46.3 & \best{89.5} & 90.1 & 71.4 & 81.8 & 76.7 & \best{86.5} & \best{70.8} & 65.0 & 81.0 & 84.5 & \best{76.2} & 77.4 \\
\oursrow\rowindent \model, LLM-generated SQL & 71.7 & 42.5 & 87.2 & 76.7 & 66.0 & \best{88.5} & 61.2 & 77.2 & 68.2 & 57.1 & 75.0 & 78.4 & 70.5 & 71.0 \\
\oursrow\rowindent \model-9B, hand-written SQL & \best{86.9} & \best{50.1} & 83.7 & \best{98.5} & 75.0 & 82.0 & \best{90.7} & 83.1 & 67.7 & \best{68.5} & \best{83.0} & \best{88.7} & 75.3 & \best{79.8} \\
\rowindent Zero-shot 122B, standard parser & 68.2 & 46.3 & 68.6 & 70.2 & 39.3 & 62.8 & 82.1 & 64.7 & 42.7 & 57.2 & 61.5 & 70.9 & 48.9 & 60.5 \\
\rowindent Zero-shot 122B, after format repair & 81.4 & 48.8 & 80.9 & 88.4 & 67.7 & 76.6 & 83.9 & 78.6 & 56.8 & 65.1 & 76.1 & 82.4 & 67.7 & 73.7 \\
\subgrouprow{15}{Without graphs (16 baselines)}
\rowindent Keyword matching & 80.6 & 29.7 & 70.2 & 68.8 & \best{83.7} & 53.4 & 85.6 & 74.5 & 31.6 & 55.2 & 66.8 & 69.5 & 63.3 & 64.2 \\
\rowindent Video emb.\ (frames) & 36.1 & 33.4 & 61.3 & 67.7 & 28.6 & 67.7 & 73.7 & 52.9 & 31.2 & 34.8 & 54.7 & 67.6 & 37.6 & 50.3 \\
\rowindent Video emb.\ (frames + ASR) & 48.7 & 34.1 & 68.7 & 86.8 & 45.6 & 68.0 & 89.0 & 58.8 & 29.9 & 41.4 & 63.8 & 78.1 & 44.7 & 58.8 \\
\rowindent Video emb.\ (frames + ASR + OCR) & 43.2 & 31.9 & 65.4 & 87.2 & 39.4 & 65.6 & 88.3 & 66.3 & 31.5 & 37.6 & 63.4 & 76.6 & 45.7 & 57.7 \\
\rowindent Video emb.\ (Dense-QE) & 42.3 & 31.9 & 67.4 & 87.5 & 37.9 & 65.1 & 87.3 & 63.8 & 31.5 & 37.1 & 63.0 & 76.9 & 44.4 & 57.2 \\
\rowindent Descriptions: best chunk & 48.1 & 29.2 & 63.4 & 89.1 & 59.7 & 45.2 & 83.3 & 55.3 & 22.3 & 38.7 & 59.8 & 70.3 & 45.8 & 55.1 \\
\rowindent Descriptions: whole video & 39.4 & 28.7 & 58.4 & 92.1 & 47.5 & 45.7 & 71.7 & 49.8 & 20.6 & 34.0 & 55.1 & 67.0 & 39.3 & 50.4 \\
\rowindent Descriptions: HyDE & 35.7 & 21.8 & 52.8 & 81.4 & 42.3 & 27.7 & 75.2 & 23.6 & 23.4 & 28.7 & 46.6 & 59.3 & 29.8 & 42.7 \\
\rowindent Descriptions: Dense-QE & 48.1 & 28.1 & 63.5 & 86.3 & 58.5 & 45.3 & 87.2 & 57.4 & 22.2 & 38.1 & 60.1 & 70.6 & 46.0 & 55.2 \\
\rowindent Descriptions: BM25 & 62.7 & 41.4 & 77.9 & 93.4 & 74.1 & 69.4 & 80.4 & 77.5 & 34.7 & 52.1 & 72.5 & 80.3 & 62.1 & 67.9 \\
\rowindent Transcript: best chunk & 54.6 & 24.1 & 47.4 & 75.2 & 51.5 & 35.5 & 78.3 & 49.0 & 25.5 & 39.4 & 51.8 & 59.1 & 42.0 & 49.0 \\
\rowindent Transcript: whole video & 47.0 & 20.6 & 44.7 & 79.8 & 43.4 & 37.7 & 66.8 & 44.2 & 18.8 & 33.8 & 47.9 & 57.3 & 35.5 & 44.8 \\
\rowindent Transcript: HyDE & 42.7 & 16.5 & 42.2 & 70.2 & 47.6 & 32.5 & 72.3 & 30.2 & 30.7 & 29.6 & 46.5 & 54.3 & 36.1 & 42.8 \\
\rowindent Transcript: Dense-QE & 56.3 & 23.7 & 46.4 & 71.2 & 54.2 & 38.0 & 80.6 & 48.8 & 25.5 & 40.0 & 52.1 & 59.0 & 42.9 & 49.4 \\
\rowindent Transcript: BM25 & 60.3 & 22.5 & 71.5 & 74.5 & 77.7 & 42.7 & 71.4 & 70.2 & 29.2 & 41.4 & 62.4 & 65.0 & 59.0 & 57.8 \\
\rowindent RRF fusion & 57.0 & 34.5 & 65.3 & 88.6 & 65.2 & 53.9 & 79.9 & 64.0 & 23.3 & 45.8 & 62.9 & 71.9 & 50.8 & 59.1 \\
\bottomrule
\end{tabular}
\end{table*}

\paragraph{Graphs give an advantage on structural queries.}
\model's graphs are a better index than every baseline for structural queries and are not worse on any category (\cref{supp:tab:ret-cat}).
With hand-written SQL, \model has an \emph{advantage} on Structural, Expressivity, Overall and counting, with the largest margin on counting, and no category is \emph{baseline better}.
The graphs also separate structural positives from structural hard negatives better than every baseline.
The gain thus comes from the facts that an \emg makes explicit, such as speakers, quotations and counts, without harming topical search.
\model-9B performs on par with \model, so the index quality is preserved across model sizes.

\paragraph{The gain requires the full structural match.}
Ranking by the relaxed match alone drops \model's Structural score below the best baseline, so the advantage comes from the structural constraints in the graph and not from the entity and topic matches that a relaxed query shares with text search.

\paragraph{Automatically written SQL matches the best baseline.}
With SQL written by Qwen3.5-122B-A10B, \model is \emph{comparable} to the best baseline in every group and keeps its counting \emph{advantage} (\cref{supp:tab:ret-cat}).
An off-the-shelf LLM can thus query the graphs directly, and as the graphs are identical, the gap to hand-written SQL lies in the queries.

\paragraph{Better graphs give better retrieval.}
Repairing the format of the zero-shot 122B graphs raises their retrieval quality substantially, but they remain below \model (\cref{supp:tab:ret-cat}).
The value of an \emg as an index thus depends on the accuracy of its facts, and the 2B \model yields a better index than a much larger zero-shot model.

\subsection{Needle-in-a-haystack search}
\label{supp:niah}

Whole-video retrieval does not test whether small details are preserved, since a video can often be found by its topic.
We therefore test whether \emgs can serve as a searchable memory of long back-to-back video streams, such as a recorded TV channel.
A system receives a request for a short fact (the needle) and must find the 55-s segment containing it among up to 7\,h of similar footage.
\cref{tab:supp_niah_main} extends Tab.~\mainref{tab:niah}{9} of the main paper with more systems and settings.

\begin{table*}[t]
\centering
\caption{\textbf{Needle-in-a-haystack Hit@1} on four structured needle types (ground-truth / adjudicated relevance).
\model (oracle boundaries) places per-video graphs at their offsets.
All other systems, including \model (streamed), see no video boundaries, except Description emb., which describes each video.
DN: the two Democracy Now!\ streams. \underline{Underlined}: best baseline per column. --: not run.}
\label{tab:supp_niah_main}
\footnotesize
\setlength{\tabcolsep}{3.4pt}
\begin{tabular}{@{}lcccccccc@{}}
\toprule
 & \multicolumn{5}{c}{Stream length} & \multicolumn{2}{c}{1-h variants} & \\
\cmidrule(lr){2-6}\cmidrule(lr){7-8}
System & 0.5\,h & 1\,h & 2\,h & 4\,h & 7\,h & Hard distr. & Same topic & DN \\
\midrule
\grouprow{9}{\model}
\oursrow \model (oracle boundaries) & 87.7/88.1 & 86.7/87.1 & 85.9/85.9 & 84.9/85.8 & 82.3/82.3 & 86.5/86.5 & 86.9/86.9 & 87.6/87.6 \\
\oursrow \model (streamed) & 77.4/77.8 & 79.6/80.8 & 80.5/82.2 & 72.0/73.6 & 67.9/68.4 & 77.7/78.2 & 81.8/81.8 & 78.3/78.9 \\
\grouprow{9}{Embeddings}
Video emb.\ & 71.2/73.3 & 70.4/72.1 & 67.2/69.3 & 61.5/62.3 & 58.6/60.8 & 65.5/67.7 & 68.2/69.9 & 64.0/67.1 \\
Text emb.\ & 55.6/58.8 & 48.8/51.2 & 46.1/47.7 & 43.1/44.4 & 36.3/38.4 & 46.3/47.2 & 44.9/46.2 & 36.6/39.1 \\
Description emb.\ & 60.1/63.8 & 55.0/57.9 & 51.9/53.5 & 50.6/51.9 & 42.6/45.1 & 54.1/55.5 & 48.3/50.4 & 38.5/41.0 \\
\grouprow{9}{Lexical}
BM25 & 74.5/75.7 & 70.8/71.7 & 65.6/66.0 & 64.4/64.9 & 59.9/60.3 & 66.4/66.4 & 68.2/68.2 & 68.9/69.6 \\
BM25 (parsed keywords) & 79.8/81.5 & 77.5/78.8 & 78.4/79.7 & \underline{76.6/77.0} & 73.4/73.8 & 75.1/75.5 & 77.1/77.1 & \underline{76.4/76.4} \\
\grouprow{9}{Long context (Qwen3.5-122B-A10B)}
LC (transcript) & 74.5/75.3 & 77.5/78.8 & 74.3/75.1 & 75.7/76.6 & 70.0/70.5 & 74.2/75.1 & 71.6/72.5 & 67.7/69.6 \\
LC (256 frames) & -- & 47.1/47.9 & -- & 27.6/28.5 & 13.9/15.2 & 46.7/46.7 & 45.3/45.8 & 23.6/24.2 \\
LC (transcript + 256 frames) & \underline{84.0/85.2} & \underline{81.2/82.5} & \underline{78.8/80.1} & \underline{76.6/77.4} & 71.3/72.6 & \underline{79.5/80.3} & \underline{78.4/79.2} & 68.9/70.2 \\
Retrieve-then-read & -- & 77.1/79.6 & -- & -- & \underline{74.7/77.6} & 74.7/76.0 & 76.3/77.5 & -- \\
\bottomrule
\end{tabular}
\end{table*}

\paragraph{Streams.}
To vary the size of the haystack, we concatenate the 400 test videos without metadata or marked boundaries into disjoint streams of each length, which together cover the whole test set.
To make the task harder, we build two variants of the 1-h streams.
\emph{Hard distractor} streams place each needle video among videos that mention the same person or topic, so that a name match alone does not find the needle.
\emph{Same topic} streams group videos of similar topic and style, so that the topic alone does not identify the video.
To test a natural broadcast, the \emph{DN} setting uses two streams of about 5\,h with all Democracy Now!\ test segments in broadcast order.

\paragraph{Needles.}
To make each needle depend on the speaker and topic of a statement, which a graph records, we form four needle types from speech and entity facts in the ground-truth test graphs: \emph{speaker on topic}, \emph{speaker heard}, \emph{role on topic} and \emph{quoted but not heard}.
For correctness, we keep only the 342 of 404 candidates that both Qwen3.5-122B-A10B and Qwen3.5-27B support, and for a unique answer, only needles whose fact occurs once in the stream.
We write the requests in plain language without \emg vocabulary.

\paragraph{Metrics.}
A searchable memory should return the correct segment first, so we report Hit@1 from a single greedy run.
Ground-truth relevance accepts only the verified needle location, and adjudicated relevance also accepts a segment that both judges support; segments supported by only one judge are removed from every ranking.
To separate video identification from localization, we also compute Hit@1 among the segments of the needle's video.

\paragraph{Systems.}
All systems receive the same request and stream, without titles, channels or sources.
To search with graphs, Qwen3.5-122B-A10B~\cite{qwenteam2026qwen35} parses the request into a structured query, a rule-based engine executes it over the stored \model graphs, and the timestamps of the matched ASR and OCR records map the evidence to segments.
The baselines cover embeddings, lexical search and reading the whole stream with a large model.
Video emb.\ uses Qwen3-VL-Embedding-8B~\cite{li2026qwen3vlembedding} on each segment's frames, speech and on-screen text; Text emb.\ uses Qwen3-Embedding-8B~\cite{zhang2025qwen3embedding} on speech and on-screen text; Description emb.\ embeds a Qwen3.5-122B-A10B segment description.
BM25~\cite{robertson2009bm25} indexes speech and on-screen text, and BM25 (parsed keywords) queries it with the keywords from the graph system's request parser.
To test whether a large model can find the needle without an index, the long-context (LC) baselines give Qwen3.5-122B-A10B the whole stream in one prompt and ask for the top-5 segments.
Retrieve-then-read lets Qwen3.5-122B-A10B read the top candidates of Video emb.\ and BM25 with their context and choose up to five segments.

\paragraph{Video boundaries.}
A stream lasts far longer than the training length of \model (about 1{,}200\,s) and has no marked boundaries.
In our main setting, we therefore build each video's graph separately and place it at its offset, which gives \model oracle boundaries.
To test indexing without known boundaries, \model (streamed) runs over the whole stream and keeps its memory across videos.

\begin{figure}[t]
\centering
\includegraphics[width=\linewidth]{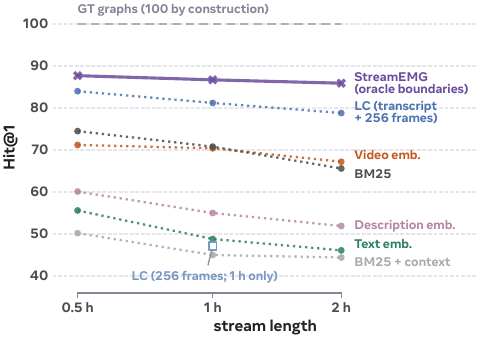}
\caption{\textbf{Needle-in-a-haystack Hit@1 against stream length} (four structured needle types, ground-truth relevance).
The ground-truth graphs (dashed) score 100 by construction.}
\label{fig:supp_niah}
\end{figure}

\paragraph{Graphs locate needles most accurately.}
With oracle boundaries, \model has the highest Hit@1 in every setting under both relevance definitions and loses less accuracy than the strongest baseline, LC (transcript + 256 frames), as the stream grows (\cref{tab:supp_niah_main,fig:supp_niah}).
Its lead comes from localizing the segment within the needle's video, where its Hit@1 at 1\,h is 90.4 against 82.5 for LC (transcript + 256 frames).
An \emg thus keeps time-anchored facts searchable over hours of footage, whereas reading the whole stream in one prompt loses precision as the stream grows.

\paragraph{Streaming without video boundaries.}
Run far beyond its training length, \model (streamed) still exceeds the strongest baseline at 2\,h, on the same-topic streams and on DN (\cref{tab:supp_niah_main}), so its graph memory remains a useful index when video boundaries are unknown.

%==================================================================================================

\section{Qualitative comparisons}
\label{supp:qual}

\begin{figure*}[t]
  \centering
  \includegraphics[width=\textwidth]{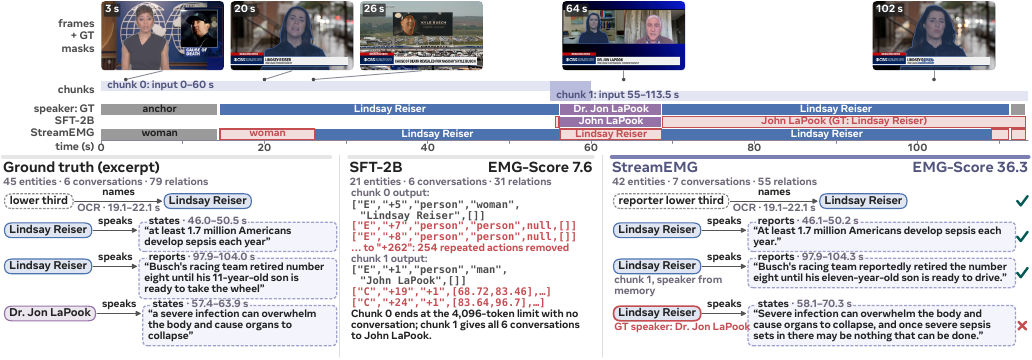}
  \vspace{-1.4em}
  \caption{\textbf{\model keeps named speakers across the chunks of a news report.}
  A test video (a news report on the cause of death of a racing driver, 113.5\,s, two chunks),
  with the graphs of the ground truth, SFT-2B (chunked) and \model.
  Top: frames with ground-truth SAM~3 masks, the chunk input
  windows, and the speaker of each utterance (red: wrong speaker).
  Bottom: graph excerpts with per-video \metric; solid arrows are relations shown in the video and dashed boxes
  are conversations, each with a claim said by the speaker.
  \model names the correspondent from the on-screen caption, attributes her claims to her, including figures on
  sepsis, and in the second chunk reuses her node from memory as the speaker of a later conversation
  ({\color{plmtealdark}\ding{51}}: matched).
  SFT-2B repeats an unnamed-person action up to the 4{,}096-token limit in the first chunk and gives every
  conversation of the second chunk to the medical correspondent.
  {\color{moea3b}\ding{55}}: not matched.}
  \label{fig:qual}
\end{figure*}

% Supplementary qualitative example 2: SFT-2B (chunked) vs StreamEMG. Built by scripts/fig_qual_case.py (case "qual_sports")
% from data/qual/JQnBLdPYous/ (excerpt.json lists the cluster source of every string and number; written by
% scripts/qual_extract.py from data/qual/JQnBLdPYous/spec.json). PDF is 6.875 x 2.64 in, drawn 1:1 (all text >= 5 pt).
% Facts: test video JQnBLdPYous (NFL on Prime pre-game interview, sports_highlights / interview, 45.1 s, one chunk [0, 45.1] s).
% Per-video EMG-Score: StreamEMG (run 061) 38.2, SFT-2B chunked 27.5 (Nested F1 0.0 for SFT, 43.6 for StreamEMG).
% StreamEMG: 8 conversations, every ASR segment has the GT speaker (Kaylee Hartung / Jameis Winston, node matches 0.955);
% claims matched 0.95 (Brown/Steelers, horse prepared for battle, winds up to 15 mph); Hartung holds microphone matched with
% partial temporal credit (0.45). Conversation [19.1, 26.88] nests asks / states / asks (GT: three conversations).
% SFT-2B: names both people, but every claim is ["R","<conv>","expresses",...] with the conversation as subject (Nested F1 0);
% its conversation +31 [28.16, 44.74] (Winston) includes Hartung's question at 40.88 s.
% Names on screen: "KAYLEE HARTUNG" caption 0-2 s and "JAMEIS WINSTON 2024" lower third 8-14 s (StreamEMG OCR relations).
% NOTE-FOR-EDITOR: real broadcast frames of identifiable people; fair use / attribution to be confirmed by the PI.
\begin{figure*}[t]
  \centering
  \includegraphics[width=\textwidth]{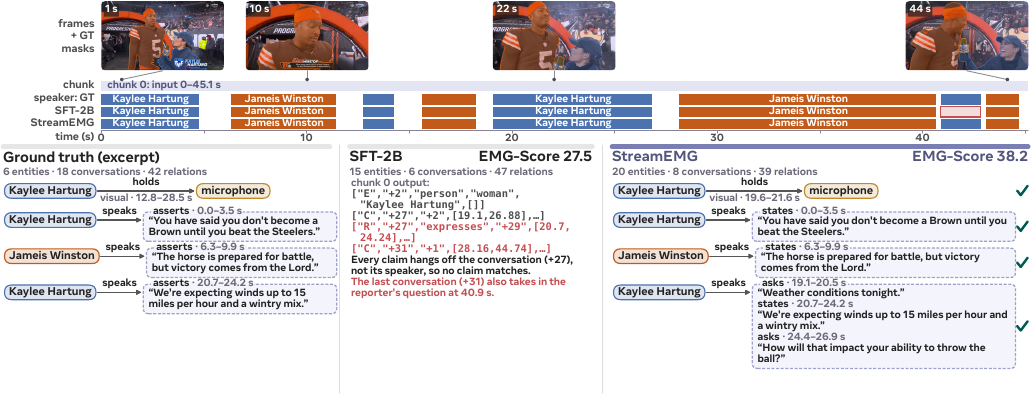}
  \vspace{-1.4em}
  \caption{\textbf{\model attributes every turn of a sideline interview to the correct speaker.}
  A test video (a pre-game sideline interview with an American football quarterback, 45.1\,s, one chunk),
  with the graphs of the ground truth, SFT-2B (chunked) and \model.
  Top: frames with ground-truth SAM~3 masks, the chunk input
  window, and the speaker of each transcribed utterance (red: wrong speaker).
  Bottom: graph excerpts with per-video \metric, laid out as in \cref{fig:qual}.
  \model names the reporter and the quarterback, whose names appear in on-screen captions, assigns each of its eight
  conversations to the correct speaker, and nests several claims in one conversation, separating questions
  (\emph{asks}) from statements (\emph{states}) ({\color{plmtealdark}\ding{51}}: matched).
  SFT-2B also finds both speakers, but attaches every claim to the conversation instead of to its speaker, so none of
  its claims is matched. In addition, it merges the reporter's last question into the quarterback's answer.}
  \label{fig:qual_sports}
\end{figure*}

To make the structural differences behind the \metric scores visible, we compare the graphs of \model and the chunked SFT-2B model with the ground truth on two test videos, in which \model names people from on-screen text and attributes speech to the correct speaker.

\paragraph{Named speakers across chunks.}
The graph memory lets \model keep a named speaker as one entity across chunks.
In the news report of \cref{fig:qual}, \model reads a correspondent's name from a caption, attributes her claims to her, and in the second chunk reuses her node from memory as the speaker of a new conversation, linking the facts of both chunks to one person.
The SFT model, in contrast, repeats one action for an unnamed person until the token limit in the first chunk, and assigns every conversation of the second chunk to another speaker, a medical correspondent.

\paragraph{Speaker turns in an interview.}
\model also attributes speech turn by turn when the speaker changes frequently.
In the sideline interview of \cref{fig:qual_sports}, it names both speakers from their captions, assigns each conversation to the correct speaker, and separates questions (\emph{asks}) from statements (\emph{states}).
The SFT model also identifies both speakers but links every claim to the conversation node instead of the speaker, so none of its claims is matched: identifying the speakers is not sufficient, because \metric credits a claim only when it is linked to its speaker.

%==================================================================================================

\section{Graph construction over time}
\label{supp:evolution}

% Generated by scripts/fig_evolution.py (real StreamEMG output; the drawn graph is an excerpt).
\begin{figure*}[t]
  \centering
  \includegraphics[width=\textwidth]{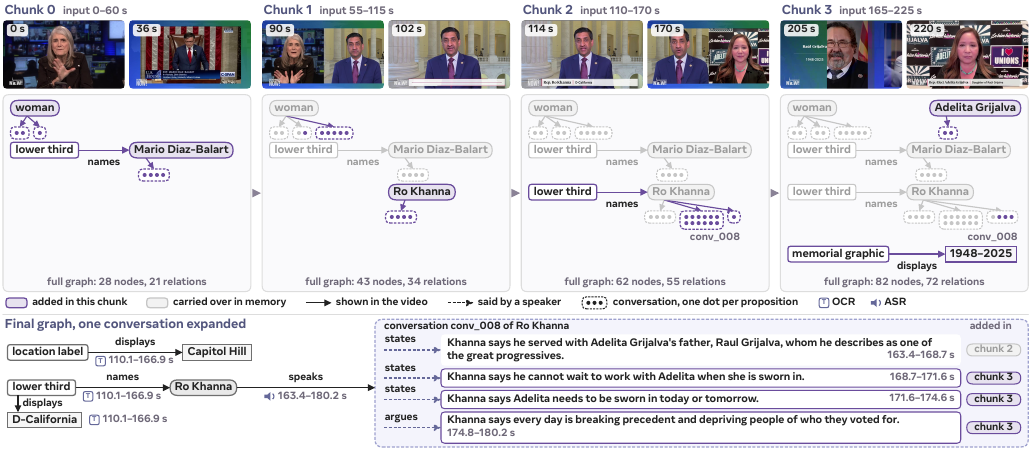}
  \caption{\textbf{The \model graph of a test video, built chunk by chunk.}
    A 243\,s test news segment with a House floor clip and two
    interviews (five chunks, per-video \metric 64.8).
    The top row shows two input frames per chunk for the first four chunks and an excerpt of the
    graph after each chunk. Elements added in that chunk are purple and elements kept in
    memory from earlier chunks are grey. Each dashed box is a conversation with one dot per proposition said in it.
    Lower thirds, read through OCR, name two speakers. In chunk~3, the model adds three propositions to a
    conversation of Ro Khanna that it opened in chunk~2.
    The bottom row shows this conversation in the final graph with its speaker, the OCR facts about him,
    and the four propositions he said, each tagged with the chunk that added it.}
  \label{fig:evolution}
\end{figure*}

% Generated by scripts/fig_evolution.py icecream (real StreamEMG output; the drawn graph is an excerpt).
\begin{figure*}[t]
  \centering
  \includegraphics[width=\textwidth]{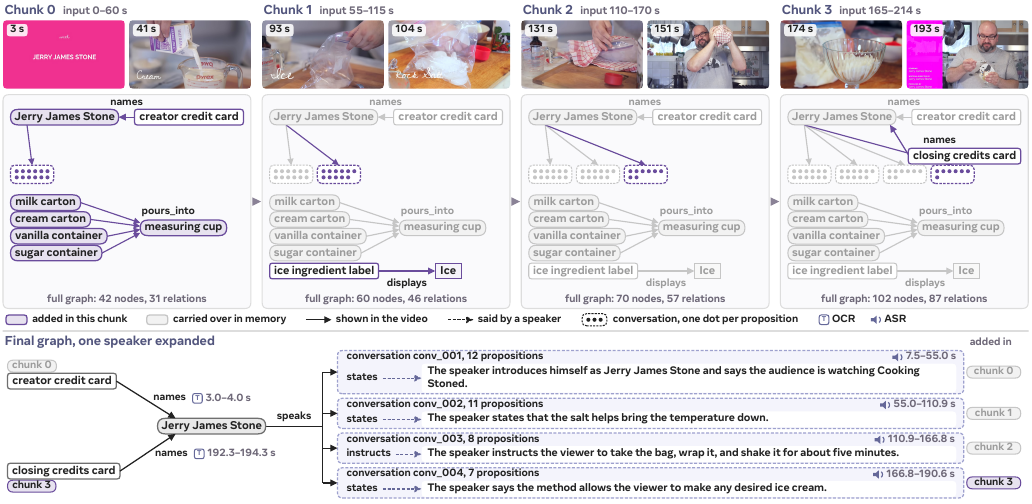}
  \caption{\textbf{A cooking video: \model keeps one speaker node in memory across all chunks.}
    A 214\,s cooking show in which the host makes ice cream (four chunks, per-video \metric 55.3).
    The top row shows two input frames per chunk and an excerpt of the predicted graph after each
    chunk, colored as in Fig.~\ref{fig:evolution}.
    The bottom row shows the host in the final graph with the two OCR relations that name him and
    his four conversations, each with one example proposition and the chunk that added it.}
  \label{fig:evolution_icecream}
\end{figure*}

% Generated by scripts/fig_evolution.py stirfry (real StreamEMG output; the drawn graph is an excerpt).
\begin{figure*}[t]
  \centering
  \includegraphics[width=\textwidth]{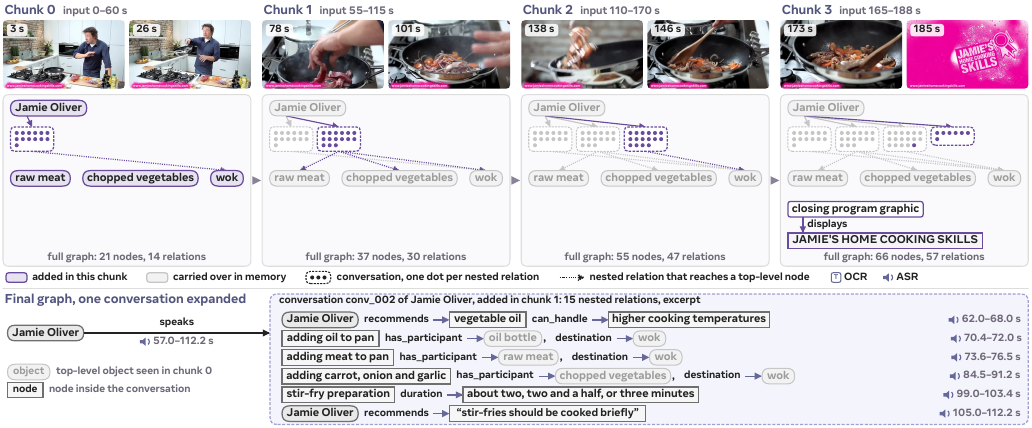}
  \caption{\textbf{A cooking video: nested conversation subgraphs that refer to objects in memory.}
    A 188\,s cooking tutorial in which Jamie Oliver gives tips on stir-frying (four chunks,
    per-video \metric 41.9).
    The panels follow Fig.~\ref{fig:evolution}, but each dot in a conversation is one nested
    relation, because here the model writes the speech as a small subgraph of entities, events and
    attributes rather than as a list of propositions.
    Dotted arrows are nested relations that point to top-level objects in the graph memory.
    The bottom row expands the conversation added in chunk~1, whose cooking events take the objects
    created in chunk~0 (grey) as participants and destination.}
  \label{fig:evolution_stirfry}
\end{figure*}

To show that the graph memory kept between chunks (Sec.~\mainref{sec:method}{4}) yields one coherent graph for a long video, we present \model's graph after each chunk for three test videos.

\paragraph{A conversation that grows across chunks.}
A conversation opened in one chunk can grow in later chunks, preserving the \emg hierarchy.
In the news segment of \cref{fig:evolution}, Ro Khanna's conversation from the second chunk receives more propositions in the third.
The expanded conversation has the speaker, facts about him from on-screen text, and a nested subgraph of his statements, each with its own time span.

\paragraph{A speaker tracked over the whole video.}
\model keeps one identity per speaker over the video and gathers evidence about that person.
In the cooking show of \cref{fig:evolution_icecream}, it reads the host's name from an opening credit in the first chunk, attributes every later chunk's conversation to the same node from memory, and adds a second name from the closing credits.
The final graph thus holds both names and all the host's conversations in one entity.

\paragraph{Conversations that refer to objects in the scene.}
\model also links spoken and visual content in one graph.
In the cooking tutorial of \cref{fig:evolution_stirfry}, the wok, the raw meat and the chopped vegetables are grounded as top-level objects in the first chunk.
When the cook starts cooking in the next chunk, the nested subgraph of his conversation describes events such as adding the meat to the pan, with these stored objects as participants and destination.

%==================================================================================================

\section{LLM usage, licensing and broader impact}
\label{supp:ethics}

\paragraph{Use of LLMs to build \dataset.}
We produced the ground-truth annotations of \dataset with a proprietary MLLM agent (GPT-5.6).
The agent runs schema-validated annotation stages over the frames, ASR and OCR of each video and uses masks and tracks from SAM~3~\cite{carion2026sam3} (Sec.~\mainref{sec:dataset}{3}, \cref{supp:annotation}).
All graphs pass automatic checks, and we use them without manual edits.
Unlike the annotation agent, the models we train and evaluate are open-weight Qwen3.5 models~\cite{qwenteam2026qwen35}.

\paragraph{Use of LLMs in preparing this paper.}
Claude (Anthropic), via Claude Code, assisted in drafting text, generating figure, table and \LaTeX{} code, and implementing code.
The authors reviewed and verified all text, code, numbers and references and take full responsibility for the content.
The full LLM Usage Statement follows the main paper's references.

\paragraph{Data sources and licensing.}
\dataset contains clips from YouTube and the Democracy Now!\ news archive on Archive.org.
Nearly all Archive.org clips carry no license field, and the rest are marked CC BY-NC-ND 4.0, so any release of \dataset is subject to a license and privacy review.
% NOTE-FOR-EDITOR: decide the release plan and check CC BY-NC-ND (no-derivatives) compatibility.

\paragraph{Privacy.}
Besides public figures, the videos show private individuals such as contestants and audience members.
To protect them, a graph records a proper name only when video evidence (speech, on-screen text or the title) supports it and a generic label (\eg, \textit{man}) otherwise; no face-recognition model is used, and identities are not linked across videos.
Because some person labels may indicate a minor, such as \textit{child}, the figures show no content with minors.
% NOTE-FOR-EDITOR: confirm privacy measures for a release (removal requests, blurring minors and private individuals).

\paragraph{Broader impact.}
Evidence-linked graphs of statements and speakers can make long broadcast videos searchable and auditable for fact-checking, archive research and accessibility.
A graph that misattributes a claim, records a claim as a shown fact, or attaches a hallucinated name can harm the people it names, so generated graphs should be presented with their fact type and evidence, not as verified facts.
The fact type \textit{reported} records that a claim was made, not that it is true; neither \dataset nor \metric verifies the truth of a claim.
Identity graphs could be misused to monitor individuals, and \dataset should not be used to identify private individuals.
Because the corpus is English broadcast content dominated by politics, models trained on it may generalize less well to other languages and genres.

%--------------------------------------------------------------------------------------------------

\section{Related work}
\label{supp:related}

\paragraph{Scene graph generation.}
Scene graphs are the most widely studied structured representation of video, but scene graph generation (SGG) is limited to visual relations among anonymous entities in short clips: standard video datasets~\cite{shang2019annotating,ji2020action,yang2023panoptic} cover only a few dozen predicates.
SGG methods parse images~\cite{johnson2015image,krishna2017visual,xu2017scene,zellers2018neural,tang2020unbiased,yang2022panoptic} and videos~\cite{shang2017video,shang2019annotating,ji2020action,cong2021spatial,yang2023panoptic,yang2023psg4d,wu2025learning,rodin2024action,nguyen2025hyperglm,huang2025laser,kim2025weakly} into relational triplets, recently with open vocabularies~\cite{he2022towards,chen2024expanding,li2024pixels,dutta2025open,gao2023compositional,helsby2026ovdsgg}, (M)LLMs~\cite{kim2024llm4sgg,park2025synthetic}, reinforcement learning~\cite{chen2025compile,feng2026sggr3,makarov2026scenegraphvlm} and automated labeling~\cite{gao2026synthetic}, and use at most the preceding graph as context~\cite{makarov2026scenegraphvlm}.
\emgs instead identify named people and record claims and events jointly from frames, speech and on-screen text in videos of up to 20\,min.

\paragraph{Structured multimodal event understanding.}
Structured representations of multimodal events have been built from frames and sometimes speech, but the datasets closest to ours neither use on-screen text nor separate visual from spoken facts.
They include situation recognition~\cite{yatskar2016situation,pratt2020grounded,sadhu2021visual,khan2022grounded}, news event extraction~\cite{li2020cross,li2020gaia,chen2021joint}, news-video retrieval and grounding~\cite{sanders2023multivent,kriz2025multivent,sanders2024grounding}, movie character and event graphs~\cite{vicol2018moviegraphs,liang2025videvent,asgarov2026nest,geng2025longvale}, audio-visual~\cite{chatterjee2021visual,chatterjee2022learning,fu2025multimodal} and omni-modal~\cite{wu2025universal} scene graphs, and knowledge graphs that serve as memory for long-video QA~\cite{long2025seeing,mdfaa2025spatiotemporal,sun2026egograph,rege2026agentic,ren2026videorag}, some trained with RL to improve retrieval~\cite{tsang2026autographr1} or graph quality~\cite{wu2026mmkgr1}.
MM-OR~\cite{ozsoy2025mmor}, MovieGraphs~\cite{vicol2018moviegraphs} and NEST~\cite{asgarov2026nest} include speech, but none of the datasets compared in Tab.~\mainref{tab:compare}{2} uses OCR or distinguishes visually shown facts from spoken ones.
\emgs capture both signals, and we evaluate them directly on graph structure rather than through downstream QA.

\paragraph{Long-video and streaming memory agents.}
Long-video models and memory agents typically keep their memory as free text and are trained for final task success.
Dense video captioners~\cite{krishna2017dense,yang2023vid2seq,zhou2024streaming,wang2024tarsier,pu2026omniscript} and long-video MLLMs~\cite{song2024moviechat,chen2024videollmonline,zhang2025flashvstream} summarize temporal content as text, and RL-trained text-memory agents~\cite{yu2026memagent,sheng2026grumem,shi2026look,zhou2026mem1,yan2026memoryr1,lu2025supo} and video agents for memory management, streaming and tool use~\cite{jin2026videomem,guan2026video,xie2026videomtr,fu2025lover1,chen2025scaling} are usually rewarded for final task success.
Per-turn credit assignment has been explored through shared-state step groups~\cite{feng2025gigpo,jin2026videomem,yan2026memoryr2}, state potentials~\cite{zheng2026pgpo}, reward attribution~\cite{wei2025reinforcing,fei2026hymemory} and concurrent work~\cite{tang2026learning,huang2026watch}.
\model instead keeps the generated graph as an explicit structured memory, updates it with \dlang, and receives a per-turn reward equal to the \metric gain over the facts observable up to the current chunk.

\paragraph{Evaluating generated graphs.}
Existing graph and caption metrics do not jointly evaluate entity identity, temporal bounds and spatial grounding.
SGG metrics such as R@K and mR@K~\cite{lu2016visual,tang2020unbiased} favor frequent, redundant triplets; SPICE~\cite{anderson2016spice} matches semantic tuples without accounting for entity identity or temporal bounds; and Smatch~\cite{cai2013smatch,opitz2023smatch} aligns graphs one-to-one but is designed for static sentence-level graphs.
Scene-graph~\cite{lu2025benchmarking} and atomic-fact~\cite{min2023factscore} captioning metrics and recent precision-aware~\cite{cui2025closer} and graph-alignment~\cite{makarov2026scenegraphvlm,qin2026beyond} scores focus on visual triplets or short text narratives.
For spatial grounding, tracking metrics evaluate the identity consistency of boxes and masks~\cite{bernardin2008evaluating,ristani2016performance,luiten2021hota}, whereas grounding MLLMs~\cite{lai2024lisa,rasheed2024glamm,yan2024visa,yuan2026sa2va} prompt segmenters~\cite{kirillov2023segment,ravi2025sam2,carion2026sam3} for a single target per query.
\metric evaluates all three jointly: it aligns graphs one-to-one, checks entity identity, temporal intervals, nesting and negation, and averages F1 over four graph components.

% The supplementary material is compiled separately from supp.tex.

\end{document}